\ifx\XeTeXversion\undefined\pdfoutput=1\fi
\documentclass{article}

\usepackage[T1]{fontenc}
\usepackage{microtype}
\usepackage{graphicx}
\usepackage{subcaption}
\usepackage{booktabs}
\usepackage{multirow}
\usepackage[table]{xcolor}
\usepackage{colortbl}
\usepackage{pifont}
\usepackage{placeins}
\usepackage{hyperref}

\usepackage[preprint]{icml2027}
\hypersetup{pdfsubject={Preprint}}

\usepackage{amsmath}
\usepackage{amssymb}
\usepackage{mathtools}
\usepackage{amsthm}
\usepackage{bm}
\usepackage[capitalize,noabbrev]{cleveref}

\theoremstyle{plain}
\newtheorem{theorem}{Theorem}[section]
\newtheorem{proposition}[theorem]{Proposition}

\newtheorem{corollary}[theorem]{Corollary}
\theoremstyle{definition}

\theoremstyle{remark}

\definecolor{oursblue}{RGB}{235,244,255}
\definecolor{bannergray}{RGB}{240,242,245}
\newcommand{\otgain}[1]{$_{{\color{green!45!black}\scriptstyle +#1}}$}
\newcommand{\otloss}[1]{$_{{\color{red!70!black}\scriptstyle -#1}}$}
\newcommand{\otspeed}[1]{$_{{\color{green!45!black}\scriptstyle \uparrow #1\times}}$}
\newcommand{\cmark}{{\color{green!45!black}\ding{51}}}
\newcommand{\xmark}{{\color{red!65!black}\ding{55}}}

\newcommand{\revcfigonewidth}{0.96\textwidth}
\newcommand{\revcfigtwowidth}{0.93\textwidth}
\icmltitlerunning{Prune in Token Space, Recover in Logit Space: Residual Visual Compression for Efficient Diffusion VLMs}

\makeatletter
\newcommand{\printArxivNotice}[1]{\global\icml@noticeprintedtrue%
  {\let\thefootnote\relax\footnotetext{\hspace*{-\footnotesep}#1%

      \ \\
      \Notice@String
    }%
  }%
}
\makeatother

\begin{document}

\twocolumn[
  \icmltitle{Prune in Token Space, Recover in Logit Space:\\
    Residual Visual Compression for Efficient Diffusion VLMs}

  \icmlsetsymbol{equal}{*}
  \icmlsetsymbol{corr}{\dag}

  \begin{icmlauthorlist}
    \icmlauthor{Xiang Xia}{ustc,equal}
    \icmlauthor{Donglai Li}{uestc,equal}
    \icmlauthor{Cheng Yan}{ustc}
    \icmlauthor{Wuyang Zhang}{ustc,corr}\par\vspace{4pt}
    \textsuperscript{1}University of Science and Technology of China\par
    \textsuperscript{2}University of Electronic Science and Technology of China\par\vspace{2pt}
    {\small\texttt{xxia@mail.ustc.edu.cn}\quad \texttt{donglai.li@std.uestc.edu.cn}\quad \texttt{wuyangz@ustc.edu.cn}}
  \end{icmlauthorlist}

  \icmlkeywords{Diffusion Vision-Language Models, Visual Token Compression, Salience-Guided Pruning, Logit Residual Transport, Residual Visual Compression}

  \vskip 0.30in
]

\printArxivNotice{\textsuperscript{*}Equal contribution. \textsuperscript{\dag}Corresponding author.}

\begin{abstract}
Diffusion vision-language models (dVLMs) repeatedly process numerous visual tokens during denoising, incurring substantial inference cost.
Visual token compression reduces this cost, but aggressive pruning can discard fine details and merging can blur spatial distinctions.
In parallel masked diffusion, one full-resolution step predicts logits for all answer positions simultaneously.
Exploiting this property, we keep Step~1 uncompressed, formulate compressed decoding as residual logit estimation, and propose Residual Visual Compression (ReVC), a training-free framework built on \emph{dual-space decoupling} between token-space compression and logit-space recovery.
ReVC measures the Step~1 logit residual via one compressed reference forward and reuses it across steps while compressed tokens track contextual updates.
Theoretically, at shared states, residual reuse cancels reference bias to isolate visual--context interaction drift, which governs KL divergence and competitor margins.
Across four dVLMs and nine benchmarks, ReVC improves accuracy by $17.7\%$ relative to RedVTP at $90\%$ nominal compression, retaining $97.5\%$ of full-resolution accuracy at $2.71\times$ speedup.
On long-sequence generation, ReVC reaches the lowest hallucination and highest recall among compared compressors with $94.5\%$ final-answer retention at $1.96\times$--$2.02\times$ speedup.
\end{abstract}

\section{Introduction}
\label{sec:intro}

Diffusion vision-language models (dVLMs) offer a parallel alternative to autoregressive VLMs, generating responses through iterative denoising over a masked answer sequence~\citep{lavida,dreamvl,mmada,lladav,nemotronvlm,dimple}.
Although the vision encoder processes each image only once, high-resolution inputs produce hundreds or thousands of visual tokens that dominate the decoder sequence length.
Because the decoder repeatedly conditions on these tokens across denoising steps, visual processing incurs substantial inference cost.
Visual token compression therefore offers a direct route to accelerate dVLM inference.

Existing methods shorten the visual sequence by pruning less salient tokens~\citep{fastv,sparsevlm,redvtp,lladafastv} or merging similar tokens~\citep{tome,prumerge,visionzip,d3tom}.
Under aggressive compression, however, pruning can discard small but critical regions such as a single digit in a document, while merging can blur distinctions between nearby elements such as adjacent chart labels.
Because compressed forwards predict logits directly from the shortened visual sequence, lost fine-grained details remain unavailable throughout denoising.
At $90\%$ nominal compression, RedVTP---the strongest comparison method on average---drops from $61.98$ full-resolution accuracy to $51.36$ across four dVLMs and nine benchmarks (\cref{sec:exp-main}, \cref{tab:main_results}).
Parallel dVLM decoding offers a structural opportunity for recovery: \emph{evaluating a single denoising step at full visual resolution predicts logits for every answer position simultaneously, although the sampler commits only a subset.}
When Step~1 runs at full visual resolution before token compression, its logits already encode a full-resolution prediction for every unresolved position, yet existing post-Step~1 compressors discard them completely.

\noindent\textbf{Problem.}
How can we reuse initial full-resolution logits to preserve accuracy while compressing visual tokens throughout subsequent denoising steps without retraining?

\noindent\textbf{Contributions.}
To address this problem, we introduce Residual Visual Compression (ReVC), a training-free framework built on \emph{dual-space decoupling} between token-space compression and logit-space recovery.
Rather than forcing a shortened visual sequence to carry every fine-grained detail, ReVC preserves initial full-resolution predictions in logit space while using compressed visual tokens only to track contextual logit updates across denoising steps.
We summarize our three main contributions below:
\begin{itemize}
  \setlength{\itemsep}{0pt}
  \item \textbf{Residual logit formulation and ReVC framework.} We formulate compressed dVLM decoding as \emph{residual logit estimation} (\cref{sec:prelim}) and propose ReVC, a general dual-space decoupling framework pairing a visual compressor (minimal Salience-Guided Pruning, SGP, by default) with Logit Residual Transport (LRT) (\cref{sec:method}). While compressed tokens track contextual updates across pruning, merging, or random compressors, LRT anchors unresolved positions in logit space via one compressed reference forward.
  \item \textbf{Theoretical characterization.} At shared answer states, we show that unit transport uniquely eliminates reference compression bias to isolate visual--context interaction drift (\cref{prop:error_decomp}), prove an exact probability-path variance identity for KL divergence alongside pairwise competitor-margin stability (\cref{thm:trajectory}), and derive distribution bounds for sparse active-support residual transport (Appendix~\ref{app:proofs}).
  \item \textbf{Empirical evaluation.} Across four dVLMs and nine benchmarks, ReVC leads compressed accuracy at all ratios, gaining $+9.10$ points ($17.7\%$ relative) over RedVTP at $90\%$ nominal compression and retaining $97.5\%$ of full-resolution accuracy at $2.71\times$ speedup ($2.40\times$ geomean, \cref{sec:exp}). On multi-block generation, ReVC reaches the lowest hallucination and highest recall among compared compressors with $94.5\%$ MathVista-CoT answer retention at $1.96\times$--$2.02\times$ speedup. Controlled ablations isolate each module, LRT lifts accuracy across five fixed post-Step~1 compressors, and ReVC adapts cleanly to accelerated decoding and batched prefix-KV caching across all four dVLM backbones.
\end{itemize}

\section{Related Work}
\label{sec:related}

\noindent\textbf{Visual token compression in VLMs.}
In autoregressive and video VLMs, attention-based pruning methods including FastV~\citep{fastv}, PyramidDrop~\citep{pyramiddrop}, and SparseVLM~\citep{sparsevlm} discard low-salience tokens inside the decoder, while DivPrune~\citep{divprune} and TRIM~\citep{trim} select compact visual subsets at the input.
Merging and hybrid approaches, including ToMe~\citep{tome}, VisionZip~\citep{visionzip}, PruMerge~\citep{prumerge}, and FoveaTree~\citep{foveatree}, instead consolidate redundant visual tokens before or during decoding.
For dVLMs, SVTP~\citep{drama} prunes tokens before denoising, LLaDA-FastV~\citep{lladafastv} and RedVTP~\citep{redvtp} prune from Step~1 cross-modal attention, and D\textsuperscript{3}ToM~\citep{d3tom} merges dynamically across steps.
Rather than relying solely on shortened token sequences, ReVC pairs token-space compression with logit-space recovery across fixed post-Step~1 compressors.

\noindent\textbf{Caching and accelerated decoding in dVLMs.}
Caching techniques avoid redundant computation across denoising steps: Fast-dLLM~\citep{fastdllm} enables prefix-KV caching, while dLLM-Cache~\citep{dllmcache} and TaylorSeer~\citep{taylorseer} reuse or forecast intermediate layer representations.
Separately, accelerated decoding strategies adapt execution across steps: Fast-dLLM cuts iterations via parallel unmasking, VRCD~\citep{vrcd} reranks candidates by visual redundancy, Sparse-LaViDa~\citep{sparselavida} sparsifies decoder computation, DAVET~\citep{davet} schedules multi-view visual resolution across denoising phases, and LOWN~\citep{lown} routes visual processing only to steps requiring visual verification.
Unlike intermediate feature caches that keep full-length token states across layers, ReVC shortens the visual sequence directly and adapts cleanly to batched prefix-KV caching and accelerated decoding strategies.

\noindent\textbf{Decoding-time logit correction.}
Logit-space correction modifies output distributions at inference time without updating model weights.
In autoregressive generation, DExperts~\citep{dexperts} combines logits from expert and anti-expert models at each step for controlled decoding, while Visual Contrastive Decoding~\citep{vcd} contrasts logits from original and perturbed visual inputs to mitigate hallucinations in VLMs.
Unlike step-wise autoregressive logit contrast, ReVC measures the compression-induced logit shift once across parallel answer positions and amortizes it over subsequent denoising steps.

\section{Preliminaries and Problem Formulation}
\label{sec:prelim}

\subsection{Visual Token Compression in dVLMs}
\label{sec:prelim-dvlm}

Given an image and text prompt $q_{\text{txt}}$, a vision encoder produces $N$ visual tokens $\bm{H} = (\bm{h}_1, \dots, \bm{h}_N) \in \mathbb{R}^{N \times d}$.
To generate $L$ answer tokens starting from $\bm{y}^{(0)} = \texttt{[MASK]}^L$ over vocabulary $V$, a dVLM iteratively unmasks unresolved answer positions $\mathcal{M}_t = \{q \in \{1,\dots,L\} : y_q^{(t-1)} = \texttt{[MASK]}\}$ over $T$ denoising steps.
At step $t \in \{1,\dots,T\}$, full-resolution decoding evaluates logits $\bm{z}_{t,q}^{H} \in \mathbb{R}^{|V|}$ and token distributions across $q \in \mathcal{M}_t$:
\begin{equation}
  p_{t,q}^{H} = p_\theta(y_q \mid \bm{y}^{(t-1)}, \bm{H}, q_{\text{txt}}) = \operatorname{softmax}(\bm{z}_{t,q}^{H}),
  \label{eq:dvlm_denoise}
\end{equation}
and commits a subset of unresolved positions to update $\bm{y}^{(t-1)} \to \bm{y}^{(t)}$ until reaching the final output $\bm{y}^{(T)}$.

To avoid reprocessing all $N$ visual tokens at every step, a visual token compression policy $\mathcal{C}$ reduces $\bm{H}$ to a shorter sequence $\tilde{\bm{H}}_t$ by pruning low-salience tokens or merging similar ones using available visual or attention cues.
At compressed steps $t \in \mathcal{T}_{\mathcal{C}} \subseteq \{1,\dots,T\}$, denoising evaluates \cref{eq:dvlm_denoise} on the compressed sequence $\tilde{\bm{H}}_t$:
\begin{equation}
  p_{t,q}^{\mathcal{C}} = p_\theta(y_q \mid \bm{y}^{(t-1)}, \tilde{\bm{H}}_t, q_{\text{txt}}) = \operatorname{softmax}(\bm{z}_{t,q}^{\mathcal{C}}),
  \label{eq:dvlm_compressed}
\end{equation}
where $\bm{z}_{t,q}^{\mathcal{C}} \in \mathbb{R}^{|V|}$ for $q \in \mathcal{M}_t$, and the sampler commits tokens from $p_{t,q}^{\mathcal{C}}$ to update $\bm{y}^{(t-1)} \to \bm{y}^{(t)}$ until $\bm{y}^{(T)}$.

\subsection{Residual Logit Estimation Problem}
\label{sec:prelim-discrepancy}

Standard compressed decoding asks $\tilde{\bm{H}}_t$ to reproduce full-resolution logits $\bm{z}_{t,q}^{H}$ directly at every compressed step $t \in \mathcal{T}_{\mathcal{C}}$.
Because softmax is shift-invariant ($\operatorname{softmax}(\bm{v} + c\bm{1}) = \operatorname{softmax}(\bm{v})$ for $c \in \mathbb{R}$), mean-centering $P(\bm{v}) = \bm{v} - \frac{1}{|V|}\sum_{j=1}^{|V|} v_j \bm{1}$ isolates the shift-invariant logit gap at a shared state $\bm{y}^{(t-1)}$ and unresolved position $q \in \mathcal{M}_t$:
\begin{equation}
  \bm{\delta}_{t,q}(\mathcal{C}) = P\!\left(\bm{z}_{t,q}^{H} - \bm{z}_{t,q}^{\mathcal{C}}\right).
  \label{eq:true_discrepancy}
\end{equation}
Adding $\bm{\delta}_{t,q}(\mathcal{C})$ back to $\bm{z}_{t,q}^{\mathcal{C}}$ restores $p_{t,q}^{H}$ identically, yet requires unavailable full-resolution step-$t$ logits $\bm{z}_{t,q}^{H}$.

Given a frozen dVLM $\theta$ and compression policy $\mathcal{C}$, we define the \emph{residual logit estimation} problem: estimate a centered residual $\hat{\bm{\delta}}_{t,q}$ for each step $t \in \mathcal{T}_{\mathcal{C}}$ and $q \in \mathcal{M}_t$ from available inference cues to form $\hat{p}_{t,q} = \operatorname{softmax}(\bm{z}_{t,q}^{\mathcal{C}} + \hat{\bm{\delta}}_{t,q})$ preserving full-resolution distributions via
\begin{equation}
  \min_{\{\hat{\bm{\delta}}_{t,q}\}} \;\sum_{t \in \mathcal{T}_{\mathcal{C}}} \sum_{q \in \mathcal{M}_t} D_{\mathrm{KL}}\!\left(p_{t,q}^{H}\,\big\|\,\hat{p}_{t,q}\right),
  \label{eq:problem_formulation}
\end{equation}
without evaluating $\bm{z}_{t,q}^{H}$ at compressed steps $t \in \mathcal{T}_{\mathcal{C}}$.
Standard compression corresponds to $\hat{\bm{\delta}}_{t,q} = \bm{0}$, forcing token space alone to preserve fine details, whereas estimating $\hat{\bm{\delta}}_{t,q}$ enables \emph{dual-space decoupling} between token-space compression and logit-space recovery.

\section{Residual Visual Compression (ReVC)}
\label{sec:method}

\providecommand{\revcfigonewidth}{1.00\textwidth}
\begin{figure*}[t]
  \centering
  \includegraphics[width=\revcfigonewidth]{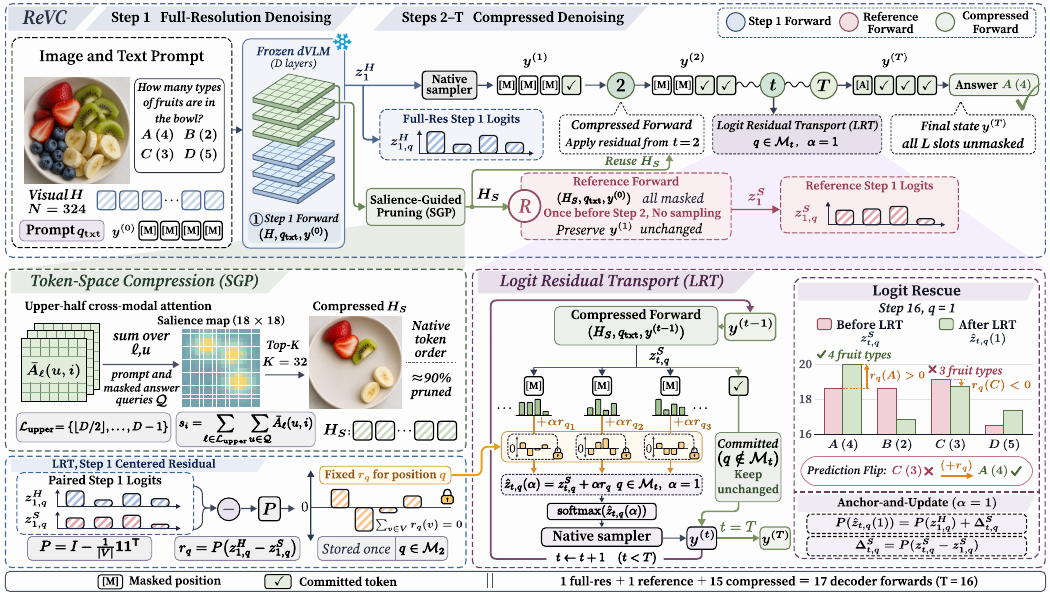}
  \caption{Overview of Residual Visual Compression (ReVC). Top: Step~1 decodes at full resolution to obtain $\bm{z}_1^H$ and advance $\bm{y}^{(0)} \to \bm{y}^{(1)}$, while Steps~$2$--$T$ run on compressed tokens. Bottom left: Salience-Guided Pruning (SGP) keeps a fixed top-$K$ subset $\bm{H}_S$ from upper-half cross-modal attention, and one compressed reference forward on $(\bm{H}_S, \bm{y}^{(0)})$ computes the centered Step~1 residual $\bm{r}_q$ without altering $\bm{y}^{(1)}$. Bottom right: Logit Residual Transport (LRT) reuses $\bm{r}_q$ at unresolved positions to retain Step~1's visual anchor while tracking contextual updates (right: illustrative logit rescue and anchor-and-update identity).}
  \label{fig:framework}
\end{figure*}

Conventional visual token compressors ask a shortened sequence to preserve fine visual details and guide contextual refinement at once.
In parallel masked diffusion, evaluating one denoising step at full resolution predicts logits across all $L$ answer positions simultaneously while committing only a subset.
ReVC exploits this property by keeping Step~1 uncompressed on $\bm{H}$ to obtain $\bm{z}_{1}^{H}$ and compressing visual tokens thereafter.
Rather than discarding these initial predictions, ReVC realizes \emph{dual-space decoupling} (\cref{fig:framework}): token space keeps a compact visual scaffold to track contextual updates, while logit space carries Step~1's visual evidence forward via a fixed centered residual.
Let boundary step $b \in \{1, \dots, T-1\}$ be the last full-resolution step. After Step~$b$, ReVC fixes a compressed sequence $\bm{H}_S \in \mathbb{R}^{K \times d}$ over $\mathcal{T}_{\mathcal{C}} = \{b+1, \dots, T\}$ (superscript $S$), and we detail the default $b=1$ setting below.

\subsection{Token-Space Compression (SGP)}
\label{sec:method-select}

Freezing Step~1 logits alone fails whenever later answer tokens depend on newly revealed context (\cref{sec:exp-ablation}), so compressed denoising still needs a compact visual scaffold for contextual updates.
Because fine-grained visual recovery moves to logit space, token space needs no complex merging or reconstruction heuristics.
We thus adopt Salience-Guided Pruning (SGP) as a minimal, parameter-free default visual compressor reusing Step~1's cross-modal attention at zero extra forward cost.

Specifically, SGP aggregates head-averaged cross-modal attention $\bar{A}_{\ell}(u, i)$ over the upper half of the $D$ decoder layers, $\mathcal{L}_{\mathrm{upper}} = \{\lfloor D/2 \rfloor, \dots, D-1\}$, where representations best align with prompt and masked answer queries $u \in \mathcal{Q}$:
\begin{equation}
  s_i = \sum_{\ell \in \mathcal{L}_{\mathrm{upper}}} \sum_{u \in \mathcal{Q}} \bar{A}_{\ell}(u, i), \qquad i \in \{1, \dots, N\}.
  \label{eq:revc_salience}
\end{equation}
Given retention ratio $r \in (0,1]$ (nominal compression $1-r$) and budget $K = \max(1, \lfloor rN \rfloor)$, SGP selects $S = \operatorname{TopK}_K(s_1, \dots, s_N)$ and forms $\bm{H}_S = (\bm{h}_i)_{i \in S}$, keeping selected visual embeddings in native token order under each backbone's positional encoding across steps.
Because recovery occurs purely in logit space, any fixed post-Step~1 visual compressor can replace SGP (\cref{sec:exp-plugins}).

\subsection{Logit-Space Recovery (LRT)}
\label{sec:method-transport}

Once $\bm{H}_S$ is fixed after Step~1, how can we estimate $\bm{\delta}_{t,q}(S)$ at steps $t \ge 2$ without another full-resolution forward?
Centered full-resolution logits split naturally into a static Step~1 \emph{visual evidence anchor} and a dynamic \emph{contextual logit update}: writing $\bm{\Delta}_{t,q}^{X} := P(\bm{z}_{t,q}^{X} - \bm{z}_{1,q}^{X})$ for $X \in \{H, S\}$, we have $P(\bm{z}_{t,q}^{H}) = P(\bm{z}_{1,q}^{H}) + \bm{\Delta}_{t,q}^{H}$.
Fine-grained visual evidence is already encoded in $P(\bm{z}_{1,q}^{H})$ for every unresolved position, leaving only the dynamic contextual shift $\bm{\Delta}_{t,q}^{H}$ unknown at compressed steps $t \ge 2$.

Logit Residual Transport (LRT) estimates this shift from the compressed sequence by establishing a matched Step~1 reference on $\bm{H}_S$.
Specifically, LRT runs one extra compressed reference forward on $(\bm{H}_S, \bm{y}^{(0)})$ without modifying $\bm{y}^{(1)}$ to obtain $\bm{z}_{1}^{S}$, measures the Step~1 centered logit residual $\bm{r}_q$, and reuses it across every compressed step $t \ge 2$ and unresolved position $q \in \mathcal{M}_t$:
\begin{equation}
  \bm{r}_q := P\!\left(\bm{z}_{1,q}^{H} - \bm{z}_{1,q}^{S}\right), \qquad \hat{\bm{z}}_{t,q}(\alpha) := \bm{z}_{t,q}^{S} + \alpha \bm{r}_q,
  \label{eq:revc_transport}
\end{equation}
where $\alpha \in \mathbb{R}$ is the residual scale (default $\alpha = 1$).
Substituting $\bm{r}_q$ and centering under unit transport ($\alpha = 1$) reveals the \emph{anchor-and-update identity}:
\begin{equation}
  P\!\left(\hat{\bm{z}}_{t,q}(1)\right) = P\!\left(\bm{z}_{1,q}^{H}\right) + \bm{\Delta}_{t,q}^{S}.
  \label{eq:revc_transport_unit}
\end{equation}
Intuitively, LRT keeps Step~1's full-resolution visual anchor intact and adds the compressed model's contextual update as answer tokens unmask.
In probability space, this tilts the full-resolution anchor by the compressed update ratio $\hat{p}_{t,q}(v) := \operatorname{softmax}(\hat{\bm{z}}_{t,q}(1))(v) \propto p_{1,q}^{H}(v)\,[p_{t,q}^{S}(v)/p_{1,q}^{S}(v)]$ over $v \in V$ (Appendix~\ref{app:sparse_theory}).

\noindent\textbf{End-to-end inference.}
For $T$-step decoding ($b=1$, \cref{fig:framework}), Step~1 decodes on $(\bm{H}, \bm{y}^{(0)})$ to advance $\bm{y}^{(0)} \to \bm{y}^{(1)}$ and build $\bm{H}_S$ via SGP, followed by the compressed reference forward on $(\bm{H}_S, \bm{y}^{(0)})$ to fix $\bm{r}_q$.
At each step $t = 2, \dots, T$, the decoder runs on $(\bm{H}_S, \bm{y}^{(t-1)})$, LRT forms $\hat{\bm{z}}_{t,q}(\alpha) = \bm{z}_{t,q}^{S} + \alpha\bm{r}_q$ for all $q \in \mathcal{M}_t$, and the native sampler commits tokens from $\operatorname{softmax}(\hat{\bm{z}}_{t,q}(\alpha))$ to update $\bm{y}^{(t-1)} \to \bm{y}^{(t)}$ until $\bm{y}^{(T)}$.
For $b > 1$, Steps~$1, \dots, b$ stay at full resolution before fixing $\bm{H}_S$ and $\bm{r}_q = P(\bm{z}_{b,q}^{H} - \bm{z}_{b,q}^{S})$ at $\bm{y}^{(b-1)}$, totaling $T+1$ forwards.
For multi-block generation ($L > W$), ReVC decodes $L / W$ sequential decoding blocks of window size $W$, keeping the first step of each decoding block uncompressed to refresh SGP and LRT under the committed answer prefix (Appendix~\ref{app:setup_protocol}).

\subsection{Theoretical Analysis}
\label{sec:method-theory}

\begin{table*}[t]
\centering
\caption{Results at $90\%$ nominal compression across four dVLMs and nine benchmarks. \textbf{Eff.} reports mean effective visual token compression (Appendix~\ref{app:setup_protocol}), \textbf{Acc} reports unweighted average benchmark score ($0$--$100$) with drops from uncompressed decoding (\textbf{Dense}) in subscripts, \textbf{Lat} reports end-to-end latency (s) with speedups over Dense in subscripts, and \textbf{OCR-4}/\textbf{VQA-5}/\textbf{Avg.} report task-group and four-backbone averages. \textbf{Bold}/\underline{underline} mark best/second-best compressed accuracy.}
\label{tab:main_results}
\setlength{\tabcolsep}{2.1pt}
\resizebox{\textwidth}{!}{%
\begin{tabular}{l|c|cc cc cc cc|cc|cc}
\toprule
\multirow{2}{*}{\textbf{Method}} & \multirow{2}{*}{\textbf{Eff.}} & \multicolumn{2}{c}{\textbf{LLaDA-V}} & \multicolumn{2}{c}{\textbf{LaViDa}} & \multicolumn{2}{c}{\textbf{Dream-VL}} & \multicolumn{2}{c|}{\textbf{Nemotron-VLM}} & \textbf{OCR-4} & \textbf{VQA-5} & \multicolumn{2}{c}{\textbf{Avg.}} \\
\cmidrule(lr){3-4}\cmidrule(lr){5-6}\cmidrule(lr){7-8}\cmidrule(lr){9-10}\cmidrule(lr){11-11}\cmidrule(lr){12-12}\cmidrule(lr){13-14}
 & & Acc$\Uparrow$ & Lat$\Downarrow$ & Acc$\Uparrow$ & Lat$\Downarrow$ & Acc$\Uparrow$ & Lat$\Downarrow$ & Acc$\Uparrow$ & Lat$\Downarrow$ & Acc$\Uparrow$ & Acc$\Uparrow$ & Acc$\Uparrow$ & Lat$\Downarrow$ \\
\midrule
Dense & 0.0\% & 57.76 & 6.63 & 53.00 & 1.72 & 72.65 & 2.23 & 64.53 & 1.83 & 71.07 & 54.72 & 61.98 & 3.10 \\
\midrule
\multicolumn{14}{l}{\textit{AR \& Input Methods}} \\
FastV & 84.3\% & 22.91\otloss{34.85} & 1.67\otspeed{3.96} & 29.43\otloss{23.57} & 0.95\otspeed{1.81} & 41.94\otloss{30.71} & 0.84\otspeed{2.65} & 38.00\otloss{26.52} & 0.75\otspeed{2.44} & 21.67\otloss{49.40} & 42.20\otloss{12.52} & 33.07\otloss{28.91} & 1.05\otspeed{2.94} \\
TRIM-Input & 90.0\% & 29.88\otloss{27.88} & 1.63\otspeed{4.06} & 32.66\otloss{20.34} & 0.93\otspeed{1.85} & 41.64\otloss{31.00} & 0.77\otspeed{2.91} & 37.51\otloss{27.02} & 0.71\otspeed{2.57} & 24.70\otloss{46.37} & 44.00\otloss{10.71} & 35.42\otloss{26.56} & 1.01\otspeed{3.07} \\
DivPrune & 90.0\% & 29.76\otloss{28.01} & 1.45\otspeed{4.56} & 31.77\otloss{21.23} & 0.89\otspeed{1.93} & 49.59\otloss{23.06} & 0.75\otspeed{2.97} & 43.74\otloss{20.78} & 0.70\otspeed{2.63} & 31.44\otloss{39.63} & 44.53\otloss{10.19} & 38.71\otloss{23.27} & 0.95\otspeed{3.27} \\
SparseVLM & 72.1\% & 26.66\otloss{31.10} & 2.52\otspeed{2.63} & 32.83\otloss{20.17} & 1.13\otspeed{1.53} & 61.08\otloss{11.57} & 1.19\otspeed{1.86} & 54.08\otloss{10.45} & 1.03\otspeed{1.78} & 40.17\otloss{30.90} & 46.46\otloss{8.26} & 43.66\otloss{18.32} & 1.47\otspeed{2.11} \\
ToMe-Input & 90.0\% & 33.72\otloss{24.04} & 1.47\otspeed{4.52} & 36.99\otloss{16.02} & 0.88\otspeed{1.96} & 45.12\otloss{27.53} & 0.75\otspeed{2.96} & 42.45\otloss{22.08} & 0.69\otspeed{2.66} & 31.78\otloss{39.29} & 45.80\otloss{8.92} & 39.57\otloss{22.42} & 0.95\otspeed{3.28} \\
\midrule
\multicolumn{14}{l}{\textit{Vision-Encoder Hybrids}} \\
VisionZip & 90.0\% & 40.41\otloss{17.35} & 1.48\otspeed{4.47} & 39.99\otloss{13.01} & 0.89\otspeed{1.95} & 55.64\otloss{17.01} & 0.77\otspeed{2.88} & 40.91\otloss{23.62} & 0.71\otspeed{2.56} & 40.91\otloss{30.16} & 46.90\otloss{7.82} & 44.24\otloss{17.75} & 0.96\otspeed{3.22} \\
PruMerge & 90.0\% & 41.50\otloss{16.26} & 1.48\otspeed{4.50} & \underline{40.66}\otloss{12.34} & 0.89\otspeed{1.94} & 56.53\otloss{16.12} & 0.77\otspeed{2.89} & 42.40\otloss{22.13} & 0.71\otspeed{2.56} & 42.96\otloss{28.10} & \underline{47.12}\otloss{7.60} & 45.27\otloss{16.71} & 0.96\otspeed{3.23} \\
\midrule
\multicolumn{14}{l}{\textit{dVLM Methods}} \\
D\textsuperscript{3}ToM & 74.3\% & 27.90\otloss{29.87} & 2.20\otspeed{3.02} & 34.00\otloss{19.00} & 1.01\otspeed{1.71} & 41.82\otloss{30.83} & 0.99\otspeed{2.25} & 48.78\otloss{15.74} & 0.86\otspeed{2.12} & 31.41\otloss{39.66} & 43.50\otloss{11.22} & 38.13\otloss{23.86} & 1.26\otspeed{2.45} \\
SVTP & 90.5\% & 34.92\otloss{22.84} & 1.42\otspeed{4.68} & 32.92\otloss{20.09} & 0.88\otspeed{1.95} & 42.28\otloss{30.37} & 0.72\otspeed{3.09} & 37.38\otloss{27.15} & 0.68\otspeed{2.67} & 27.07\otloss{44.00} & 44.72\otloss{10.00} & 36.88\otloss{25.11} & 0.93\otspeed{3.35} \\
LLaDA-FastV & 87.3\% & 35.04\otloss{22.72} & 1.59\otspeed{4.17} & 33.74\otloss{19.27} & 0.91\otspeed{1.90} & 54.86\otloss{17.78} & 0.79\otspeed{2.84} & 56.79\otloss{7.73} & 0.71\otspeed{2.56} & 44.29\otloss{26.78} & 45.77\otloss{8.95} & 45.11\otloss{16.87} & 1.00\otspeed{3.11} \\
RedVTP & 84.4\% & \underline{48.99}\otloss{8.77} & 1.77\otspeed{3.74} & 33.19\otloss{19.81} & 0.97\otspeed{1.78} & \underline{63.18}\otloss{9.47} & 0.88\otspeed{2.53} & \underline{60.10}\otloss{4.43} & 0.83\otspeed{2.21} & \underline{57.11}\otloss{13.95} & 46.77\otloss{7.95} & \underline{51.36}\otloss{10.62} & 1.11\otspeed{2.79} \\
\midrule
\rowcolor{oursblue} \textbf{ReVC (Ours)} & 83.8\% & \textbf{55.25}\otloss{2.51} & 1.84\otspeed{3.60} & \textbf{50.87}\otloss{2.14} & 1.01\otspeed{1.71} & \textbf{71.80}\otloss{0.85} & 0.91\otspeed{2.44} & \textbf{63.94}\otloss{0.58} & 0.82\otspeed{2.22} & \textbf{69.05}\otloss{2.01} & \textbf{53.59}\otloss{1.12} & \textbf{60.46}\otloss{1.52} & 1.15\otspeed{2.71} \\
\bottomrule
\end{tabular}%
}
\end{table*}

\cref{eq:revc_transport_unit} exposes the exact source of approximation error in LRT: replacing the full-resolution contextual update $\bm{\Delta}_{t,q}^{H}$ with its compressed counterpart $\bm{\Delta}_{t,q}^{S}$.
Define this \emph{visual--context interaction drift} as $\bm{\xi}_{t,q} := \bm{\Delta}_{t,q}^{S} - \bm{\Delta}_{t,q}^{H} = \bm{r}_q - \bm{\delta}_{t,q}(S)$ and the centered logit error as $\bm{e}_{t,q}(\alpha) := P(\hat{\bm{z}}_{t,q}(\alpha) - \bm{z}_{t,q}^{H}) = \alpha\bm{r}_q - \bm{\delta}_{t,q}(S)$.
We next characterize how LRT separates static reference bias from contextual interaction drift at a shared state and how this drift governs predictive KL divergence and discrete token decisions (proofs and extensions in Appendix~\ref{app:proofs}).

\begin{proposition}[Reference Consistency and Interaction Drift]
  \label{prop:error_decomp}
  At a shared answer state $\bm{y}^{(t-1)}$ ($q \in \mathcal{M}_t$) over a shared finite vocabulary $V$, scaled transport satisfies
  \begin{equation}
    \bm{e}_{t,q}(\alpha) = \bm{\xi}_{t,q} + (\alpha - 1)\bm{r}_q, \qquad \bm{e}_{1,q}(\alpha) = (\alpha - 1)\bm{r}_q.
    \label{eq:ref_consistency}
  \end{equation}
  Whenever $\bm{r}_q \ne \bm{0}$, unit transport ($\alpha = 1$) is the unique scalar restoring $p_{1,q}^{H}$ identically at $\bm{y}^{(0)}$, and for $t \ge 2$ it cancels the measured Step~1 compression bias so that $\bm{e}_{t,q}(1) = \bm{\xi}_{t,q}$, recovering $p_{t,q}^{H}$ identically iff $\bm{\xi}_{t,q} = \bm{0}$.
\end{proposition}

\cref{prop:error_decomp} clarifies ReVC's division of labor: once LRT removes the static Step~1 compression discrepancy, token-space compression only needs to track contextual updates rather than reconstruct fine visual details from scratch (\cref{sec:exp-plugins}).
Keeping each block's first step uncompressed in multi-block decoding recalibrates compression bias under the committed prefix (Appendix~\ref{app:proof_prop}).

\begin{theorem}[Probability-Weighted Interaction Error]
  \label{thm:trajectory}
  Under the conditions of \cref{prop:error_decomp}, let $p_{t,q}^{(u)} := \operatorname{softmax}(\bm{z}_{t,q}^{H} + u\,\bm{\xi}_{t,q})$ for $u \in [0, 1]$.
  Then unit LRT satisfies the exact path-integral identity
  \begin{equation}
    D_{\mathrm{KL}}\!\left(p_{t,q}^{H}\,\big\|\,\hat{p}_{t,q}\right) = \int_0^1 (1 - u)\,\operatorname{Var}_{p_{t,q}^{(u)}}(\bm{\xi}_{t,q})\,du.
    \label{eq:kl_path_integral}
  \end{equation}
  For a unique full-resolution winner $v_{t,q}^\star = \arg\max_{v \in V} z_{t,q}^{H}(v)$, unit LRT preserves $v_{t,q}^\star$ as the unique maximizer of $\hat{\bm{z}}_{t,q}(1)$ iff, for all $v \ne v_{t,q}^\star$,
  \begin{equation}
    \xi_{t,q}(v) - \xi_{t,q}(v_{t,q}^\star) < z_{t,q}^{H}(v_{t,q}^\star) - z_{t,q}^{H}(v).
    \label{eq:pairwise_margin}
  \end{equation}
\end{theorem}

Whereas uniform squared centered logit error $\|\bm{\xi}_{t,q}\|_2^2 = |V|\operatorname{Var}_{\mathrm{Unif}(V)}(\bm{\xi}_{t,q})$ weights all $|V| > 10^5$ vocabulary tokens equally, \cref{thm:trajectory} shows that \emph{predictive KL error and discrete token decisions depend only on interaction drift along the active probability path $p_{t,q}^{(u)}$ and pairwise competitor margins}.
This separation explains why uniform $\ell_2$ shrinkage can lower global $\ell_2$ while hurting accuracy (Appendices~\ref{app:proof_prop} and~\ref{app:alpha_star_emp}), underpins trajectory and sparse-support bounds (Appendices~\ref{app:proof_thm} and~\ref{app:sparse_theory}), and characterizes late-step drift on long outputs.

\section{Experiments}
\label{sec:exp}

\providecommand{\revcfigtwowidth}{0.98\textwidth}
\begin{figure*}[t]
  \centering
  \includegraphics[width=\revcfigtwowidth]{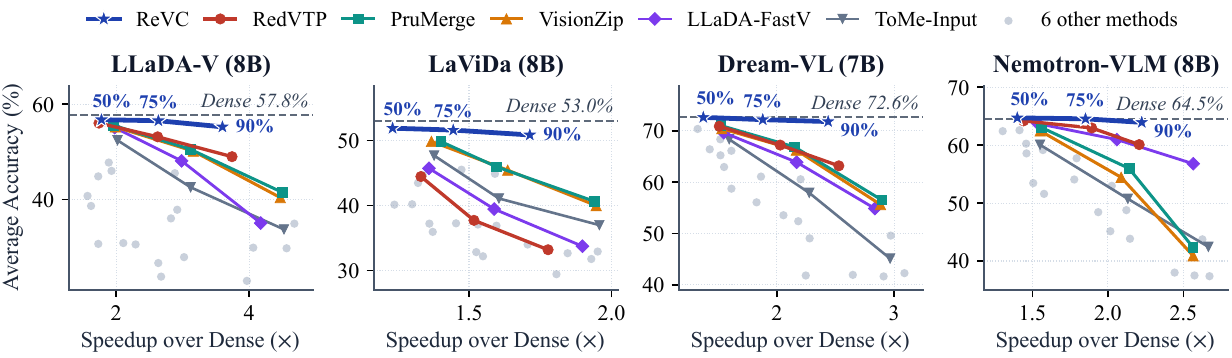}
  \caption{Accuracy--speedup trade-offs at mild ($50\%$), moderate ($75\%$), and aggressive ($90\%$) nominal compression across four dVLMs over nine benchmarks (end-to-end speedup over Dense, where upper-right is better). Dashed lines mark Dense accuracy and gray dots denote the remaining six comparison methods. ReVC leads the high-accuracy Pareto frontier on every backbone, keeping a nearly flat accuracy curve down to $90\%$ compression while token-only methods drop sharply under aggressive budgets.}
  \label{fig:pareto}
\end{figure*}

We evaluate ReVC across four dVLMs on nine benchmarks and two long-sequence tasks around four main questions:
\begin{enumerate}
  \setlength{\itemsep}{0pt}
  \item[\textbf{Q1:}] Does ReVC improve the accuracy--latency trade-off over existing compression methods across backbones, compression ratios, and long-sequence generation?
  \item[\textbf{Q2:}] How do individual modules and hyperparameters affect the behavior and performance of ReVC?
  \item[\textbf{Q3:}] Does ReVC act as a general framework where LRT improves accuracy across other visual compressors?
  \item[\textbf{Q4:}] Does ReVC adapt cleanly to accelerated decoding strategies and batched prefix-KV caching?
\end{enumerate}

\subsection{Experimental Settings}
\label{sec:exp-setup}

\begin{table*}[t]
\centering
\caption{Multi-block long-sequence generation ($L = 128$, block size $W = 32$, $T = 64$, $90\%$ nominal compression) averaged across four dVLMs on COCO-CHAIR and MathVista-CoT (Appendix~\ref{app:long_seq}). RedVTP and ReVC refresh per block. Subscripts show drops from Dense on \textbf{Recall}/\textbf{Acc}, \textbf{Lat} is latency (s), \textbf{Spd.} is speedup, and \textbf{bold}/\underline{underline} mark best/second-best compressed results.}
\label{tab:long_seq}
\vspace{2pt}
{\small
\setlength{\tabcolsep}{5.2pt}
\begin{tabular}{l|c|ccccc|ccc}
\toprule
\multirow{2}{*}{\textbf{Method}} & \multirow{2}{*}{\textbf{Eff.}} & \multicolumn{5}{c|}{\textbf{COCO-CHAIR}} & \multicolumn{3}{c}{\textbf{MathVista-CoT}} \\
\cmidrule(lr){3-7}\cmidrule(lr){8-10}
 & & $\text{CHAIR}_S\Downarrow$ & $\text{CHAIR}_I\Downarrow$ & Recall$\Uparrow$ & Lat$\Downarrow$ & Spd. & Acc$\Uparrow$ & Lat$\Downarrow$ & Spd. \\
\midrule
Dense & 0.0\% & 46.83 & 24.52 & 70.16 & 8.49 & 1.00$\times$ & 42.20 & 8.33 & 1.00$\times$ \\
\midrule
FastV & 84.3\% & 59.08 & 46.70 & 39.36\otloss{30.80} & 3.65 & 2.32$\times$ & 24.90\otloss{17.30} & 3.81 & 2.18$\times$ \\
ToMe-Input & 90.0\% & \underline{44.33} & \underline{26.16} & 58.74\otloss{11.42} & 3.31 & 2.56$\times$ & 27.90\otloss{14.30} & 3.49 & 2.39$\times$ \\
VisionZip & 90.0\% & 47.17 & 27.56 & 57.95\otloss{12.21} & \underline{3.27} & \underline{2.59$\times$} & 29.60\otloss{12.60} & \underline{3.31} & \underline{2.52$\times$} \\
PruMerge & 90.0\% & 50.92 & 29.52 & 57.34\otloss{12.82} & \textbf{3.26} & \textbf{2.60$\times$} & 31.00\otloss{11.20} & \textbf{3.30} & \textbf{2.52$\times$} \\
LLaDA-FastV & 87.3\% & 52.33 & 34.11 & 48.71\otloss{21.44} & 3.36 & 2.52$\times$ & 27.40\otloss{14.80} & 3.51 & 2.37$\times$ \\
RedVTP & 84.4\% & 49.42 & 28.78 & \underline{60.78}\otloss{9.38} & 4.10 & 2.07$\times$ & \underline{32.00}\otloss{10.20} & 4.17 & 1.99$\times$ \\
\midrule
\rowcolor{oursblue} \textbf{ReVC (Ours)} & 83.8\% & \textbf{44.00} & \textbf{24.00} & \textbf{64.16}\otloss{5.99} & 4.20 & 2.02$\times$ & \textbf{39.90}\otloss{2.30} & 4.26 & 1.96$\times$ \\
\bottomrule
\end{tabular}%
}
\end{table*}

\noindent\textbf{Backbones, benchmarks, and metrics.}
We evaluate four open-source dVLMs spanning distinct visual conditioning designs: LLaDA-V 8B~\citep{lladav}, LaViDa 8B~\citep{lavida}, Dream-VL 7B~\citep{dreamvl}, and Nemotron-VLM 8B~\citep{nemotronvlm}.
Default evaluation runs deterministic temperature-zero decoding ($L = W = 32$, $T = 16$) on RTX PRO 5000 48\,GB GPUs (full-resolution decoding denoted Dense).
Q1 covers OCR-4 (DocVQA~\citep{docvqa}, InfographicVQA~\citep{infovqa}, ChartQA~\citep{chartqa}, TextVQA~\citep{textvqa}), VQA-5 (AI2D~\citep{ai2d}, RealWorldQA~\citep{realworldqa}, MMStar~\citep{mmstar}, MathVista~\citep{mathvista}, MMMU~\citep{mmmu}), and two multi-block tasks ($L = 128$, $W = 32$, $T = 64$): COCO-CHAIR~\citep{chair} and MathVista-CoT~\citep{mathvista} (Appendix~\ref{app:setup_datasets}).
Q2--Q4 use ChartQA, MMStar, and RealWorldQA unless noted.
We report unweighted mean accuracy ($0$--$100$), end-to-end latency, and aggregate speedup (mean Dense over mean method latency), with full breakdowns in Appendices~\ref{app:setup}--\ref{app:per_dataset}.

\noindent\textbf{Comparison methods and ReVC setting.}
We compare eleven visual token compression methods across three families: AR and input methods (FastV~\citep{fastv}, TRIM-Input~\citep{trim}, DivPrune~\citep{divprune}, SparseVLM~\citep{sparsevlm}, ToMe-Input~\citep{tome}), vision-encoder hybrids (VisionZip~\citep{visionzip}, PruMerge~\citep{prumerge}), and dVLM methods (D\textsuperscript{3}ToM~\citep{d3tom}, SVTP~\citep{drama}, LLaDA-FastV~\citep{lladafastv}, RedVTP~\citep{redvtp}) under matched prompts, official scorers, and $50\%$, $75\%$, and $90\%$ nominal compression ($1-r$, $r \in \{0.50, 0.25, 0.10\}$), reporting effective compression across forwards/layers (Appendices~\ref{app:setup_protocol},~\ref{app:setup_baselines}).
Default ReVC sets boundary step $b = 1$, upper-half SGP scoring $\mathcal{L}_{\mathrm{upper}}$ (\cref{eq:revc_salience}), and unit residual scale $\alpha = 1$ across all four backbones without tuning (Appendix~\ref{app:setup_protocol}).

\subsection{Main Results}
\label{sec:exp-main}

\begin{table*}[t]
\centering
\caption{Ablation study of ReVC at $90\%$ nominal compression across four dVLMs on ChartQA, MMStar, and RealWorldQA (Appendix~\ref{app:per_dataset_q2}). Subscripts report accuracy drops from default ReVC (shaded), and bold marks the best compressed score.}
\label{tab:ablation}
\setlength{\tabcolsep}{3.4pt}
\resizebox{\textwidth}{!}{%
\begin{tabular}{l|cccc ccc|c}
\toprule
\multirow{2}{*}{\textbf{Variant}} & \multicolumn{4}{c}{\textbf{Backbones}} & \multicolumn{3}{c|}{\textbf{Benchmarks}} & \multirow{2}{*}{\textbf{Average $\Uparrow$}} \\
\cmidrule(lr){2-5}\cmidrule(lr){6-8}
 & LLaDA-V & LaViDa & Dream-VL & Nemotron-VLM & ChartQA & MMStar & RealWorldQA & \\
\midrule
Dense ($T=16$) & 55.37 & 55.14 & 70.78 & 63.78 & 77.70 & 49.14 & 56.96 & 61.27 \\
\midrule
w/o LRT ($T=16$) & 44.53\otloss{7.49} & 33.72\otloss{19.76} & 63.72\otloss{5.61} & 60.22\otloss{3.01} & 59.70\otloss{15.34} & 40.63\otloss{6.92} & 51.31\otloss{4.64} & 50.55\otloss{8.97} \\
w/o LRT ($T=17$, forward-matched) & 44.58\otloss{7.44} & 34.26\otloss{19.21} & 63.72\otloss{5.61} & 60.19\otloss{3.05} & 59.74\otloss{15.30} & 40.76\otloss{6.80} & 51.57\otloss{4.38} & 50.69\otloss{8.83} \\
Direct Logit Interp.\ ($\lambda=0.50$, $T=16$) & 50.69\otloss{1.33} & 49.20\otloss{4.28} & 68.63\otloss{0.69} & 63.23$_{{\color{gray!75!black}\scriptstyle 0.00}}$ & 73.57\otloss{1.47} & 45.80\otloss{1.75} & 54.44\otloss{1.50} & 57.94\otloss{1.58} \\
Static Step~1 Prior ($\hat{\bm{z}}_{t,q}=\bm{z}_{1,q}^H$) & 42.47\otloss{9.55} & 53.15\otloss{0.33} & 68.49\otloss{0.84} & 62.32\otloss{0.91} & 71.90\otloss{3.14} & 44.26\otloss{3.30} & 53.66\otloss{2.29} & 56.61\otloss{2.91} \\
Mismatched-Support Residual & 49.80\otloss{2.22} & 50.19\otloss{3.29} & 66.88\otloss{2.44} & 62.70\otloss{0.53} & 70.33\otloss{4.71} & 47.11\otloss{0.44} & 54.74\otloss{1.21} & 57.39\otloss{2.12} \\
Permuted-Position Residual & 41.91\otloss{10.11} & 32.78\otloss{20.70} & 63.88\otloss{5.44} & 60.75\otloss{2.49} & 56.93\otloss{18.11} & 41.84\otloss{5.72} & 50.72\otloss{5.23} & 49.83\otloss{9.69} \\
\midrule
\rowcolor{oursblue} \textbf{ReVC (SGP + LRT)} & \textbf{52.02} & \textbf{53.48} & \textbf{69.33} & \textbf{63.23} & \textbf{75.04} & \textbf{47.56} & \textbf{55.95} & \textbf{59.51} \\
\bottomrule
\end{tabular}%
}
\end{table*}

\noindent\textbf{To answer Q1.}
\cref{tab:main_results} exposes a sharp task- and architecture-dependent failure pattern across existing methods at $90\%$ nominal compression.
AR and input pruners drop sharply on OCR-4 ($-30.90$ to $-49.40$) because aggressive dropping removes small text regions, while vision-encoder hybrids retain coarse semantics on VQA-5 yet blur fine text on OCR-4 ($-28.10$ to $-30.16$).
Even RedVTP---which keeps Step~1 uncompressed and leads all comparison methods ($51.36$ vs.\ Dense $61.98$)---discards Step~1 logits and forces later steps to re-predict fine details from shortened tokens, losing $13.95$ points on OCR-4 and $19.81$ on LaViDa ($68$ retained tokens after $2\times 2$ pooling, Appendix~\ref{app:arch}).
By decoupling fine-detail preservation into logit space, \emph{ReVC leads every backbone and task group}, reaching $60.46$ ($+9.10$ points, $17.7\%$ relative over RedVTP, $97.5\%$ of Dense, $+6.24$ on the other three backbones) at $2.71\times$ aggregate speedup ($2.40\times$ geomean) while cutting worst backbone-mean loss from $19.81$ to $2.51$.
Across compression ratios (\cref{fig:pareto}, Appendix~\ref{app:per_dataset_q1}), ReVC stays nearly flat ($99.2\%$, $98.8\%$, and $97.5\%$ retention at $50\%$, $75\%$, and $90\%$), so \emph{ReVC at $90\%$ ($60.46$, $1.15$\,s) dominates RedVTP at $75\%$ ($55.27$, $1.43$\,s)} in both accuracy and speed.

\cref{tab:long_seq} evaluates multi-block generation ($L = 128$, $W = 32$, $T = 64$, $90\%$ compression), where RedVTP and ReVC refresh per block (Appendix~\ref{app:long_seq}).
Without logit recovery, pruning and merging hallucinate or lose recall on COCO-CHAIR and drop $10.20$--$17.30$ points on MathVista-CoT.
Per-block logit anchoring mitigates both: among compared compressors, ReVC has the lowest hallucination ($\text{CHAIR}_S = 44.00$, $\text{CHAIR}_I = 24.00$, $12.1\%$ vs.\ $4.0\%$ $4$-gram repetition), highest Recall ($64.16$ vs.\ $70.16$), and $94.5\%$ MathVista-CoT retention ($39.90$, $+7.90$--$10.30$ over RedVTP, PruMerge, and VisionZip) at $1.96\times$--$2.02\times$ speedup ($1.61\times$--$1.67\times$ geomean).
Overall, \textbf{\textit{ReVC advances the accuracy--latency frontier across budgets, backbones, and long-sequence tasks}}, answering Q1.

\begin{table}[!t]
\centering
\caption{LRT across five post-Step~1 visual compressors at $90\%$ nominal compression across four dVLMs on ChartQA, MMStar, and RealWorldQA (paired timing, Appendix~\ref{app:per_dataset_q3}). Subscripts show LRT accuracy gains, shading marks default SGP, and bold marks highest accuracy with LRT and lowest latency.}
\label{tab:plugins}
\vspace{2pt}
{\footnotesize
\setlength{\tabcolsep}{3.5pt}
\resizebox{\columnwidth}{!}{%
\begin{tabular}{l|cc|c}
\toprule
\textbf{Visual Compressor} & \textbf{w/o LRT} & \textbf{w/ LRT $\Uparrow$} & \textbf{Lat (s)} \\
\midrule
Dense ($T=16$) & \multicolumn{2}{c|}{61.27} & 2.72 \\
\midrule
Query-Weighted SGP & 51.33 & \textbf{59.79}\otgain{8.46} & 1.07 \\
RedVTP & 46.72 & 59.63\otgain{12.92} & 1.08 \\
ToMe & 39.13 & 58.95\otgain{19.82} & \textbf{1.05} \\
Random (3 seeds) & 38.68{\scriptsize$\pm$0.34} & 58.52{\scriptsize$\pm$0.21}\otgain{19.84} & 1.07 \\
\midrule
\rowcolor{oursblue} \textbf{SGP (Default)} & 50.55 & 59.51\otgain{8.97} & 1.07 \\
\bottomrule
\end{tabular}%
}
}
\end{table}

\subsection{Ablation and Hyperparameter Analysis}
\label{sec:exp-ablation}

\begin{table*}[!t]
\centering
\caption{Adaptation of ReVC at $90\%$ nominal compression (Appendix~\ref{app:per_dataset_q4}). \textbf{(a)} Accelerated decoding ($T = 8$; confidence $\tau = 0.9$, \textbf{Conf.}) on full-split ChartQA, MMStar, and RealWorldQA (Dense speedups in subscripts). \textbf{(b)} Synchronized batched prefix-KV caching ($L = W = 64$, $T = 64$) on DocVQA, InfographicVQA, and RealWorldQA: accuracy ($n=256$/task) for Dense, pre-Step~1 (\textbf{VZip}: VisionZip, \textbf{PMrg}: PruMerge), post-Step~1 \textbf{SGP}, and \textbf{ReVC}; $B_{\max}$, KV at $B_{\max}^{\text{Dense}}$, and \textbf{TPS} (\textbf{P+D}: prefill+decode) use BF16 ReVC.}
\label{tab:composability}
\vspace{2pt}
{\footnotesize
\setlength{\tabcolsep}{5.2pt}
\resizebox{\textwidth}{!}{%
\begin{tabular}{l|cc cc cc cc|cc}
\toprule
\multicolumn{11}{l}{\textbf{(a) Accelerated Decoding Adaptation (ChartQA, MMStar, and RealWorldQA, $L = W = 32$)}} \\
\midrule
\multirow{2}{*}{\textbf{Configuration}} & \multicolumn{2}{c}{\textbf{LLaDA-V}} & \multicolumn{2}{c}{\textbf{LaViDa}} & \multicolumn{2}{c}{\textbf{Dream-VL}} & \multicolumn{2}{c|}{\textbf{Nemotron-VLM}} & \multicolumn{2}{c}{\textbf{Average}} \\
\cmidrule(lr){2-3}\cmidrule(lr){4-5}\cmidrule(lr){6-7}\cmidrule(lr){8-9}\cmidrule(lr){10-11}
 & Acc$\Uparrow$ & Lat$\Downarrow$ & Acc$\Uparrow$ & Lat$\Downarrow$ & Acc$\Uparrow$ & Lat$\Downarrow$ & Acc$\Uparrow$ & Lat$\Downarrow$ & Acc$\Uparrow$ & Lat$\Downarrow$ \\
\midrule
Dense ($T=16$) & 55.37 & 6.62 & 55.14 & 1.73 & 70.78 & 1.57 & 63.78 & 1.77 & 61.27 & 2.92 \\
Dense ($T=8$) & 54.40 & 3.18\otspeed{2.08} & 54.62 & 0.92\otspeed{1.89} & 70.41 & 0.91\otspeed{1.73} & 63.50 & 0.92\otspeed{1.93} & 60.74 & 1.48\otspeed{1.97} \\
Dense + Conf. ($\tau=0.9$) & 56.44 & 5.94\otspeed{1.11} & 55.83 & 0.34\otspeed{5.06} & 71.15 & 0.40\otspeed{3.91} & 63.75 & 1.69\otspeed{1.05} & 61.79 & 2.09\otspeed{1.40} \\
\midrule
ReVC ($T=16$) & 52.02 & 1.79\otspeed{3.69} & 53.48 & 1.01\otspeed{1.71} & 69.33 & 0.75\otspeed{2.09} & 63.23 & 0.81\otspeed{2.18} & 59.51 & 1.09\otspeed{2.68} \\
ReVC ($T=8$) & 52.46 & \textbf{1.32}\otspeed{5.02} & 53.65 & 0.62\otspeed{2.82} & \textbf{69.77} & 0.50\otspeed{3.12} & \textbf{63.36} & \textbf{0.50}\otspeed{3.52} & 59.81 & \textbf{0.73}\otspeed{3.98} \\
\rowcolor{oursblue} ReVC + Conf. ($\tau=0.9$) & \textbf{53.37} & 1.83\otspeed{3.61} & \textbf{54.40} & \textbf{0.33}\otspeed{5.33} & 69.67 & \textbf{0.33}\otspeed{4.69} & 62.94 & 0.79\otspeed{2.24} & \textbf{60.09} & 0.82\otspeed{3.56} \\
\bottomrule
\end{tabular}%
}

\vspace{2pt}
\setlength{\tabcolsep}{2.6pt}
\resizebox{\textwidth}{!}{%
\begin{tabular}{l|ccccc|cc|cc|cc|cc}
\toprule
\multicolumn{14}{l}{\textbf{(b) High-Resolution Batched Prefix-KV Caching Adaptation (DocVQA, InfographicVQA, and RealWorldQA, $L = W = 64$, $T = 64$)}} \\
\midrule
\multirow{2}{*}{\textbf{Backbone}} & \multicolumn{5}{c|}{\textbf{Acc ($n=256$/task) $\Uparrow$}} & \multicolumn{2}{c|}{\textbf{Max Batch $B_{\max}$ $\Uparrow$}} & \multicolumn{2}{c|}{\textbf{Prefix-KV (GiB) $\Downarrow$}} & \multicolumn{2}{c|}{\textbf{Dec.\ TPS $\Uparrow$}} & \multicolumn{2}{c}{\textbf{P+D TPS $\Uparrow$}} \\
\cmidrule(lr){2-6}\cmidrule(lr){7-8}\cmidrule(lr){9-10}\cmidrule(lr){11-12}\cmidrule(lr){13-14}
 & Den. & VZip & PMrg & SGP & ReVC & Den. & ReVC & Den. & ReVC & Den. & ReVC & Den. & ReVC \\
\midrule
LLaDA-V (MHA) & 61.74 & 35.73 & 39.10 & 61.03 & \textbf{61.98} & 13.3 & \textbf{64.0}\otspeed{4.80} & 24.38 & \textbf{3.33} {\scriptsize(-86.3\%)} & 117.8 & \textbf{160.2}\otspeed{1.36} & 70.0 & \textbf{80.2}\otspeed{1.15} \\
LaViDa (MHA) & 48.81 & 33.76 & 33.94 & \textbf{49.17} & 48.76 & 53.3 & \textbf{128.0}\otspeed{2.40} & 20.61 & \textbf{4.46} {\scriptsize(-78.3\%)} & 77.3 & \textbf{131.6}\otspeed{1.70} & 69.4 & \textbf{108.3}\otspeed{1.56} \\
Dream-VL (GQA) & 81.07 & 60.42 & 60.57 & 80.51 & \textbf{81.26} & 106.7 & \textbf{256.0}\otspeed{2.40} & 15.15 & \textbf{1.72} {\scriptsize(-88.7\%)} & 158.6 & \textbf{179.4}\otspeed{1.13} & 99.3 & \textbf{105.0}\otspeed{1.06} \\
Nemotron-VLM (GQA) & 67.27 & 35.35 & 38.70 & 65.57 & \textbf{67.74} & 85.3 & \textbf{256.0}\otspeed{3.00} & 16.60 & \textbf{2.53} {\scriptsize(-84.8\%)} & 145.0 & \textbf{156.6}\otspeed{1.08} & 106.5 & \textbf{110.8}\otspeed{1.04} \\
\midrule
\rowcolor{oursblue} \textbf{4-Model Mean} & 64.72 & 41.31 & 43.08 & 64.07 & \textbf{64.94} & 64.7 & \textbf{176.0}\otspeed{2.72} & 19.19 & \textbf{3.01} {\scriptsize(-84.3\%)} & 124.7 & \textbf{157.0}\otspeed{1.26} & 86.3 & \textbf{101.1}\otspeed{1.17} \\
\bottomrule
\end{tabular}%
}
}
\end{table*}

\noindent\textbf{To answer Q2.}
\cref{tab:ablation} isolates three behavioral mechanisms at $90\%$ nominal compression (Appendix~\ref{app:per_dataset_q2}).
First, \emph{subtracting a matched compressed reference preserves contextual updates beyond extra forwards or unreferenced blending}: removing LRT drops $8.97$ points, matching forwards without LRT ($T = 17$) recovers $0.14$, and direct logit interpolation ($\lambda \in \{0.50, 0.75\}$, $T=16$) nears ReVC on $L=32$ ($-1.58$ and $-0.72$) yet degrades sharply on $L=128$ (MathVista-CoT $39.90 \to 33.80$/$28.80$, Recall $64.16 \to 59.30$/$45.07$, $4$-gram repetition $12.1\% \to 28.6\%$/$56.6\%$, Appendix~\ref{app:per_dataset_q2}).
Second, \emph{Step~1 anchors suffice for concise answers whereas contextual updates drive multi-token generation}: freezing Step~1 logits (Static Step~1 Prior, $\hat{\bm{z}}_{t,q} = \bm{z}_{1,q}^{H}$, $0.18$--$0.75$\,s standalone) trails ReVC by $0.33$--$0.91$ points on short-answer backbones, yet loses $9.55$ points on multi-word LLaDA-V and collapses on $L=128$ (Recall $64.16 \to 19.59$, MathVista-CoT $39.90 \to 14.50$, Appendix~\ref{app:per_dataset_q2}).
Third, \emph{position alignment anchors recovery while support alignment refines updates}: permuting positions removes recovery ($-9.69$), while mismatched visual supports still retain $+6.85$ over uncorrected SGP.

Sensitivity sweeps (Appendix~\ref{app:sensitivity}) confirm robustness under fixed defaults: accuracy varies by $1.45$ points across $r \in [0.05, 0.50]$ ($96.8\%$--$99.2\%$ of Dense) and $0.30$ points across $\alpha \in [0.75, 1.25]$, while $b > 1$ trades speedup ($2.68\times \to 1.51\times$) for $+0.87$ to $+1.33$ points.
Consistent with \cref{thm:trajectory} (Appendix~\ref{app:alpha_star_emp}), full-vocabulary $\ell_2$ shrinkage cuts global $\ell_2$ error yet degrades active competitor fidelity, whereas unit LRT ($\alpha = 1$) leads Top-$1$ and KL error on committed positions and generation accuracy at $n=256$/task ($59.04$ vs.\ $57.27$ Wiener, $53.51$ linear decay, $50.21$ SGP).
Step~1 salience takes $16.8$\,ms and reference plus LRT add $3.7\%$--$4.5\%$ runtime (Appendix~\ref{app:runtime}).
Overall, \textbf{\textit{LRT anchoring, contextual updates, and position alignment drive ReVC without tuning}}, answering Q2.

\subsection{Generality across Visual Compressors}
\label{sec:exp-plugins}

\noindent\textbf{To answer Q3.}
\cref{tab:plugins} pairs LRT with five fixed post-Step~1 visual compressors---SGP, Query-Weighted SGP, RedVTP~\citep{redvtp}, ToMe~\citep{tome}, and Random (three seeds)---at $90\%$ nominal compression (Appendix~\ref{app:per_dataset_q3}).
First, \emph{LRT acts as a cross-compressor equalizer}: it improves all $20$ compressor--backbone averages ($57/60$ task cells), lifting compressor means by $+8.46$ to $+19.84$ points ($58.52$--$59.79$, narrowing spread from $12.65$ to $1.27$) at $46$--$48$\,ms overhead.
Second, \emph{salience-guided pruning supplies cleaner contextual scaffolds on fine-grained tasks}: with LRT, attention pruners outperform merging and random subsets by $+0.56$ to $+1.27$ points overall (led by ChartQA), while minimal SGP matches Random latency ($1.07$\,s) within $0.28$ points of Query-Weighted SGP.
Overall, \textbf{\textit{LRT generalizes across fixed post-Step~1 compressors while validating minimal SGP as our default compressor}}, answering Q3.

\subsection{Adaptation to Accelerated Decoding and Caching}
\label{sec:exp-composability}

\noindent\textbf{To answer Q4.}
\cref{tab:composability} evaluates accelerated decoding and batched prefix-KV caching separately (Appendix~\ref{app:per_dataset_q4}).
In \cref{tab:composability}(a), pairing ReVC with $T = 8$ or confidence decoding ($\tau = 0.9$, Conf.~\citep{fastdllm}) reaches $3.98\times$ and $3.56\times$ speedup at $59.81$ and $60.09$ accuracy---lifting accuracy over $T=16$ ($59.51$), consistent with Step~1 commits and reduced drift (\cref{thm:trajectory}), at $2.02\times$ and $2.55\times$ the speed of Dense ($T=8$) and Dense + Conf.
Schedule gains follow unmasking dynamics (Appendix~\ref{app:per_dataset_q4}): short-answer LaViDa and Dream-VL exit in $2.4$--$2.8$ steps ($0.33$--$0.40$\,s), while multi-step LLaDA-V and Nemotron-VLM ($15.2$--$15.8$ steps) gain $2.1\times$--$3.2\times$ over Dense + Conf.\ and hit $3.52\times$--$5.02\times$ speedup at $T=8$.

In \cref{tab:composability}(b), under synchronized single-block $64$-token batched prefix-KV caching~\citep{fastdllm} on DocVQA, InfographicVQA, and RealWorldQA ($L = W = 64$, $T = 64$, Appendix~\ref{app:per_dataset_q4}), pre-Step~1 compressors cut prefill cost yet collapse (VisionZip $41.31$, PruMerge $43.08$) since prefill never sees dropped tokens.
Post-Step~1 KV slicing (Cache + SGP) retains full-resolution prefill context in surviving prompt and top-$K$ visual KV states ($64.07$), while one-step cached LRT ($\sim\!1/64$ decode cost) lifts accuracy to match Cache + Dense ($64.94$ vs.\ $64.72$, $+2.17$ over Cache + SGP on Nemotron-VLM where compact prefix KV is rebuilt).
Top-$256$ sparse residuals (Appendix~\ref{app:sparse_theory}) keep $64.87$ accuracy while cutting $B=256$ residual storage from $4.09$\,GiB to $24.0$\,MiB (Appendix~\ref{app:per_dataset_q4}).
With full residuals, KV compression ($-84.3\%$, $2.72\times$ $B_{\max}$) accelerates MHA decode TPS by $1.36\times$--$1.70\times$ ($1.15\times$--$1.56\times$ P+D) and GQA batch capacity by $2.40\times$--$3.00\times$ ($1.08\times$--$1.13\times$ decode, $1.04\times$--$1.06\times$ P+D), averaging $1.17\times$ P+D.
Overall, \textbf{\textit{ReVC adapts cleanly to accelerated decoding and batched prefix-KV caching}}, answering Q4.

\section{Conclusion and Discussion}
\label{sec:conclusion}

\noindent\textbf{Conclusion.}
We formulate compressed dVLM decoding as residual logit estimation and propose ReVC, a training-free framework using \emph{dual-space decoupling} of token compression and logit recovery.
Keeping each decoding block's first step uncompressed anchors unresolved positions in logit space while compressed visual tokens track contextual updates.
At shared states, unit transport cancels reference compression bias so predictive KL divergence and token decisions depend only on probability-weighted interaction drift and competitor margins.
Across four dVLMs on nine benchmarks and two long-sequence tasks, ReVC advances the accuracy--latency frontier across budgets, lifts five post-Step~1 compressors, and adapts to accelerated decoding and batched prefix-KV caching.

\noindent\textbf{Discussion.}
First, keeping Step~1 uncompressed and running one reference forward limits speedup under mild compression ($50\%$), $1$--$2$ step early-exit answers, and prefill-bound GQA caching, suiting moderate-to-aggressive budgets, multi-step decoding, and KV-bound serving.
Second, for $L \gg 128$, triggering refresh from shift norms $\|\bm{\Delta}_{t,q}^{S}\|$ or entropy could cut block-refresh cost.
Third, unshrunk multi-block anchoring raises caption repetition ($12.1\%$ vs.\ $4.0\%$ Dense), and restricting shrinkage to the sparse active-competitor set (\cref{thm:trajectory}) offers a principled way to damp late-step repetition and rationale drift while preserving sharp top-$1$ visual anchors.

\bibliography{references}
\bibliographystyle{icml2027}

\newpage
\appendix
\onecolumn
\renewcommand{\topfraction}{0.90}
\renewcommand{\bottomfraction}{0.80}
\renewcommand{\textfraction}{0.08}
\renewcommand{\floatpagefraction}{0.75}

\section*{Appendix}
\noindent\textbf{Overview of Supplementary Material.}
\begin{itemize}
  \setlength{\itemsep}{1.5pt}
  \setlength{\parskip}{0pt}
  \item \textbf{\hyperref[app:proofs]{Appendix~A} --- Proofs, Theoretical Extensions, and Shrinkage Diagnostics:} Proof of \cref{prop:error_decomp}, refresh recalibration, and Wiener shrinkage (\hyperref[app:proof_prop]{A.1}); proof of \cref{thm:trajectory} and trajectory preservation (\hyperref[app:proof_thm]{A.2}); sparse active-support bounds and forward-KL convexity (\hyperref[app:sparse_theory]{A.3}); empirical shrinkage diagnostics (\hyperref[app:alpha_star_emp]{A.4}).
  \item \textbf{\hyperref[app:setup]{Appendix~B} --- Experimental Setup, Datasets, and Comparison Methods:} Backbones, multi-block Algorithm~\ref{alg:revc}, full-sequence SDPA salience slicing, and effective compression (\hyperref[app:setup_protocol]{B.1}); benchmark splits and metrics (\hyperref[app:setup_datasets]{B.2}); eleven comparison methods (\hyperref[app:setup_baselines]{B.3}).
  \item \textbf{\hyperref[app:arch]{Appendix~C} --- Cross-Architecture Visual Grid and Compression Characteristics:} Token budgets, salience concentration, and degradation profiles across four dVLMs.
  \item \textbf{\hyperref[app:per_dataset]{Appendix~D} --- Per-Backbone and Per-Benchmark Results:} Nine-benchmark Q1 results across $50\%$, $75\%$, and $90\%$ compression (\hyperref[app:per_dataset_q1]{D.1}); multi-block long-sequence generation (\hyperref[app:long_seq]{D.2}); Q2 ablations, direct interpolation, and bootstrap CIs (\hyperref[app:per_dataset_q2]{D.3}); Q3 visual compressor generality (\hyperref[app:per_dataset_q3]{D.4}); Q4 accelerated decoding and batched prefix-KV caching (\hyperref[app:per_dataset_q4]{D.5}).
  \item \textbf{\hyperref[app:sensitivity]{Appendix~E} --- Step~1 Boundary Analysis and Hyperparameter Sensitivity:} Sweeps over retention ratio $r$, residual scale $\alpha$, and compression boundary step $b$.
  \item \textbf{\hyperref[app:runtime]{Appendix~F} --- Runtime Breakdown by Algorithmic Component:} CUDA-event salience/selection timings and paired end-to-end stage latencies.
\end{itemize}
\vspace{4pt}
\section{Proofs, Theoretical Extensions, and Shrinkage Diagnostics}
\label{app:proofs}

We prove \cref{prop:error_decomp} and \cref{thm:trajectory} along with cross-variation telescoping, blockwise refresh recalibration, full multi-step trajectory conditions, sparse active-support residual bounds, and forward-KL convexity, connect Logit Residual Transport (LRT) to masked discrete diffusion~\citep{d3pm,mdlm,llada,dream} and decoding-time logit combination~\citep{dexperts,vcd}, and present empirical diagnostics in Appendix~\ref{app:alpha_star_emp}.
Throughout, we consider finite real-valued logits over a shared vocabulary $V$ before deterministic token selection.

\subsection{Proof of Proposition~\ref{prop:error_decomp}, Refresh Recalibration, and Uniform-$\ell_2$ Surrogate}
\label{app:proof_prop}

\begin{proof}
Let $P(\bm{v}) = \bm{v} - \bar{v}\bm{1}$ denote vocabulary mean-centering over $|V|$ entries, where $\bar{v} = \frac{1}{|V|}\sum_{j=1}^{|V|} v_j$.
Because $P(\bm{r}_q) = \bm{r}_q$ and $\bm{\xi}_{t,q} = \bm{r}_q - \bm{\delta}_{t,q}(S)$, the centered logit error of scaled transport $\hat{\bm{z}}_{t,q}(\alpha) = \bm{z}_{t,q}^{S} + \alpha \bm{r}_q$ rearranges identically to
\begin{equation}
  \bm{e}_{t,q}(\alpha) = \alpha \bm{r}_q - \bm{\delta}_{t,q}(S) = \bm{\xi}_{t,q} + (\alpha - 1)\bm{r}_q.
\end{equation}
At the reference state $\bm{y}^{(0)}$ ($t = 1$), $\bm{\delta}_{1,q}(S) = \bm{r}_q$ gives $\bm{\xi}_{1,q} = \bm{0}$ and $\bm{e}_{1,q}(\alpha) = (\alpha - 1)\bm{r}_q$.
Over finite logits, $\operatorname{softmax}(\hat{\bm{z}}_{1,q}(\alpha)) = p_{1,q}^{H}$ holds if and only if $\hat{\bm{z}}_{1,q}(\alpha) - \bm{z}_{1,q}^{H}$ is a constant shift $c\bm{1}$, which under $P$ holds if and only if $\bm{e}_{1,q}(\alpha) = (\alpha - 1)\bm{r}_q = \bm{0}$.
Hence, whenever $\bm{r}_q \ne \bm{0}$, $\alpha = 1$ is the unique reference-consistent scalar.
At $t \ge 2$ and shared state $\bm{y}^{(t-1)}$, setting $\alpha = 1$ leaves $\bm{e}_{t,q}(1) = \bm{\xi}_{t,q}$, so $\operatorname{softmax}(\hat{\bm{z}}_{t,q}(1)) = p_{t,q}^{H}$ if and only if $\bm{\xi}_{t,q} = \bm{0}$.
\end{proof}

\noindent\textbf{Cross-variation telescoping and blockwise refresh.}
Writing $g_q(\bm{X}, \bm{y}) := P(\bm{z}_q(\bm{X}, \bm{y}))$ for $\bm{X} \in \{\bm{H}, \bm{H}_S\}$, linearity of $P$ telescopes $\bm{\Delta}_{t,q}^{X} = g_q(\bm{X}, \bm{y}^{(t-1)}) - g_q(\bm{X}, \bm{y}^{(0)})$ across intermediate states $\bm{y}^{(0)} \to \dots \to \bm{y}^{(t-1)}$:
\begin{equation}
  \bm{\xi}_{t,q} = \bm{\Delta}_{t,q}^{S} - \bm{\Delta}_{t,q}^{H} = \sum_{s=1}^{t-1} \Big[\big(g_q(\bm{H}_S,\bm{y}^{(s)}) - g_q(\bm{H}_S,\bm{y}^{(s-1)})\big) - \big(g_q(\bm{H},\bm{y}^{(s)}) - g_q(\bm{H},\bm{y}^{(s-1)})\big)\Big].
  \label{eq:app_cross_variation}
\end{equation}
If compression induces a large but context-invariant shift, LRT cancels it completely ($\bm{\xi}_{t,q} = \bm{0}$), whereas even small initial errors can grow if compression alters how logits respond to newly revealed context.
When boundary step $b \ge 1$ is refreshed on a new state (e.g., at each block boundary in multi-block decoding), substituting $\bm{r}_{b,q} = \bm{\delta}_{b,q}(S)$ yields $P(\bm{z}_{t,q}^{S} + \bm{\delta}_{b,q}(S) - \bm{z}_{t,q}^{H}) = \bm{\delta}_{b,q}(S) - \bm{\delta}_{t,q}(S)$, recalibrating the local reference bias to zero at Step~$b$.

\noindent\textbf{Uniform-coordinate $\ell_2$ diagnostic surrogate and Wiener shrinkage.}
For comparison with the probability-weighted KL objective in \cref{eq:problem_formulation}, consider the uniform-coordinate squared centered logit error $E(\alpha) := \|\bm{e}_{t,q}(\alpha)\|_2^2 = |V|\operatorname{Var}_{\mathrm{Unif}(V)}(\bm{e}_{t,q}(\alpha))$.
For $\bm{r}_q \ne \bm{0}$, $E(\alpha)$ is uniquely minimized at $\alpha_{t,q}^\star = \langle \bm{\delta}_{t,q}(S), \bm{r}_q \rangle / \|\bm{r}_q\|_2^2$ and satisfies $E(\alpha) - E(0) = \alpha \|\bm{r}_q\|_2^2 (\alpha - 2\alpha_{t,q}^\star)$, so $E(\alpha) < E(0)$ if and only if $\alpha$ lies strictly between $0$ and $2\alpha_{t,q}^\star$ (at $\alpha = 1$, iff $\alpha_{t,q}^\star > 1/2$, equivalently $\|\bm{\xi}_{t,q}\|_2 < \|\bm{\delta}_{t,q}(S)\|_2$).
Under orthogonal drift ($\langle \bm{\delta}_{t,q}(S), \bm{\xi}_{t,q} \rangle = 0$), substituting $\bm{r}_q = \bm{\delta}_{t,q}(S) + \bm{\xi}_{t,q}$ yields the closed-form Wiener shrinkage law:
\begin{equation}
  \alpha_{t,q}^\star = \frac{\|\bm{\delta}_{t,q}(S)\|_2^2}{\|\bm{\delta}_{t,q}(S)\|_2^2 + \|\bm{\xi}_{t,q}\|_2^2} \in [0, 1].
  \label{eq:app_wiener_shrinkage}
\end{equation}

\subsection{Proof of Theorem~\ref{thm:trajectory}, Confidence Path Integral, and Trajectory Preservation}
\label{app:proof_thm}

\begin{proof}[Proof of Theorem~\ref{thm:trajectory}]
Because $\hat{\bm{z}}_{t,q}(1) = \bm{z}_{t,q}^{H} + \bm{\xi}_{t,q} + c\bm{1}$ for a scalar $c \in \mathbb{R}$, softmax shift invariance gives
\begin{equation}
  \hat{p}_{t,q}(v) = \frac{p_{t,q}^{H}(v)\,e^{\xi_{t,q}(v)}}{\mathbb{E}_{p_{t,q}^{H}}[e^{\xi_{t,q}}]},
  \qquad
  D_{\mathrm{KL}}\!\left(p_{t,q}^{H}\,\big\|\,\hat{p}_{t,q}\right) = \log \mathbb{E}_{p_{t,q}^{H}}\!\left[e^{\xi_{t,q}}\right] - \mathbb{E}_{p_{t,q}^{H}}\!\left[\xi_{t,q}\right].
\end{equation}
Define the cumulant generating function $F(u) := \log \mathbb{E}_{p_{t,q}^{H}}[e^{u\xi_{t,q}}]$ for $u \in [0, 1]$ and the tilted path $p_{t,q}^{(u)}(v) := \operatorname{softmax}(\bm{z}_{t,q}^{H} + u\bm{\xi}_{t,q})(v) = p_{t,q}^{H}(v)e^{u\xi_{t,q}(v)} / \mathbb{E}_{p_{t,q}^{H}}[e^{u\xi_{t,q}}]$.
Direct differentiation gives $F(0) = 0$, $F'(u) = \mathbb{E}_{p_{t,q}^{(u)}}[\bm{\xi}_{t,q}]$, and $F''(u) = \operatorname{Var}_{p_{t,q}^{(u)}}(\bm{\xi}_{t,q}) \ge 0$.
Applying Taylor's theorem with integral remainder at $u = 1$ around $u = 0$ gives
\begin{equation}
  D_{\mathrm{KL}}\!\left(p_{t,q}^{H}\,\big\|\,\hat{p}_{t,q}\right) = F(1) - F(0) - F'(0) = \int_0^1 (1 - u)\,\operatorname{Var}_{p_{t,q}^{(u)}}(\bm{\xi}_{t,q})\,du,
\end{equation}
proving \cref{eq:kl_path_integral}.
Moreover, Popoviciu's inequality $\operatorname{Var}_{p_{t,q}^{(u)}}(\bm{\xi}_{t,q}) \le \frac{1}{4}(\max_v \xi_{t,q}(v) - \min_v \xi_{t,q}(v))^2$ immediately yields the finite-oscillation upper bound $D_{\mathrm{KL}}(p_{t,q}^{H}\,\|\,\hat{p}_{t,q}) \le \frac{1}{8}(\max_v \xi_{t,q}(v) - \min_v \xi_{t,q}(v))^2$.

For the winner-preservation condition \cref{eq:pairwise_margin}, taking coordinate differences cancels $c$ for every $v \ne v_{t,q}^\star$:
\begin{equation}
  \hat{z}_{t,q}(1, v_{t,q}^\star) - \hat{z}_{t,q}(1, v) = \big(z_{t,q}^{H}(v_{t,q}^\star) - z_{t,q}^{H}(v)\big) - \big(\xi_{t,q}(v) - \xi_{t,q}(v_{t,q}^\star)\big).
\end{equation}
Thus $\arg\max_{v \in V} \hat{z}_{t,q}(1, v) = v_{t,q}^\star$ holds uniquely iff $\xi_{t,q}(v) - \xi_{t,q}(v_{t,q}^\star) < z_{t,q}^{H}(v_{t,q}^\star) - z_{t,q}^{H}(v)$ for all $v \ne v_{t,q}^\star$.
\end{proof}

\begin{proposition}[Confidence Path Integral and Multi-Step Trajectory Preservation]
  \label{prop:app_trajectory}
  Under deterministic top-$k_t$ confidence unmasking, let $v_{t,q}^\star$ be the unique full-resolution winner at $q \in \mathcal{M}_t$ and let $p_{t,q}^{(u)} = \operatorname{softmax}(\bm{z}_{t,q}^{H} + u\,\bm{e}_{t,q}(\alpha))$ for $u \in [0, 1]$ with $p_{\alpha,q} = p_{t,q}^{(1)}$.
  The probability shift of the full-resolution winner satisfies the exact competitor-weighted path identity
  \begin{equation}
    p_{\alpha,q}(v_{t,q}^\star) - p_{t,q}^{H}(v_{t,q}^\star) = \int_0^1 p_{t,q}^{(u)}(v_{t,q}^\star)\sum_{v \ne v_{t,q}^\star} p_{t,q}^{(u)}(v)\big(e_{t,q}(\alpha, v_{t,q}^\star) - e_{t,q}(\alpha, v)\big)\,du.
    \label{eq:app_conf_path}
  \end{equation}
  Suppose at every step $t \ge 2$ on the shared state $\bm{y}^{(t-1)}$: (i) $e_{t,q}(\alpha, v) - e_{t,q}(\alpha, v_{t,q}^\star) < z_{t,q}^{H}(v_{t,q}^\star) - z_{t,q}^{H}(v)$ for all $q \in \mathcal{M}_t$ and $v \ne v_{t,q}^\star$, so $\hat{c}_{t,q} := \max_v p_{\alpha,q}(v) = p_{\alpha,q}(v_{t,q}^\star)$; and (ii) whenever $k_t < |\mathcal{M}_t|$, for Dense top-$k_t$ commit set $\mathcal{S}_t^{H} \subset \mathcal{M}_t$, $\hat{c}_{t,q_1} > \hat{c}_{t,q_2}$ for all $q_1 \in \mathcal{S}_t^{H}, q_2 \in \mathcal{M}_t \setminus \mathcal{S}_t^{H}$ (ensured when $|\hat{c}_{t,q} - p_{t,q}^{H}(v_{t,q}^\star)| < \frac{1}{2}\gamma_{\mathrm{rank},t}^{H}$ for all $q \in \mathcal{M}_t$, with $\gamma_{\mathrm{rank},t}^{H} := \min_{q_1 \in \mathcal{S}_t^{H}} p_{t,q_1}^{H}(v_{t,q_1}^\star) - \max_{q_2 \in \mathcal{M}_t \setminus \mathcal{S}_t^{H}} p_{t,q_2}^{H}(v_{t,q_2}^\star) > 0$).
  Then ReVC reproduces the exact full-resolution trajectory $\hat{\bm{y}}^{(t)} = \bm{y}^{(t)}$ across all steps $t = 1, \dots, T$.
\end{proposition}

\begin{proof}
Differentiating $p_{t,q}^{(u)}(v_{t,q}^\star)$ with respect to $u$ yields $\frac{d}{du}p_{t,q}^{(u)}(v_{t,q}^\star) = p_{t,q}^{(u)}(v_{t,q}^\star)\sum_{v \ne v_{t,q}^\star} p_{t,q}^{(u)}(v)(e_{t,q}(\alpha, v_{t,q}^\star) - e_{t,q}(\alpha, v))$, and integrating over $u \in [0, 1]$ proves \cref{eq:app_conf_path}.
Induction on $t$ starts from Step~1, where Dense and ReVC execute identical full-resolution forwards ($\hat{\bm{y}}^{(1)} = \bm{y}^{(1)}$).
Assuming $\hat{\bm{y}}^{(t-1)} = \bm{y}^{(t-1)}$, condition~(i) ensures identical token argmax $v_{t,q}^\star$ and $\hat{c}_{t,q} = p_{\alpha,q}(v_{t,q}^\star)$ at every $q \in \mathcal{M}_t$, while condition~(ii) ensures the identical $k_t$ positions are committed (trivially true when $k_t = |\mathcal{M}_t|$), giving $\hat{\bm{y}}^{(t)} = \bm{y}^{(t)}$.
Additionally, for scaled transport $p_{\alpha,q}(v) \propto p_{t,q}^{S}(v) e^{\alpha r_q(v)}$, $f(\alpha) := D_{\mathrm{KL}}(p_{t,q}^{H} \| p_{\alpha,q})$ has $f'(\alpha) = \mathbb{E}_{p_{\alpha,q}}[r_q] - \mathbb{E}_{p_{t,q}^{H}}[r_q]$ and $f''(\alpha) = \operatorname{Var}_{p_{\alpha,q}}(r_q) \ge 0$, proving convexity on $\mathbb{R}$.
\end{proof}

\subsection{Sparse-Support Residual Transport and Exponential-Tilting View}
\label{app:sparse_theory}

In batched serving, storing full-vocabulary centered Step~1 residuals $\bm{r}_q \in \mathbb{R}^{|V|}$ scales as $O(B L |V|)$; the following corollary bounds retaining $\bm{r}_q$ only on an active subset $\mathcal{A}_q \subset V$ ($|\mathcal{A}_q| \le k \ll |V|$, instantiated in Appendix~\ref{app:per_dataset_q4} as the two-sided top-logit union $\mathcal{A}_q = \operatorname{Top}_{k/2}(\bm{z}_{1,q}^{H}) \cup \operatorname{Top}_{k/2}(\bm{z}_{1,q}^{S})$) and zeroing outside $\mathcal{A}_q$.

\begin{corollary}[Sparse-Support Residual Transport]
  \label{cor:sparse_transport}
  Let $\hat{p} := \operatorname{softmax}(\bm{z}_{t,q}^{S} + \bm{r}_q)$ be full-vocabulary unit LRT using the mean-centered residual $\bm{r}_q = P(\bm{z}_{1,q}^{H} - \bm{z}_{1,q}^{S})$, and let $\tilde{p} := \operatorname{softmax}(\bm{z}_{t,q}^{S} + \mathbf{1}_{\mathcal{A}_q} \odot \bm{r}_q)$ be its sparse counterpart restricted to $\mathcal{A}_q \subset V$.
  Define the discarded tail mass $\varepsilon := \hat{p}(V \setminus \mathcal{A}_q)$, probability-weighted tail tilt $\eta := \sum_{v \notin \mathcal{A}_q}\hat{p}(v)|e^{-r_q(v)} - 1|$, and $Z := 1 - \varepsilon + \sum_{v \notin \mathcal{A}_q}\hat{p}(v)e^{-r_q(v)} > 0$.
  Then:
  \begin{enumerate}
    \setlength{\itemsep}{1pt}
    \item All within-support logit differences, token rankings, and conditional probabilities across active candidates in $\mathcal{A}_q$ are preserved identically ($\tilde{p}(v_1)/\tilde{p}(v_2) = \hat{p}(v_1)/\hat{p}(v_2)$ for all $v_1, v_2 \in \mathcal{A}_q$).
    \item Total variation distance and forward-KL perturbation satisfy $\operatorname{TV}(\hat{p}, \tilde{p}) \le \eta / Z$ and $|D_{\mathrm{KL}}(p_{t,q}^{H}\|\tilde{p}) - D_{\mathrm{KL}}(p_{t,q}^{H}\|\hat{p})| \le |\log Z| + \sum_{v \notin \mathcal{A}_q} p_{t,q}^{H}(v)|r_q(v)|$. In particular, if $|r_q(v)| \le R$ across $v \notin \mathcal{A}_q$, then
    \begin{equation}
      \operatorname{TV}(\hat{p}, \tilde{p}) \le \frac{\varepsilon(e^{R} - 1)}{1 - \varepsilon + \varepsilon e^{-R}},
      \qquad
      \left|D_{\mathrm{KL}}(p_{t,q}^{H}\,\|\,\tilde{p}) - D_{\mathrm{KL}}(p_{t,q}^{H}\,\|\,\hat{p})\right| \le \varepsilon(e^{R} - 1) + p_{t,q}^{H}(V \setminus \mathcal{A}_q)\,R.
      \label{eq:app_sparse_bounds}
    \end{equation}
  \end{enumerate}
\end{corollary}

\begin{proof}
Because $\tilde{\bm{z}} - \hat{\bm{z}} = -\mathbf{1}_{V \setminus \mathcal{A}_q} \odot \bm{r}_q$, $\tilde{p}$ is an exponential tilt of $\hat{p}$ with multiplier $1$ on $\mathcal{A}_q$ and $e^{-r_q(v)}$ on $V \setminus \mathcal{A}_q$, yielding $\tilde{p}(v) = \hat{p}(v)/Z$ for $v \in \mathcal{A}_q$ and $\tilde{p}(v) = \hat{p}(v)e^{-r_q(v)}/Z$ for $v \notin \mathcal{A}_q$, where $|Z - 1| = \big|\sum_{v \notin \mathcal{A}_q}\hat{p}(v)(e^{-r_q(v)} - 1)\big| \le \eta$.
Claim~(1) follows immediately since $Z$ cancels in $\tilde{p}(v_1)/\tilde{p}(v_2)$ on $\mathcal{A}_q$.
For claim~(2), summing $|\tilde{p}(v) - \hat{p}(v)|$ over $\mathcal{A}_q$ and $V \setminus \mathcal{A}_q$ and applying $|e^{-r_q(v)} - Z| \le |e^{-r_q(v)} - 1| + |1 - Z|$ yields
\begin{equation}
  \operatorname{TV}(\hat{p}, \tilde{p}) = \frac{1}{2Z}\!\left[(1-\varepsilon)|1-Z| + \sum_{v \notin \mathcal{A}_q}\hat{p}(v)|e^{-r_q(v)} - Z|\right] \le \frac{|1 - Z| + \eta}{2Z} \le \frac{\eta}{Z},
\end{equation}
while $D_{\mathrm{KL}}(p_{t,q}^{H}\|\tilde{p}) - D_{\mathrm{KL}}(p_{t,q}^{H}\|\hat{p}) = \log Z + \sum_{v \notin \mathcal{A}_q} p_{t,q}^{H}(v) r_q(v)$ gives the exact probability-weighted KL bound directly.
When $|r_q(v)| \le R$ on $V \setminus \mathcal{A}_q$, we further have $\eta \le \varepsilon(e^{R} - 1)$, $Z \ge 1 - \varepsilon + \varepsilon e^{-R}$, and $|\log Z| \le \varepsilon(e^{R} - 1)$ (using $\log Z \le Z - 1$ for $Z \ge 1$ and $\log(1/Z) \le (1-Z)/Z \le \frac{\varepsilon(1 - e^{-R})}{1 - \varepsilon + \varepsilon e^{-R}} \le \varepsilon(e^{R} - 1)$ for $Z < 1$), yielding \cref{eq:app_sparse_bounds}.
\end{proof}

\noindent\textbf{Zero-gauge requirement and sparse safety condition.}
Sparsification depends on the zero gauge of $\bm{r}_q$: adding a constant offset before truncation alters relative shifts between $\mathcal{A}_q$ and $V \setminus \mathcal{A}_q$, whereas truncating the mean-centered residual $P(\bm{z}_{1,q}^{H} - \bm{z}_{1,q}^{S})$ replaces discarded tail entries with the vocabulary mean zero rather than an arbitrary offset.
Moreover, \cref{cor:sparse_transport} exposes the exact probability-weighted safety condition for sparse storage: discarded entries enter only through $\hat{p}(v)|e^{-r_q(v)} - 1|$ and $p_{t,q}^{H}(v)|r_q(v)|$, so negligible tail probabilities suppress moderate tail residuals unless discarded tail tokens carry extreme negative shifts $r_q(v) \ll 0$ under compression.

\noindent\textbf{Connection to masked discrete diffusion and decoding-time logit contrast.}
In masked discrete diffusion~\citep{d3pm,mdlm,llada,dream}, each reverse denoising step parameterizes a factorized categorical transition $\prod_{q \in \mathcal{M}_t} p_\theta(y_q \mid \bm{X}, \bm{y}^{(t-1)})$, so the step-wise shared-state objective in \cref{eq:problem_formulation} equals the exact conditional reverse-transition forward KL at state $\bm{y}^{(t-1)}$ prior to deterministic top-$k_t$ unmasking (\cref{prop:app_trajectory}).
Moreover, on any shared finite vocabulary support, full-vocabulary unit LRT admits the exponential-tilting view $\hat{p}_{t,q}(v) \propto p_{t,q}^{S}(v)\,[p_{1,q}^{H}(v) / p_{1,q}^{S}(v)]$.
This multiplicative update is structurally analogous to decoding-time log-ratio methods such as DExperts~\citep{dexperts} and Visual Contrastive Decoding (VCD)~\citep{vcd}, except that parallel masked diffusion measures the compression log-ratio once across all $L$ answer positions at Step~1 and amortizes it over subsequent compressed denoising steps.

\subsection{Empirical Verification of Drift and Shrinkage}
\label{app:alpha_star_emp}

\noindent\textbf{Connection to the alignment ablations.}
\Cref{prop:error_decomp} motivates separate tests of position and support alignment at a shared state, matching the Q2 alignment ablations in Appendix~\ref{app:per_dataset_q2}: Mismatched-Support Residual gains $+6.85$ points over uncorrected SGP while trailing ReVC by $2.12$ points, whereas Permuted-Position Residual scores $0.72$ points below uncorrected SGP across the four backbones.

\noindent\textbf{Shared-state verification of \cref{prop:error_decomp} and \cref{thm:trajectory}.}
To test both uniform-$\ell_2$ behavior and the probability-weighted competitor structure in \cref{thm:trajectory} without trajectory divergence, we evaluate $30$ stratified questions per backbone ($10$ each from ChartQA, MMStar, and RealWorldQA) at $90\%$ nominal compression on shared full-resolution answer states $\bm{y}^{(t-1)}$ for $t \in \{2,4,8,16\}$.
We restrict evaluation to unresolved content positions whose final Dense token is not an end-of-sequence marker, and report equal-backbone averages so all four architectures receive equal weight despite higher unresolved token counts on multi-word LLaDA-V rationales.

\cref{tab:app_wiener_shared} compares uncorrected SGP ($\alpha=0$), unit LRT ($\alpha=1$), linear decay ($\alpha_t = (T-t+1)/T$), the zero-hyperparameter Wiener proxy $\alpha_{t,q}^{\mathrm{W}} = \|\bm{r}_q\|_2^2 / (\|\bm{r}_q\|_2^2 + \|\bm{\Delta}_{t,q}^{S}\|_2^2)$ motivated by \cref{eq:app_wiener_shrinkage}, and the exact clipped per-position $\ell_2$ oracle $\tilde{\alpha}_{t,q}^\star = \operatorname{clip}(\langle \bm{\delta}_{t,q}(S), \bm{r}_q\rangle / \|\bm{r}_q\|_2^2, 0, 1)$ (setting $\alpha_{t,q}^{\mathrm{W}} = \tilde{\alpha}_{t,q}^\star = 1$ whenever $\bm{r}_q = \bm{0}$).
Alongside uniform centered $\ell_2$ error and the fraction lowering $\ell_2$ over uncorrected SGP (\textbf{Strict $\ell_2$}), we measure three active-competitor diagnostics tied to \cref{thm:trajectory} and \cref{prop:app_trajectory}: active Top-$5$ competitor relative RMS error $\mathrm{Top5\text{-}RMS} = \sqrt{\frac{1}{5}\sum_{v \in \mathcal{C}_6 \setminus \{v^\star\}} (e(v) - e(v^\star))^2}$ over the five highest-scoring Dense competitors $\mathcal{C}_6 \setminus \{v^\star\}$ (ranks $2$--$6$), the endpoint $p_{t,q}^{H}$-weighted proxy $\mathrm{PW\text{-}Err} = \sum_{v \ne v^\star} p_{t,q}^{H}(v)|e(v) - e(v^\star)|$, and top-$1$ confidence perturbation $\mathrm{ConfErr} = |\max_v p_{\alpha,q}(v) - p_{t,q}^{H}(v^\star)|$, plus forward KL and constrained Top-$1$ agreement.

The results expose a clear separation between uniform-coordinate $\ell_2$ error and probability-weighted decoding behavior.
In uniform $\ell_2$ error, exact clipped $\ell_2$ oracle shrinkage ($\bar{\tilde{\alpha}}^\star = 0.65$) achieves the lowest mean error ($78.35$), while the observable Wiener proxy underestimates the oracle scale ($\bar{\alpha}^{\mathrm{W}} = 0.48$, dropping to $0.18$ on Nemotron-VLM vs.\ oracle $0.55$) because replacing unobservable interaction drift $\|\bm{\xi}_{t,q}\|_2^2$ in \cref{eq:app_wiener_shrinkage} with total compressed contextual shift $\|\bm{\Delta}_{t,q}^{S}\|_2^2$ shrinks $\alpha_{t,q}^{\mathrm{W}} < 1$ even when $\bm{\xi}_{t,q} = \bm{0}$ and $\bm{\Delta}_{t,q}^{S} = \bm{\Delta}_{t,q}^{H} \ne \bm{0}$.
Across all unresolved content positions, unit LRT ($\alpha = 1$) nonetheless attains the lowest average $\mathrm{Top5\text{-}RMS}$ ($0.592$ vs.\ $0.595$ oracle and $0.716$ Wiener) and lowest forward KL ($0.070$ vs.\ $0.074$ oracle and $0.101$ Wiener).
More directly, restricting evaluation to the shared Dense-committed content positions $\mathcal{S}_t^{H}$ actually unmasked by Dense at step $t$ (bottom block of \cref{tab:app_wiener_shared}, $n = 220 / 36 / 31 / 34$ across the four backbones) reverses the LLaDA-V unresolved-pool ordering---lowering LLaDA-V KL from $0.189$ (SGP) to $0.165$ (unit) and lifting Top-$1$ agreement from $87.73\%$ to $88.18\%$ (vs.\ $0.128$ and $89.55\%$ clipped oracle), since drift concentrates on uncommitted far-future rationale positions---and places unit LRT first on four of five four-backbone decision metrics ($\mathrm{Top5\text{-}RMS}$ $0.838$, $\mathrm{ConfErr}$ $0.052$, KL $0.081$, Top-$1$ $87.35\%$, with $\mathrm{PW\text{-}Err}$ $0.150$ vs.\ $0.149$ oracle), ahead of Wiener shrinkage ($85.30\%$) and the clipped $\ell_2$ oracle ($86.84\%$).

\begin{table}[!htbp]
\centering
\caption{Shared-state diagnostics for \cref{prop:error_decomp} and \cref{thm:trajectory} across unresolved content positions ($t \in \{2,4,8,16\}$, $30$ stratified questions per backbone at $90\%$ nominal compression), comparing uncorrected SGP, unit LRT ($\alpha=1$), linear decay, the Wiener proxy $\alpha_{t,q}^{\mathrm{W}}$, and exact clipped $\ell_2$ oracle shrinkage $\tilde{\alpha}_{t,q}^\star$. $\bar{\alpha}$ reports mean realized residual scale, \textbf{Strict $\ell_2\Uparrow$} is the fraction lowering centered $\ell_2$ error relative to SGP, and \textbf{Top5-RMS$\Downarrow$}, \textbf{PW-Err$\Downarrow$}, \textbf{ConfErr$\Downarrow$}, \textbf{KL$\Downarrow$}, and \textbf{Top-1$\Uparrow$} measure active competitor-margin, confidence, and distribution fidelity. The bottom block restricts evaluation to content positions actually committed at step $t$. Shading marks default unit LRT, and \textbf{bold} marks the best result per metric within each block.}
\label{tab:app_wiener_shared}
\vspace{3pt}
{\small
\setlength{\tabcolsep}{5.6pt}
\begin{tabular}{l|c|cc|ccccc}
\toprule
\textbf{Backbone / Method} & $\bar{\alpha}$ & \textbf{Strict $\ell_2\Uparrow$} & \textbf{L2$\Downarrow$} & \textbf{Top5-RMS$\Downarrow$} & \textbf{PW-Err$\Downarrow$} & \textbf{ConfErr$\Downarrow$} & \textbf{KL$\Downarrow$} & \textbf{Top-1$\Uparrow$} \\
\midrule
\multicolumn{9}{l}{\textit{LLaDA-V 8B ($n=2{,}141$ unresolved content positions, multi-word rationales)}} \\
SGP w/o LRT ($\alpha=0$) & 0.00 & -- & 173.53 & 0.703 & 0.467 & 0.047 & 0.190 & 72.30\% \\
\rowcolor{oursblue} \textbf{ReVC Unit ($\alpha=1$, Default)} & 1.00 & 40.07\% & 185.97 & 0.673 & 0.429 & 0.052 & 0.163 & 70.85\% \\
ReVC Linear Decay & 0.78 & 56.70\% & 160.15 & 0.617 & 0.395 & 0.046 & 0.137 & 73.84\% \\
ReVC Wiener ($\alpha_{t,q}^{\mathrm{W}}$) & 0.48 & 86.36\% & 142.05 & 0.584 & 0.371 & 0.042 & 0.124 & 77.11\% \\
Oracle $\ell_2$ ($\tilde{\alpha}_{t,q}^{\star}$) & 0.45 & \textbf{99.58\%} & \textbf{137.52} & \textbf{0.556} & \textbf{0.357} & \textbf{0.041} & \textbf{0.115} & \textbf{77.44\%} \\
\midrule
\multicolumn{9}{l}{\textit{LaViDa 8B ($n=180$ unresolved content positions)}} \\
SGP w/o LRT ($\alpha=0$) & 0.00 & -- & 195.20 & 3.200 & 0.322 & 0.314 & 1.218 & 47.78\% \\
\rowcolor{oursblue} \textbf{ReVC Unit ($\alpha=1$, Default)} & 1.00 & 97.22\% & 44.70 & \textbf{0.378} & 0.073 & 0.030 & 0.029 & 91.67\% \\
ReVC Linear Decay & 0.63 & \textbf{100.00\%} & 75.48 & 1.233 & 0.125 & 0.111 & 0.208 & 83.33\% \\
ReVC Wiener ($\alpha_{t,q}^{\mathrm{W}}$) & 0.86 & \textbf{100.00\%} & 43.98 & 0.487 & 0.080 & 0.040 & 0.043 & \textbf{92.78\%} \\
Oracle $\ell_2$ ($\tilde{\alpha}_{t,q}^{\star}$) & 0.92 & \textbf{100.00\%} & \textbf{42.34} & 0.391 & \textbf{0.070} & \textbf{0.030} & \textbf{0.027} & \textbf{92.78\%} \\
\midrule
\multicolumn{9}{l}{\textit{Dream-VL 7B ($n=199$ unresolved content positions)}} \\
SGP w/o LRT ($\alpha=0$) & 0.00 & -- & 101.04 & 1.477 & 0.200 & 0.090 & 0.308 & 80.40\% \\
\rowcolor{oursblue} \textbf{ReVC Unit ($\alpha=1$, Default)} & 1.00 & 71.86\% & 74.39 & \textbf{0.670} & \textbf{0.108} & \textbf{0.043} & \textbf{0.032} & \textbf{89.45\%} \\
ReVC Linear Decay & 0.69 & 84.42\% & 70.27 & 0.816 & 0.126 & 0.048 & 0.081 & 87.44\% \\
ReVC Wiener ($\alpha_{t,q}^{\mathrm{W}}$) & 0.41 & 94.97\% & 69.23 & 0.895 & 0.141 & 0.053 & 0.065 & 87.94\% \\
Oracle $\ell_2$ ($\tilde{\alpha}_{t,q}^{\star}$) & 0.67 & \textbf{96.98\%} & \textbf{62.09} & 0.755 & 0.118 & 0.043 & 0.050 & 88.94\% \\
\midrule
\multicolumn{9}{l}{\textit{Nemotron-VLM 8B ($n=75$ unresolved content positions)}} \\
SGP w/o LRT ($\alpha=0$) & 0.00 & -- & 90.29 & 1.070 & 0.216 & 0.088 & 0.259 & 81.33\% \\
\rowcolor{oursblue} \textbf{ReVC Unit ($\alpha=1$, Default)} & 1.00 & 57.33\% & 85.44 & 0.647 & \textbf{0.113} & \textbf{0.048} & \textbf{0.056} & \textbf{88.00\%} \\
ReVC Linear Decay & 0.87 & 68.00\% & 81.29 & \textbf{0.636} & 0.115 & 0.049 & 0.070 & \textbf{88.00\%} \\
ReVC Wiener ($\alpha_{t,q}^{\mathrm{W}}$) & 0.18 & 93.33\% & 79.86 & 0.896 & 0.172 & 0.074 & 0.172 & 85.33\% \\
Oracle $\ell_2$ ($\tilde{\alpha}_{t,q}^{\star}$) & 0.55 & \textbf{96.00\%} & \textbf{71.45} & 0.678 & 0.135 & 0.055 & 0.104 & 85.33\% \\
\midrule
\multicolumn{9}{l}{\textit{Four-Backbone Average (All Unresolved Content Positions)}} \\
SGP w/o LRT ($\alpha=0$) & 0.00 & -- & 140.01 & 1.613 & 0.301 & 0.135 & 0.494 & 70.45\% \\
\rowcolor{oursblue} \textbf{ReVC Unit ($\alpha=1$, Default)} & 1.00 & 66.62\% & 97.63 & \textbf{0.592} & 0.181 & 0.043 & \textbf{0.070} & 84.99\% \\
ReVC Linear Decay & 0.74 & 77.28\% & 96.79 & 0.826 & 0.190 & 0.064 & 0.124 & 83.15\% \\
ReVC Wiener ($\alpha_{t,q}^{\mathrm{W}}$) & 0.48 & 93.67\% & 83.78 & 0.716 & 0.191 & 0.052 & 0.101 & 85.79\% \\
Oracle $\ell_2$ ($\tilde{\alpha}_{t,q}^{\star}$) & 0.65 & \textbf{98.14\%} & \textbf{78.35} & 0.595 & \textbf{0.170} & \textbf{0.042} & 0.074 & \textbf{86.12\%} \\
\midrule
\multicolumn{9}{l}{\textit{Four-Backbone Average (Committed Content Positions at Step $t$, $n=220/36/31/34$)}} \\
SGP w/o LRT ($\alpha=0$) & 0.00 & -- & 122.57 & 1.594 & 0.227 & 0.135 & 0.397 & 72.73\% \\
\rowcolor{oursblue} \textbf{ReVC Unit ($\alpha=1$, Default)} & 1.00 & 53.20\% & 121.62 & \textbf{0.838} & 0.150 & \textbf{0.052} & \textbf{0.081} & \textbf{87.35\%} \\
ReVC Linear Decay & 0.44 & 75.16\% & 119.02 & 1.377 & 0.186 & 0.116 & 0.306 & 78.10\% \\
ReVC Wiener ($\alpha_{t,q}^{\mathrm{W}}$) & 0.30 & 90.89\% & 99.14 & 1.058 & 0.174 & 0.076 & 0.126 & 85.30\% \\
Oracle $\ell_2$ ($\tilde{\alpha}_{t,q}^{\star}$) & 0.54 & \textbf{97.09\%} & \textbf{92.58} & 0.846 & \textbf{0.149} & 0.058 & 0.092 & 86.84\% \\
\bottomrule
\end{tabular}
}
\end{table}

\noindent\textbf{Downstream free-generation accuracy: full-vocabulary $\ell_2$ versus top-$1$ anchoring.}
To evaluate how shared-state shrinkage translates into end-to-end free-running generation, \cref{tab:app_wiener_downstream} compares all four schedules on $n = 256$ stratified questions per benchmark ($768$ questions per backbone, $3{,}072$ model--question evaluations across ChartQA, MMStar, and RealWorldQA at $90\%$ nominal compression) with $10{,}000$-replicate image-clustered paired bootstrap confidence intervals.
Unit transport ($\alpha = 1$) leads the four-backbone average ($59.04$ vs.\ $57.27$ Wiener, $53.51$ linear decay, and $50.21$ SGP), outperforming uncorrected SGP across backbones (LLaDA-V $+7.71$ $[+4.09, +11.38]$, LaViDa $+19.53$ $[+16.37, +23.33]$, Dream-VL $+5.62$ $[+3.11, +8.52]$, Nemotron-VLM $+2.46$ $[-0.09, +5.11]$).
Linear decay drops sharply on LaViDa ($36.98$, $-17.69$ $[-21.31, -14.53]$ vs.\ unit) and Dream-VL ($64.13$, $-4.81$ $[-7.54, -2.42]$), while the Wiener proxy selects lower scales ($\bar{\alpha}^{\mathrm{W}} = 0.12$--$0.49$) and trails unit LRT on all four backbones (Unit minus Wiener $+0.31$ to $+3.90$, significant on LaViDa $[+1.86, +6.30]$), supporting $\alpha=1$ as a fixed default.

\begin{table}[!htbp]
\centering
\caption{Downstream free-generation accuracy ($0$--$100$) and average realized residual scale $\bar{\alpha}$ across four residual scaling schedules on $n=256$ stratified questions per benchmark ($768$ questions per backbone, $3{,}072$ evaluations across ChartQA, MMStar, and RealWorldQA at $90\%$ nominal compression). Shading marks default unit LRT ($\alpha=1$), and \textbf{bold} marks the highest accuracy per column.}
\label{tab:app_wiener_downstream}
\vspace{3pt}
{\small
\setlength{\tabcolsep}{8.8pt}
\begin{tabular}{l|cc|cc|cc|cc|c}
\toprule
\multirow{2}{*}{\textbf{Schedule}} & \multicolumn{2}{c|}{\textbf{LLaDA-V}} & \multicolumn{2}{c|}{\textbf{LaViDa}} & \multicolumn{2}{c|}{\textbf{Dream-VL}} & \multicolumn{2}{c|}{\textbf{Nemotron-VLM}} & \textbf{4-Model} \\
\cmidrule(lr){2-3}\cmidrule(lr){4-5}\cmidrule(lr){6-7}\cmidrule(lr){8-9}\cmidrule(lr){10-10}
 & Acc$\Uparrow$ & $\bar{\alpha}$ & Acc$\Uparrow$ & $\bar{\alpha}$ & Acc$\Uparrow$ & $\bar{\alpha}$ & Acc$\Uparrow$ & $\bar{\alpha}$ & Avg.$\Uparrow$ \\
\midrule
SGP w/o LRT ($\alpha=0$) & 42.41 & 0.00 & 35.14 & 0.00 & 63.32 & 0.00 & 59.98 & 0.00 & 50.21 \\
ReVC Linear Decay & 49.72 & 0.50 & 36.98 & 0.50 & 64.13 & 0.50 & \textbf{63.22} & 0.50 & 53.51 \\
ReVC Wiener ($\alpha_{t,q}^{\mathrm{W}}$) & 48.58 & 0.29 & 50.77 & 0.49 & 67.59 & 0.14 & 62.14 & 0.12 & 57.27 \\
\rowcolor{oursblue} \textbf{ReVC Unit ($\alpha=1$, Default)} & \textbf{50.12} & 1.00 & \textbf{54.67} & 1.00 & \textbf{68.93} & 1.00 & 62.45 & 1.00 & \textbf{59.04} \\
\bottomrule
\end{tabular}%
}
\end{table}

\FloatBarrier
\section{Experimental Setup, Datasets, and Comparison Methods}
\label{app:setup}

This appendix details our evaluation protocol, multi-block inference procedure, effective compression metric, benchmark specifications, and adapted comparison methods across all four dVLM backbones.

\subsection{Backbones, Evaluation Protocol, and Effective Compression Metric}
\label{app:setup_protocol}

We evaluate four open-source dVLMs spanning distinct visual conditioning designs: LLaDA-V 8B~\citep{lladav}, LaViDa 8B~\citep{lavida}, Dream-VL 7B~\citep{dreamvl}, and Nemotron-VLM 8B~\citep{nemotronvlm}.
In Q1--Q3, all methods run standard full-sequence decoding with $T = 16$ denoising steps, $L = W = 32$ answer positions, deterministic temperature-zero selection, BF16 model precision, and batch size $1$ on RTX PRO 5000 48\,GB GPUs (the forward-matched Q2 control uses $T = 17$, and LRT residuals use FP32 in single-request Q1--Q4(a) and BF16 in batched Q4(b)).
Across LLaDA-V, LaViDa, and Nemotron-VLM, the decoder retains native PyTorch scaled dot-product attention (SDPA) while SGP intercepts \texttt{scaled\_dot\_product\_attention} on $\mathcal{L}_{\mathrm{upper}}$ to recover exact full-sequence softmax denominators via chunked ($64$-query) log-sum-exp normalization and extract the visual-key slice $\bar{A}_\ell(u,i)$ without materializing full attention matrices (so per-query visual mass $\sum_{i=1}^{N}\bar{A}_\ell(u,i)$ varies naturally across queries $u \in \mathcal{Q}$); on variable-resolution Dream-VL, Step~1 salience materializes eager upper-layer full-sequence attention weights and slices visual keys identically.
Algorithm~\ref{alg:revc} details single- and multi-block ReVC inference.

All task prompts and official scoring metrics follow \texttt{LMMs-Eval}~\citep{lmmseval} and are matched across every evaluated method within each backbone--benchmark pair.
Specifically, Q1 evaluates full official splits across nine benchmarks ($22{,}903$ questions per backbone, $91{,}612$ total) together with multi-block long-sequence generation ($L = 128$, $W = 32$, $T = 64$) on COCO-CHAIR ($n=300$ per backbone) and MathVista-CoT ($n=250$ per backbone).
Q2--Q4(a) and Appendix~\ref{app:sensitivity} evaluate full splits across ChartQA, MMStar, and RealWorldQA ($4{,}765$ questions per backbone, $19{,}060$ total), reporting full-split wall-clock latency in Q1 (except compact-head re-timed LLaDA-V comparison entries on $n=16$ examples/benchmark for TRIM-Input, ToMe-Input, and LLaDA-FastV at $50\%$ and $75\%$ compression and $n=32$ examples/benchmark for TRIM-Input and LLaDA-FastV at $90\%$ compression; Appendix~\ref{app:per_dataset_q1}), \cref{tab:app_q2_noref}, Q4(a), and Appendix~\ref{app:sensitivity}, same-process isolated-GPU paired latency on $n=16$ questions per task in Q2--Q3 (\cref{tab:app_q2_detail,tab:app_q3_detail_1,tab:app_q3_detail_2}), and CUDA-event component timing in Appendix~\ref{app:runtime}.
In Q4(b), we evaluate $n=256$ uniform-stride paired questions per benchmark ($768$ per backbone, $3{,}072$ total) alongside synchronized $64$-token batched throughput on median-area benchmark images.
Each backbone uses its native chat template: on DocVQA and InfographicVQA, LLaDA-V uses its rationale template whereas LaViDa, Dream-VL, and Nemotron-VLM use concise short-answer templates, while the remaining seven benchmarks share one task prompt across all four backbones.

\begin{algorithm}[!htbp]
\caption{Inference procedure of Residual Visual Compression (ReVC) for single-block ($L = W$, $M = 1$) and multi-block ($L > W$, $M = L / W$) dVLM decoding with per-block Step~1 SGP compression and LRT recovery.}
\label{alg:revc}
\begin{algorithmic}[1]
  \STATE {\bfseries Input:} Frozen dVLM $\theta$, visual tokens $\bm{H} \in \mathbb{R}^{N \times d}$, retention ratio $r$, total steps $T$, length $L$, block size $W$, all-masked $\bm{y} \leftarrow \texttt{[MASK]}^L$
  \STATE Set block count $M \leftarrow L / W$ and steps per block $T_{\mathrm{blk}} \leftarrow T / M$ (for single-block $L = W$, $M = 1$ and $T_{\mathrm{blk}} = T$)
  \FOR{block $m = 1$ {\bfseries to} $M$}
    \STATE Save block-start reference state $\tilde{\bm{y}}^{(m,0)} \leftarrow \bm{y}$ (committed blocks $1,\dots,m{-}1$ fixed; active block $m$ all \texttt{[MASK]})
    \STATE {\bfseries Block Step~1 (Full-resolution anchor and SGP refresh):}
    \STATE Run full-resolution forward on $(\bm{H}, \tilde{\bm{y}}^{(m,0)})$ to obtain logits $\bm{z}_{1}^{H}$ and upper-half cross-modal attention $\bar{A}_\ell$ ($\ell \in \mathcal{L}_{\mathrm{upper}}$)
    \STATE Score salience $s_i = \sum_{\ell \in \mathcal{L}_{\mathrm{upper}}} \sum_{u \in \mathcal{Q}_m} \bar{A}_\ell(u, i)$ over prompt, committed prefix, and active block queries $\mathcal{Q}_m$; select $S_m = \operatorname{TopK}_K(s_1,\dots,s_N)$ with $K = \max(1, \lfloor rN \rfloor)$ in native order to form $\bm{H}_{S_m}$
    \STATE Commit Step~1 tokens in block $m$ via native sampler to update $\bm{y}$ and remaining masked positions $\mathcal{M}_{m,2}$
    \STATE {\bfseries Compressed reference forward (LRT calibration):}
    \STATE Run one compressed reference forward on $(\bm{H}_{S_m}, \tilde{\bm{y}}^{(m,0)})$ without modifying $\bm{y}$ to obtain $\bm{z}_{1}^{S_m}$
    \STATE Store centered residual $\bm{r}_q \leftarrow P(\bm{z}_{1,q}^{H} - \bm{z}_{1,q}^{S_m})$ for all unresolved block-$m$ positions $q \in \mathcal{M}_{m,2}$
    \STATE {\bfseries Block Steps $t = 2, \dots, T_{\mathrm{blk}}$ (Compressed denoising with LRT recovery):}
    \FOR{$t = 2$ {\bfseries to} $T_{\mathrm{blk}}$}
      \STATE Run compressed forward on $(\bm{H}_{S_m}, \bm{y})$ to obtain $\bm{z}_{t}^{S_m}$
      \STATE Form corrected logits $\hat{\bm{z}}_{t,q}(\alpha) \leftarrow \bm{z}_{t,q}^{S_m} + \alpha \bm{r}_q$ for all $q \in \mathcal{M}_{m,t}$ (default unit transport $\alpha = 1$)
      \STATE Apply native sampler to $\operatorname{softmax}(\hat{\bm{z}}_{t,q}(\alpha))$ to update $\bm{y}$ and $\mathcal{M}_{m,t+1}$
    \ENDFOR
    \STATE {\bfseries if} block $m$ emits \texttt{[EOS]} under block-boundary early termination {\bfseries then break}
  \ENDFOR
  \STATE {\bfseries Output:} Final decoded sequence $\bm{y}$
\end{algorithmic}
\end{algorithm}

To compare visual token compression methods operating at different stages (before Step~1, after Step~1, or inside intermediate decoder layers), our Q1--Q3 and $r$- and $b$-sensitivity tables report \textbf{Effective Compression (Eff.\ Comp.)}, measuring the reduction in executed visual token-layer evaluations relative to Dense decoding ($T_0 = 16$ for single-block $L=32$, $T_0 = 64$ for four-block $L=128$):
\begin{equation}
  \mathrm{Eff.\ Comp.} = 1 - \frac{\sum_{f=1}^{F}\sum_{\ell=0}^{D-1} K_{f,\ell}}{T_0 \cdot D \cdot N},
  \label{eq:effective_compression}
\end{equation}
computed from per-sample execution traces, where $F$ counts executed decoder forwards, $D$ is the decoder layer count ($32$ for LLaDA-V and LaViDa, $28$ for Dream-VL, $34$ for Nemotron-VLM), $N$ is the uncompressed visual token count, and $K_{f,\ell}$ counts visual tokens processed at layer $\ell$ of forward $f$.
For fixed-schedule single-block ReVC ($T = T_0 = 16$, $F = 17$) with retained visual fraction $\rho = K/N$ after boundary step $b$, \cref{eq:effective_compression} simplifies to $\mathrm{Eff.\ Comp.} = 1 - [b + (T - b + 1)\rho]/T$ (and identically $83.8\%$ at $\rho = 0.10$ across four scheduled $17$-forward blocks on $L=128$, reported as the nominal-schedule reference in \cref{tab:long_seq,tab:app_long_seq_detail}, with early block-boundary \texttt{[EOS]} stops on Nemotron-VLM reducing both Dense and compressed forwards proportionally).

\subsection{Evaluation Datasets}
\label{app:setup_datasets}

Q1 covers nine official benchmark splits (OCR-4 and VQA-5) plus two multi-block long-sequence tasks; Q2--Q4(a) and Appendices~\ref{app:sensitivity}--\ref{app:runtime} evaluate the three representative ($\star$) splits below, and Q4(b) evaluates matched $n=256$ subsets from the high-resolution DocVQA, InfographicVQA, and RealWorldQA splits detailed below:
\begin{itemize}
  \setlength{\itemsep}{2pt}
  \item \textbf{DocVQA}~\citep{docvqa} (\textit{OCR-4, val, $5{,}349$ questions, Average Normalized Levenshtein Similarity [ANLS]}): Document question answering over scanned industry pages containing dense printed and handwritten text, structured tables, and forms.
  \item \textbf{InfographicVQA}~\citep{infovqa} (\textit{OCR-4, val, $2{,}801$ questions, ANLS}): Question answering over high-resolution infographics combining fine typography, multi-panel layouts, and numerical graphics.
  \item \textbf{ChartQA}~\citep{chartqa} ($\star$, \textit{OCR-4, test, $2{,}500$ questions, relaxed acc.}): Visual and arithmetic reasoning over bar, line, and pie charts requiring exact reading of small axis labels and data values.
  \item \textbf{TextVQA}~\citep{textvqa} (\textit{OCR-4, val, $5{,}000$ questions, VQA acc.}): Open-ended question answering on natural scenes requiring recognition of embedded text on street signs, product labels, and storefronts.
  \item \textbf{AI2D}~\citep{ai2d} (\textit{VQA-5, test, $3{,}088$ questions, MC acc.}): Science diagram comprehension integrating text labels, directional arrows, and structural relations across biological and physical processes.
  \item \textbf{RealWorldQA}~\citep{realworldqa} ($\star$, \textit{VQA-5, test, $765$ questions, exact match}): Spatial understanding, physical reasoning, and fine-grained scene perception over high-resolution real-world photographs.
  \item \textbf{MMStar}~\citep{mmstar} ($\star$, \textit{VQA-5, val, $1{,}500$ questions, category mean}): Vision-indispensable multimodal perception and reasoning curated to eliminate text-only prior shortcuts across six capability dimensions.
  \item \textbf{MathVista}~\citep{mathvista} (\textit{VQA-5, testmini, $1{,}000$ questions, acc.}): Visual mathematical reasoning over geometric figures, function plots, data tables, and scientific diagrams across diverse problem types.
  \item \textbf{MMMU}~\citep{mmmu} (\textit{VQA-5, val, $900$ questions, val acc.}): College-level multimodal understanding across six academic disciplines spanning multiple-choice and open-ended domain problems.
  \item \textbf{COCO-CHAIR}~\citep{chair} (\textit{Long-sequence captioning, val2014, $300$/backbone, $1{,}200$ total, $L = 128$, $W = 32$, $T = 64$}): Multi-sentence captioning evaluated by caption-level ($\text{CHAIR}_S$) and instance-level ($\text{CHAIR}_I$) object hallucination and object Recall.
  \item \textbf{MathVista-CoT}~\citep{mathvista} (\textit{Long-sequence reasoning, testmini, $250$/backbone, $1{,}000$ total, $L = 128$, $W = 32$, $T = 64$}): Multi-step mathematical chain-of-thought generation evaluated by final-answer accuracy, scoring the extracted final answer first and falling back to the raw response if uncredited, applied uniformly across all evaluated methods.
\end{itemize}

\subsection{Comparison Methods and Adapted Acceleration Techniques}
\label{app:setup_baselines}

We compare ReVC against eleven training-free visual token compression methods across three families under matched prompts, official scorers, and retention budgets ($r \in \{0.50, 0.25, 0.10\}$), adapting each rule to our four evaluated dVLMs:
\begin{itemize}
  \setlength{\itemsep}{2pt}
  \item \textbf{FastV}~\citep{fastv} (\textit{AR / intra-decoder pruning}): Ranks visual tokens by received attention after Layer~$2$ and drops low-salience tokens for all remaining decoder layers at every denoising step.
  \item \textbf{TRIM-Input}~\citep{trim} (\textit{AR / input pruning}): Computes cosine similarity between visual features and text prompt embeddings before the decoder and retains the top-$K$ visual tokens across all steps.
  \item \textbf{DivPrune}~\citep{divprune} (\textit{AR / diversity pruning}): Selects a maximally diverse visual subset prior to decoding via greedy max-min farthest-point selection in normalized visual feature space.
  \item \textbf{SparseVLM}~\citep{sparsevlm} (\textit{AR / progressive pruning}): Scores visual tokens via cross-modal text raters, progressively prunes at Layers~$2$, $6$, and $15$ at each step, and recycles pruned token representations.
  \item \textbf{ToMe-Input}~\citep{tome} (\textit{AR / input merging}): Consolidates redundant visual tokens prior to the decoder via iterative bipartite soft matching across alternating spatial patch partitions until reaching budget $K$.
  \item \textbf{VisionZip}~\citep{visionzip} (\textit{Vision-encoder hybrid}): Retains dominant visual tokens selected by vision-encoder attention and merges remaining contextual tokens into similarity clusters before decoding.
  \item \textbf{PruMerge}~\citep{prumerge} (\textit{Vision-encoder hybrid}): Selects salient vision-encoder tokens and absorbs discarded spatial neighbors into retained cluster centers via similarity-weighted merging before decoding.
  \item \textbf{D\textsuperscript{3}ToM}~\citep{d3tom} (\textit{dVLM dynamic merging}): Keeps Step~1 uncompressed and uses previously generated decider tokens (adapted via Layer~$3$ cross-modal attention) to schedule per-step visual token merging across Steps~$2$--$16$.
  \item \textbf{SVTP}~\citep{drama} (\textit{dVLM spatial pruning; Spatial Visual Token Pruning in DRAMA}): Selects salient visual regions prior to denoising using pooled visual--question similarity scores under tile-aligned visual retention budgets; on single-grid backbones without a separate overview view (LaViDa, Dream-VL, and Nemotron-VLM), a stride-$4$ spatial anchor lattice supplies whole-image coverage while remaining tokens are scored in disjoint $8 \times 8$ spatial tiles.
  \item \textbf{LLaDA-FastV}~\citep{lladafastv} (\textit{dVLM attention pruning}): Prunes low-attention visual tokens at an intermediate decoder layer ($L_p=15$) during Step~$1$ and reuses the retained visual subset across Steps~$2$--$16$.
  \item \textbf{RedVTP}~\citep{redvtp} (\textit{dVLM masked-token pruning}): Executes Step~$1$ at full visual resolution and applies one-shot pruning after Step~$1$ by summing head-averaged cross-modal attention across all $D$ decoder layers from answer positions remaining masked after Step~$1$.
\end{itemize}

Across all eleven comparison methods and ReVC, retained visual tokens preserve their native sequence order (with merged clusters ordered by their anchor centers) and apply each backbone's positional encoding---retaining original pre-pruning mRoPE or rotary coordinates on Dream-VL and Nemotron-VLM and contiguous compressed-sequence rotary indexing on LLaDA-V and LaViDa.
In Q4, we further evaluate adaptation to accelerated decoding schedules and high-throughput batched serving architectures (Appendix~\ref{app:per_dataset_q4}).
\cref{tab:app_baselines} summarizes the stage, operator, default settings, and effective compression of all eleven methods and ReVC.

\begin{table}[!htbp]
\centering
\caption{Summary of all eleven visual token compression comparison methods and ReVC across the four evaluated dVLMs, detailing method family, compression entry stage, selection or merging operator, key hyperparameters, and four-backbone mean effective compression (\textbf{Eff.\ Comp.}, \cref{eq:effective_compression}) at $90\%$ nominal compression ($r = 0.10$, $T = 16$). Shading marks ReVC.}
\label{tab:app_baselines}
\vspace{3pt}
{\footnotesize
\setlength{\tabcolsep}{4.6pt}
\resizebox{\textwidth}{!}{%
\begin{tabular}{l|llll|c}
\toprule
\textbf{Method} & \textbf{Family} & \textbf{Compression Entry} & \textbf{Selection / Merge Operator} & \textbf{Key Hyperparameters} & \textbf{Eff.\ Comp.} \\
\midrule
FastV & AR / intra-decoder & Layer $2$ (every step) & Received-attention top-$K$ prune & Prune layer $L_p=2$ & 84.3\% \\
TRIM-Input & AR / input prune & Pre-decoder (before Step $1$) & Visual--text cosine top-$K$ prune & Exact budget $K = \lfloor rN \rfloor$ & 90.0\% \\
DivPrune & AR / diversity & Pre-decoder (before Step $1$) & Greedy max-min farthest-point prune & Cosine feature distance & 90.0\% \\
SparseVLM & AR / progressive & Layers $2, 6, 15$ (every step) & Text-rater prune + token recycling & Three-stage schedule to $r$ & 72.1\% \\
ToMe-Input & AR / input merge & Pre-decoder (before Step $1$) & Iterative bipartite soft matching & Alternating patch merge to $K$ & 90.0\% \\
\midrule
VisionZip & Vision-encoder hybrid & Penultimate ViT (before Step $1$) & Dominant keep + contextual merge & Official $27{:}5$ dom/ctx ratio & 90.0\% \\
PruMerge & Vision-encoder hybrid & Penultimate ViT (before Step $1$) & Salient centers + $k$-NN absorption & $k=\min(32, N-K)$ neighbor merge & 90.0\% \\
\midrule
D\textsuperscript{3}ToM & dVLM dynamic merge & Full Step~1, Layer-$3$ decider & Per-step dynamic bipartite merge & Decider tokens (Layer $3$), Steps $2$--$16$ & 74.3\% \\
SVTP & dVLM spatial prune & Pre-decoder (before Step $1$) & Pooled visual--question tile prune & Tile-aligned budget $\approx rN$ & 90.5\% \\
LLaDA-FastV & dVLM attention prune & Step $1$ mid-layer, reused & Attention prune reused Steps $2$--$16$ & Prune layer $L_p=15$ (Step $1$) & 87.3\% \\
RedVTP & dVLM masked prune & After full-resolution Step $1$ & Masked-answer attention top-$K$ prune & Full Step $1$, pruned Steps $2$--$16$ & 84.4\% \\
\midrule
\rowcolor{oursblue} \textbf{ReVC (Ours)} & \textbf{Dual-space (SGP + LRT)} & \textbf{After Step $1$ + ref.\ forward} & \textbf{Upper-half SGP + Step~1 LRT} & \textbf{$b=1$, $\mathcal{L}_{\mathrm{upper}}$, $\alpha=1$} & 83.8\% \\
\bottomrule
\end{tabular}%
}
}
\end{table}

\FloatBarrier
\section{Cross-Architecture Visual Grid and Compression Characteristics}
\label{app:arch}

\cref{tab:app_arch} compares visual conditioning designs, uncompressed-to-retained visual token counts ($N \to K$ at $90\%$ nominal compression), Step~1 Top-$10\%$ upper-half visual salience mass, and $90\%$ nominal compression accuracy drops across the four dVLMs over nine official benchmarks ($22{,}903$ questions per backbone).
Whereas multi-tile LLaDA-V~\citep{lladav} ($3{,}045 \to 304$ tokens) and native variable-resolution Dream-VL~\citep{dreamvl} ($1{,}283 \to 128$ tokens) expose fine spatial grids to the decoder, LaViDa~\citep{lavida} applies $2\times 2$ spatial pooling before decoding, yielding the smallest mean visual sequence ($680$ tokens, leaving only $K=68$ tokens at $90\%$ nominal compression).

Retained token granularity and salience distribution closely track cross-architecture sensitivity under token-only pruning.
Although multi-tile LLaDA-V exhibits the highest top-$10\%$ salience concentration ($68.2\%$), it retains $K=304$ unpooled tokens ($-8.77$ RedVTP drop), whereas $2\times 2$-pooled LaViDa retains only $K=68$ coarsened tokens capturing $57.2\%$ salience mass and suffers the steepest RedVTP drop ($-19.81$ points, $33.19$ vs.\ Dense $53.00$; only $-2.14$ for ReVC at $50.87$).
Conversely, Nemotron-VLM~\citep{nemotronvlm} combines a diffuse salience profile ($36.7\%$) across its $857$-token causal visual prefix with the mildest RedVTP loss ($-4.43$ points vs.\ $-0.58$ for ReVC).
Across all four backbones and nine official benchmarks, logit-space anchoring reduces the four-backbone mean drop from $-10.62$ to $-1.52$ points and shrinks worst-backbone average degradation from $19.81$ to $2.51$ points.

\begin{table}[!htbp]
\centering
\caption{Cross-architecture visual conditioning characteristics, mean visual token budgets ($N \to K$ at $90\%$ nominal compression), Step~1 Top-$10\%$ upper-half visual salience mass ($\mathcal{L}_{\mathrm{upper}}$), and nine-benchmark mean accuracy drops relative to Dense ($22{,}903$ questions per backbone) for RedVTP and ReVC. Shading marks the four-backbone mean and \textbf{bold} marks smaller drops.}
\label{tab:app_arch}
\vspace{3pt}
{\small
\setlength{\tabcolsep}{5.2pt}
\resizebox{\textwidth}{!}{%
\begin{tabular}{l|l cc|cc}
\toprule
\textbf{Backbone} & \textbf{Visual Conditioning Architecture} & \textbf{Tokens ($N \to K$, $90\%$)} & \textbf{Top-$10\%$ Salience} & \textbf{RedVTP Drop} & \textbf{ReVC Drop} \\
\midrule
LLaDA-V 8B & Multi-tile grid, bidirectional decoder & $3045 \to 304$ & 68.2\% & $-8.77$ & \textbf{$-$2.51} \\
LaViDa 8B & $2\times 2$ spatially pooled grid, bidirectional decoder & $680 \to 68$ & 57.2\% & $-19.81$ & \textbf{$-$2.14} \\
Dream-VL 7B & Native variable-resolution grid, bidirectional decoder & $1283 \to 128$ & 42.9\% & $-9.47$ & \textbf{$-$0.85} \\
Nemotron-VLM 8B & Causal visual prefix, bidirectional answer block & $857 \to 85$ & 36.7\% & $-4.43$ & \textbf{$-$0.58} \\
\midrule
\rowcolor{oursblue} \textbf{Four-Backbone Mean} & \textit{Across four visual conditioning designs} & $1466 \to 146$ & 51.3\% & $-10.62$ & \textbf{$-$1.52} \\
\bottomrule
\end{tabular}%
}
}
\end{table}

\FloatBarrier
\section{Per-Backbone and Per-Benchmark Results}
\label{app:per_dataset}

This appendix reports complete per-backbone, per-method, and per-benchmark measurements across all four main experimental questions (Q1--Q4), together with measured effective visual token compression (\textbf{Eff.\ Comp.}).

\subsection{Main Evaluation across Nine Benchmarks (Q1)}
\label{app:per_dataset_q1}

For each of the four dVLM backbones, three tables report Dense, all eleven comparison methods, and ReVC across nine official benchmarks at mild ($50\%$), moderate ($75\%$), and aggressive ($90\%$) nominal compression: \cref{tab:app_q1_llada_v_p50,tab:app_q1_llada_v_p75,tab:app_q1_llada_v_p90} (LLaDA-V 8B), \cref{tab:app_q1_lavida_p50,tab:app_q1_lavida_p75,tab:app_q1_lavida_p90} (LaViDa 8B), \cref{tab:app_q1_dream_vl_p50,tab:app_q1_dream_vl_p75,tab:app_q1_dream_vl_p90} (Dream-VL 7B), and \cref{tab:app_q1_nemotron_vlm_p50,tab:app_q1_nemotron_vlm_p75,tab:app_q1_nemotron_vlm_p90} (Nemotron-VLM 8B).

The measured \textbf{Eff.\ Comp.} column (\cref{eq:effective_compression}) captures execution differences across compression entry points.
Pre-decoder and vision-encoder methods match nominal compression directly ($50.0\%$, $75.0\%$, and $90.0\%$, with tile rounding on SVTP reaching up to $91.0\%$), whereas progressive and dynamic intra-decoder methods (SparseVLM, D\textsuperscript{3}ToM) retain more visual tokens in shallow layers ($69.2\%$--$76.5\%$ effective compression at $90\%$ nominal).
At $90\%$ nominal compression, ReVC achieves $83.8\%$ effective compression and $1.15$\,s mean latency---comparable to RedVTP ($84.4\%$, $1.11$\,s) and FastV ($83.6\%$--$84.7\%$, $1.05$\,s), and substantially faster than SparseVLM ($69.2\%$--$74.6\%$, $1.47$\,s) while avoiding the severe OCR-4 loss of pre-Step~1 pruners such as SVTP ($27.07$ mean on OCR-4).

\FloatBarrier

\noindent\textbf{LLaDA-V 8B~\citep{lladav} (\cref{tab:app_q1_llada_v_p50,tab:app_q1_llada_v_p75,tab:app_q1_llada_v_p90}).}
Multi-tile LLaDA-V has the largest native visual sequence ($3{,}045$ tokens on average) and generates multi-token rationales on document benchmarks.
At $90\%$ nominal compression (\cref{tab:app_q1_llada_v_p90}), early-layer and input pruners suffer severe degradation on text-dense benchmarks (FastV drops to $8.15$ on DocVQA and $11.12$ on ChartQA, while SparseVLM falls to $16.31$ and $14.44$), and RedVTP still loses $5.83$ points on DocVQA ($78.08$) and $20.32$ points on ChartQA ($58.64$).
ReVC recovers $82.31$ on DocVQA ($-1.60$ from Dense), $64.12$ on InfographicVQA, and $74.84$ on ChartQA ($+16.20$ over RedVTP), averaging $56.75$, $56.54$, and $55.25$ across $50\%$, $75\%$, and $90\%$ nominal compression while cutting latency from $6.63$\,s to $1.84$\,s ($3.60\times$).
The sole benchmark where a comparison method exceeds ReVC at $90\%$ is multiple-choice AI2D (SVTP $56.48$ vs.\ ReVC $50.87$ and Dense $51.88$).
All nine-benchmark accuracies are evaluated on full splits; to enforce compact answer-slice \texttt{lm\_head} parity on LLaDA-V, latency was remeasured on $n=16$ examples/benchmark for TRIM-Input, ToMe-Input, and LLaDA-FastV at $50\%$ and $75\%$ and on $n=32$ for TRIM-Input ($1.63$\,s) and LLaDA-FastV ($1.59$\,s) at $90\%$ (speedups in \cref{tab:main_results,tab:app_q1_llada_v_p50,tab:app_q1_llada_v_p75,tab:app_q1_llada_v_p90} divide full-split Dense $6.63$\,s by method latency; pairing against same-subset $n=32$ Dense $5.87$\,s at $90\%$ gives $3.59\times$ and $3.69\times$, vs.\ full-split $3.60\times$ for ReVC).

\begin{table}[!htbp]
\centering
\caption{Complete nine-benchmark results for \textbf{LLaDA-V 8B} under mild ($50\%$, $r=0.50$) nominal compression (\textbf{InfoVQA}: InfographicVQA; \textbf{RWQA}: RealWorldQA). \textbf{Eff.\ Comp.} reports effective visual token compression across forwards and layers relative to Dense ($T=16$), \textbf{Avg.\ Acc} reports unweighted nine-benchmark mean accuracy ($0$--$100$), \textbf{Lat} reports end-to-end latency in seconds, and \textbf{Spd.} reports speedup over Dense. Shading marks ReVC, and \textbf{bold}/\underline{underline} mark best/second-best compressed accuracy per column.}
\label{tab:app_q1_llada_v_p50}
\vspace{2pt}
{
\setlength{\tabcolsep}{3.0pt}
\resizebox{\textwidth}{!}{%
\begin{tabular}{l|c ccccccccc|ccc}
\toprule
\textbf{Method} & \textbf{Eff.\ Comp.} & \textbf{DocVQA} & \textbf{InfoVQA} & \textbf{ChartQA} & \textbf{TextVQA} & \textbf{AI2D} & \textbf{RWQA} & \textbf{MMStar} & \textbf{MathVista} & \textbf{MMMU} & \textbf{Avg.\ Acc} & \textbf{Lat (s)} & \textbf{Spd.} \\
\midrule
Dense & 0.0\% & 83.91 & 66.04 & 78.96 & 63.02 & 51.88 & 46.80 & 40.35 & 43.80 & 45.11 & 57.76 & 6.63 & 1.00$\times$ \\
\midrule
\multicolumn{14}{l}{\textit{AR \& Input Methods}} \\
FastV & 46.9\% & 15.23 & 31.73 & 17.08 & 33.31 & 47.02 & 34.77 & 27.92 & 27.80 & 41.22 & 30.68 & 3.83 & 1.73$\times$ \\
TRIM-Input & 50.0\% & 50.90 & 45.57 & 62.56 & 49.93 & 50.84 & 41.83 & 34.00 & 36.10 & 42.33 & 46.01 & 3.44 & 1.93$\times$ \\
DivPrune & 50.0\% & 60.64 & 38.86 & 53.28 & 53.34 & 52.40 & 33.99 & 32.47 & 37.50 & 41.22 & 44.85 & 3.83 & 1.73$\times$ \\
SparseVLM & 41.5\% & 43.78 & 45.60 & 42.92 & 46.18 & 48.25 & 35.95 & 30.20 & 33.10 & 40.78 & 40.75 & 4.23 & 1.57$\times$ \\
ToMe-Input & 50.0\% & 69.61 & 54.02 & 71.60 & 60.43 & 53.98 & 40.92 & 36.68 & 41.30 & 43.33 & 52.43 & 3.29 & 2.02$\times$ \\
\midrule
\multicolumn{14}{l}{\textit{Vision-Encoder Hybrids}} \\
VisionZip & 50.0\% & 80.52 & 58.64 & 74.24 & 62.14 & \textbf{56.25} & 40.39 & 39.02 & 41.90 & 44.11 & 55.25 & 3.34 & 1.99$\times$ \\
PruMerge & 50.0\% & 81.30 & 60.14 & 73.04 & 62.09 & \textbf{56.25} & 40.26 & \underline{40.03} & \underline{42.50} & \underline{44.67} & 55.59 & 3.39 & 1.96$\times$ \\
\midrule
\multicolumn{14}{l}{\textit{dVLM Methods}} \\
D\textsuperscript{3}ToM & 42.5\% & 39.71 & 39.20 & 33.24 & 49.14 & 51.78 & 32.55 & 30.22 & 31.30 & 40.67 & 38.65 & 4.09 & 1.62$\times$ \\
SVTP & 53.4\% & 61.41 & 44.39 & 53.80 & 57.84 & 55.02 & 38.95 & 35.99 & 40.20 & 42.22 & 47.76 & 3.51 & 1.89$\times$ \\
LLaDA-FastV & 48.5\% & 77.89 & 56.58 & \underline{76.40} & \textbf{63.23} & 52.85 & \textbf{44.18} & 37.51 & \textbf{43.00} & 44.22 & 55.10 & 3.35 & 1.98$\times$ \\
RedVTP & 46.9\% & \textbf{83.46} & \underline{65.00} & 74.40 & \underline{63.21} & \underline{55.28} & 40.92 & 38.64 & 40.00 & 43.44 & \underline{56.04} & 3.81 & 1.74$\times$ \\
\midrule
\rowcolor{oursblue} \textbf{ReVC (Ours)} & 43.8\% & \underline{83.46} & \textbf{65.87} & \textbf{77.12} & 61.68 & 52.40 & \underline{43.79} & \textbf{40.10} & 41.60 & \textbf{44.78} & \textbf{56.75} & 3.73 & 1.78$\times$ \\
\bottomrule
\end{tabular}%
}
}
\end{table}

\begin{table}[!htbp]
\centering
\caption{Complete nine-benchmark results for \textbf{LLaDA-V 8B} under moderate ($75\%$, $r=0.25$) nominal compression (\textbf{InfoVQA}: InfographicVQA; \textbf{RWQA}: RealWorldQA). \textbf{Eff.\ Comp.} reports effective visual token compression across forwards and layers relative to Dense ($T=16$), \textbf{Avg.\ Acc} reports unweighted nine-benchmark mean accuracy ($0$--$100$), \textbf{Lat} reports end-to-end latency in seconds, and \textbf{Spd.} reports speedup over Dense. Shading marks ReVC, and \textbf{bold}/\underline{underline} mark best/second-best compressed accuracy per column.}
\label{tab:app_q1_llada_v_p75}
\vspace{2pt}
{
\setlength{\tabcolsep}{3.0pt}
\resizebox{\textwidth}{!}{%
\begin{tabular}{l|c ccccccccc|ccc}
\toprule
\textbf{Method} & \textbf{Eff.\ Comp.} & \textbf{DocVQA} & \textbf{InfoVQA} & \textbf{ChartQA} & \textbf{TextVQA} & \textbf{AI2D} & \textbf{RWQA} & \textbf{MMStar} & \textbf{MathVista} & \textbf{MMMU} & \textbf{Avg.\ Acc} & \textbf{Lat (s)} & \textbf{Spd.} \\
\midrule
Dense & 0.0\% & 83.91 & 66.04 & 78.96 & 63.02 & 51.88 & 46.80 & 40.35 & 43.80 & 45.11 & 57.76 & 6.63 & 1.00$\times$ \\
\midrule
\multicolumn{14}{l}{\textit{AR \& Input Methods}} \\
FastV & 70.3\% & 8.97 & 21.98 & 11.84 & 14.66 & 46.24 & 26.14 & 21.46 & 25.80 & 37.11 & 23.80 & 2.48 & 2.67$\times$ \\
TRIM-Input & 75.0\% & 32.53 & 34.29 & 42.84 & 39.08 & 50.03 & 38.56 & 28.81 & 31.80 & 42.67 & 37.85 & 2.27 & 2.92$\times$ \\
DivPrune & 75.0\% & 38.53 & 28.32 & 29.24 & 43.09 & 52.43 & 32.42 & 29.51 & 30.50 & 40.22 & 36.03 & 2.35 & 2.82$\times$ \\
SparseVLM & 62.2\% & 23.00 & 30.03 & 21.68 & 31.13 & 46.41 & 30.07 & 26.56 & 28.10 & 40.67 & 30.85 & 3.15 & 2.11$\times$ \\
ToMe-Input & 75.0\% & 42.94 & 37.45 & 49.12 & 54.74 & 53.27 & 34.25 & 32.74 & 37.30 & 41.22 & 42.56 & 2.13 & 3.12$\times$ \\
\midrule
\multicolumn{14}{l}{\textit{Vision-Encoder Hybrids}} \\
VisionZip & 75.0\% & 69.26 & 46.98 & 64.12 & 58.34 & 54.60 & 39.87 & 35.26 & 39.70 & \underline{43.22} & 50.15 & 2.10 & 3.16$\times$ \\
PruMerge & 75.0\% & 71.97 & 48.31 & 63.00 & 58.48 & \underline{55.21} & \underline{41.70} & \underline{36.85} & 37.10 & 42.44 & 50.56 & 2.13 & 3.11$\times$ \\
\midrule
\multicolumn{14}{l}{\textit{dVLM Methods}} \\
D\textsuperscript{3}ToM & 63.7\% & 23.93 & 28.54 & 18.68 & 28.29 & 49.71 & 31.24 & 26.33 & 28.70 & 39.67 & 30.57 & 2.89 & 2.29$\times$ \\
SVTP & 73.6\% & 53.95 & 34.82 & 56.24 & 52.39 & \textbf{55.47} & 40.92 & 34.14 & \underline{40.20} & 41.56 & 45.52 & 2.30 & 2.88$\times$ \\
LLaDA-FastV & 72.8\% & 60.66 & 42.43 & 63.76 & 58.43 & 53.59 & 41.31 & 33.23 & 36.50 & 43.11 & 48.11 & 2.22 & 2.98$\times$ \\
RedVTP & 70.3\% & \underline{81.61} & \underline{62.15} & \underline{67.44} & \underline{61.48} & 53.72 & 40.78 & 31.99 & 36.60 & 42.67 & \underline{53.16} & 2.53 & 2.62$\times$ \\
\midrule
\rowcolor{oursblue} \textbf{ReVC (Ours)} & 68.8\% & \textbf{83.18} & \textbf{65.43} & \textbf{76.52} & \textbf{61.61} & 51.62 & \textbf{46.14} & \textbf{37.29} & \textbf{43.00} & \textbf{44.11} & \textbf{56.54} & 2.52 & 2.63$\times$ \\
\bottomrule
\end{tabular}%
}
}
\end{table}

\begin{table}[!htbp]
\centering
\caption{Complete nine-benchmark results for \textbf{LLaDA-V 8B} under aggressive ($90\%$, $r=0.10$) nominal compression (\textbf{InfoVQA}: InfographicVQA; \textbf{RWQA}: RealWorldQA). \textbf{Eff.\ Comp.} reports effective visual token compression across forwards and layers relative to Dense ($T=16$), \textbf{Avg.\ Acc} reports unweighted nine-benchmark mean accuracy ($0$--$100$), \textbf{Lat} reports end-to-end latency in seconds, and \textbf{Spd.} reports speedup over Dense. Shading marks ReVC, and \textbf{bold}/\underline{underline} mark best/second-best compressed accuracy per column.}
\label{tab:app_q1_llada_v_p90}
\vspace{2pt}
{
\setlength{\tabcolsep}{3.0pt}
\resizebox{\textwidth}{!}{%
\begin{tabular}{l|c ccccccccc|ccc}
\toprule
\textbf{Method} & \textbf{Eff.\ Comp.} & \textbf{DocVQA} & \textbf{InfoVQA} & \textbf{ChartQA} & \textbf{TextVQA} & \textbf{AI2D} & \textbf{RWQA} & \textbf{MMStar} & \textbf{MathVista} & \textbf{MMMU} & \textbf{Avg.\ Acc} & \textbf{Lat (s)} & \textbf{Spd.} \\
\midrule
Dense & 0.0\% & 83.91 & 66.04 & 78.96 & 63.02 & 51.88 & 46.80 & 40.35 & 43.80 & 45.11 & 57.76 & 6.63 & 1.00$\times$ \\
\midrule
\multicolumn{14}{l}{\textit{AR \& Input Methods}} \\
FastV & 84.4\% & 8.15 & 21.17 & 11.12 & 8.36 & 49.68 & 24.44 & 19.58 & 25.60 & 38.11 & 22.91 & 1.67 & 3.96$\times$ \\
TRIM-Input & 90.0\% & 18.95 & 25.70 & 25.12 & 27.55 & 49.90 & 28.63 & 24.44 & 28.00 & 40.67 & 29.88 & 1.63 & 4.06$\times$ \\
DivPrune & 90.0\% & 21.51 & 24.29 & 13.92 & 30.28 & 54.63 & 26.27 & 27.34 & 29.00 & 40.56 & 29.76 & 1.45 & 4.56$\times$ \\
SparseVLM & 74.6\% & 16.31 & 25.48 & 14.44 & 22.53 & 45.69 & 24.84 & 23.54 & 28.10 & 39.00 & 26.66 & 2.52 & 2.63$\times$ \\
ToMe-Input & 90.0\% & 24.50 & 27.29 & 23.44 & 42.01 & \underline{55.93} & 29.54 & 29.52 & 31.90 & 39.33 & 33.72 & 1.47 & 4.52$\times$ \\
\midrule
\multicolumn{14}{l}{\textit{Vision-Encoder Hybrids}} \\
VisionZip & 90.0\% & 43.47 & 32.44 & 43.08 & 49.51 & 53.08 & 35.16 & 32.62 & 32.80 & 41.56 & 40.41 & 1.48 & 4.47$\times$ \\
PruMerge & 90.0\% & 46.57 & 33.81 & 45.76 & 50.65 & 53.43 & \underline{36.08} & \underline{33.05} & 32.30 & \underline{41.89} & 41.50 & 1.48 & 4.50$\times$ \\
\midrule
\multicolumn{14}{l}{\textit{dVLM Methods}} \\
D\textsuperscript{3}ToM & 76.5\% & 20.61 & 28.09 & 16.60 & 18.07 & 50.71 & 26.14 & 23.52 & 27.20 & 40.11 & 27.90 & 2.20 & 3.02$\times$ \\
SVTP & 90.0\% & 33.24 & 27.11 & 31.56 & 34.92 & \textbf{56.48} & 35.16 & 26.90 & 29.40 & 39.56 & 34.92 & 1.42 & 4.68$\times$ \\
LLaDA-FastV & 87.4\% & 31.86 & 27.40 & 32.24 & 42.62 & 49.45 & 33.07 & 26.84 & 30.70 & 41.22 & 35.04 & 1.59 & 4.17$\times$ \\
RedVTP & 84.4\% & \underline{78.08} & \underline{58.11} & \underline{58.64} & \underline{57.90} & 53.43 & 34.25 & 27.81 & \underline{33.90} & 38.78 & \underline{48.99} & 1.77 & 3.74$\times$ \\
\midrule
\rowcolor{oursblue} \textbf{ReVC (Ours)} & 83.8\% & \textbf{82.31} & \textbf{64.12} & \textbf{74.84} & \textbf{61.08} & 50.87 & \textbf{45.10} & \textbf{36.12} & \textbf{40.60} & \textbf{42.22} & \textbf{55.25} & 1.84 & 3.60$\times$ \\
\bottomrule
\end{tabular}%
}
}
\end{table}

\FloatBarrier

\noindent\textbf{LaViDa 8B~\citep{lavida} (\cref{tab:app_q1_lavida_p50,tab:app_q1_lavida_p75,tab:app_q1_lavida_p90}).}
LaViDa operates on a compact $2\times 2$ spatially pooled grid ($680$ visual tokens on average, leaving $68$ tokens at $90\%$ nominal compression).
At $50\%$ nominal compression (\cref{tab:app_q1_lavida_p50}), vision-encoder hybrids retain higher accuracy (VisionZip $49.88$, PruMerge $49.86$) than RedVTP ($44.46$), whereas at $75\%$ and $90\%$ all comparison methods degrade sharply on OCR-4: at $90\%$ (\cref{tab:app_q1_lavida_p90}), RedVTP falls to $18.49$ on DocVQA, $19.32$ on ChartQA, and $16.94$ on TextVQA, while PruMerge drops to $28.46$, $40.04$, and $36.77$.
By contrast, ReVC preserves $56.08$ on DocVQA, $61.68$ on ChartQA, and $49.29$ on TextVQA, averaging $51.91$, $51.62$, and $50.87$ across $50\%$, $75\%$, and $90\%$ nominal compression and leading every benchmark at $75\%$ and $90\%$.

\begin{table}[!htbp]
\centering
\caption{Complete nine-benchmark results for \textbf{LaViDa 8B} under mild ($50\%$, $r=0.50$) nominal compression (\textbf{InfoVQA}: InfographicVQA; \textbf{RWQA}: RealWorldQA). \textbf{Eff.\ Comp.} reports effective visual token compression across forwards and layers relative to Dense ($T=16$), \textbf{Avg.\ Acc} reports unweighted nine-benchmark mean accuracy ($0$--$100$), \textbf{Lat} reports end-to-end latency in seconds, and \textbf{Spd.} reports speedup over Dense. Shading marks ReVC, and \textbf{bold}/\underline{underline} mark best/second-best compressed accuracy per column.}
\label{tab:app_q1_lavida_p50}
\vspace{2pt}
{
\setlength{\tabcolsep}{3.0pt}
\resizebox{\textwidth}{!}{%
\begin{tabular}{l|c ccccccccc|ccc}
\toprule
\textbf{Method} & \textbf{Eff.\ Comp.} & \textbf{DocVQA} & \textbf{InfoVQA} & \textbf{ChartQA} & \textbf{TextVQA} & \textbf{AI2D} & \textbf{RWQA} & \textbf{MMStar} & \textbf{MathVista} & \textbf{MMMU} & \textbf{Avg.\ Acc} & \textbf{Lat (s)} & \textbf{Spd.} \\
\midrule
Dense & 0.0\% & 62.28 & 35.87 & 65.96 & 55.18 & 69.40 & 53.33 & 46.12 & 44.90 & 44.00 & 53.00 & 1.72 & 1.00$\times$ \\
\midrule
\multicolumn{14}{l}{\textit{AR \& Input Methods}} \\
FastV & 46.9\% & 23.70 & 24.27 & 20.20 & 33.40 & 66.26 & 46.14 & 40.19 & 39.10 & 41.67 & 37.21 & 1.27 & 1.36$\times$ \\
TRIM-Input & 50.0\% & 35.28 & 28.61 & 46.88 & 38.88 & 67.10 & 48.50 & 41.67 & 42.70 & 41.67 & 43.48 & 1.30 & 1.32$\times$ \\
DivPrune & 50.0\% & 39.86 & 26.77 & 48.56 & 41.35 & 68.20 & 50.72 & 41.84 & 41.30 & \textbf{43.56} & 44.68 & 1.29 & 1.34$\times$ \\
SparseVLM & 39.9\% & 30.65 & 25.59 & 24.96 & 39.49 & 66.90 & 48.89 & 42.41 & 39.90 & 42.44 & 40.14 & 1.39 & 1.24$\times$ \\
ToMe-Input & 50.0\% & 45.39 & 30.01 & 53.44 & 48.90 & 68.30 & 51.76 & \underline{45.34} & \underline{43.10} & 43.00 & 47.69 & 1.25 & 1.38$\times$ \\
\midrule
\multicolumn{14}{l}{\textit{Vision-Encoder Hybrids}} \\
VisionZip & 50.0\% & 54.62 & \underline{31.80} & \underline{59.12} & \underline{52.75} & 68.01 & \textbf{53.46} & 43.91 & 42.70 & 42.56 & \underline{49.88} & 1.26 & 1.37$\times$ \\
PruMerge & 50.0\% & \underline{55.18} & 31.27 & 59.04 & 52.69 & 68.39 & \underline{52.81} & 43.59 & \textbf{43.30} & 42.44 & 49.86 & 1.23 & 1.40$\times$ \\
\midrule
\multicolumn{14}{l}{\textit{dVLM Methods}} \\
D\textsuperscript{3}ToM & 41.0\% & 28.71 & 25.81 & 28.72 & 42.09 & 66.16 & 46.54 & 41.51 & 39.60 & 42.67 & 40.20 & 1.33 & 1.30$\times$ \\
SVTP & 56.0\% & 38.72 & 27.52 & 46.40 & 46.34 & \underline{69.01} & 51.63 & 44.30 & 42.20 & \textbf{43.56} & 45.52 & 1.17 & 1.47$\times$ \\
LLaDA-FastV & 48.5\% & 37.65 & 27.74 & 48.52 & 48.11 & 67.91 & 51.76 & 44.40 & 42.60 & 42.89 & 45.73 & 1.27 & 1.36$\times$ \\
RedVTP & 46.9\% & 41.01 & 27.75 & 41.68 & 45.64 & 67.36 & 50.85 & 43.01 & 41.10 & 41.78 & 44.46 & 1.29 & 1.33$\times$ \\
\midrule
\rowcolor{oursblue} \textbf{ReVC (Ours)} & 43.8\% & \textbf{60.28} & \textbf{35.05} & \textbf{63.60} & \textbf{54.26} & \textbf{69.20} & 52.55 & \textbf{46.39} & 42.50 & \underline{43.33} & \textbf{51.91} & 1.40 & 1.23$\times$ \\
\bottomrule
\end{tabular}%
}
}
\end{table}

\begin{table}[!htbp]
\centering
\caption{Complete nine-benchmark results for \textbf{LaViDa 8B} under moderate ($75\%$, $r=0.25$) nominal compression (\textbf{InfoVQA}: InfographicVQA; \textbf{RWQA}: RealWorldQA). \textbf{Eff.\ Comp.} reports effective visual token compression across forwards and layers relative to Dense ($T=16$), \textbf{Avg.\ Acc} reports unweighted nine-benchmark mean accuracy ($0$--$100$), \textbf{Lat} reports end-to-end latency in seconds, and \textbf{Spd.} reports speedup over Dense. Shading marks ReVC, and \textbf{bold}/\underline{underline} mark best/second-best compressed accuracy per column.}
\label{tab:app_q1_lavida_p75}
\vspace{2pt}
{
\setlength{\tabcolsep}{3.0pt}
\resizebox{\textwidth}{!}{%
\begin{tabular}{l|c ccccccccc|ccc}
\toprule
\textbf{Method} & \textbf{Eff.\ Comp.} & \textbf{DocVQA} & \textbf{InfoVQA} & \textbf{ChartQA} & \textbf{TextVQA} & \textbf{AI2D} & \textbf{RWQA} & \textbf{MMStar} & \textbf{MathVista} & \textbf{MMMU} & \textbf{Avg.\ Acc} & \textbf{Lat (s)} & \textbf{Spd.} \\
\midrule
Dense & 0.0\% & 62.28 & 35.87 & 65.96 & 55.18 & 69.40 & 53.33 & 46.12 & 44.90 & 44.00 & 53.00 & 1.72 & 1.00$\times$ \\
\midrule
\multicolumn{14}{l}{\textit{AR \& Input Methods}} \\
FastV & 70.3\% & 12.96 & 21.54 & 14.08 & 19.21 & 65.64 & 41.70 & 35.52 & 37.70 & 41.33 & 32.19 & 1.11 & 1.55$\times$ \\
TRIM-Input & 75.0\% & 21.42 & 24.95 & 30.32 & 27.24 & 65.64 & 44.84 & 37.92 & 38.80 & 42.56 & 37.08 & 1.13 & 1.53$\times$ \\
DivPrune & 75.0\% & 22.91 & 23.24 & 28.64 & 26.27 & 66.09 & 44.31 & 39.15 & 39.10 & 42.33 & 36.89 & 1.08 & 1.60$\times$ \\
SparseVLM & 59.9\% & 20.43 & 23.81 & 17.80 & 29.22 & 65.22 & 45.88 & 41.69 & 37.90 & 41.56 & 35.95 & 1.26 & 1.37$\times$ \\
ToMe-Input & 75.0\% & 29.69 & 25.74 & 35.52 & 39.18 & 67.00 & 47.06 & 42.23 & 40.80 & 42.56 & 41.09 & 1.07 & 1.61$\times$ \\
\midrule
\multicolumn{14}{l}{\textit{Vision-Encoder Hybrids}} \\
VisionZip & 75.0\% & 43.62 & 27.41 & 48.52 & 47.77 & 66.74 & 50.85 & 42.41 & 39.60 & 42.11 & 45.45 & 1.05 & 1.64$\times$ \\
PruMerge & 75.0\% & \underline{44.30} & \underline{27.53} & \underline{48.80} & \underline{48.45} & 66.87 & \underline{52.29} & 42.33 & 40.40 & 42.89 & \underline{45.98} & 1.08 & 1.60$\times$ \\
\midrule
\multicolumn{14}{l}{\textit{dVLM Methods}} \\
D\textsuperscript{3}ToM & 61.5\% & 20.80 & 23.86 & 22.40 & 34.24 & 65.51 & 46.80 & 40.99 & 39.10 & 41.67 & 37.26 & 1.18 & 1.45$\times$ \\
SVTP & 70.8\% & 36.78 & 26.20 & 45.20 & 45.30 & \underline{69.14} & 50.59 & \underline{44.61} & \underline{42.40} & \underline{43.78} & 44.89 & 1.08 & 1.59$\times$ \\
LLaDA-FastV & 72.8\% & 23.46 & 24.57 & 27.88 & 37.76 & 66.87 & 49.41 & 41.80 & 41.30 & 42.11 & 39.46 & 1.09 & 1.59$\times$ \\
RedVTP & 70.3\% & 27.40 & 24.54 & 25.92 & 31.15 & 65.93 & 45.10 & 39.88 & 37.90 & 41.67 & 37.72 & 1.14 & 1.52$\times$ \\
\midrule
\rowcolor{oursblue} \textbf{ReVC (Ours)} & 68.8\% & \textbf{57.72} & \textbf{34.97} & \textbf{63.44} & \textbf{51.51} & \textbf{69.46} & \textbf{53.20} & \textbf{45.80} & \textbf{44.60} & \textbf{43.89} & \textbf{51.62} & 1.19 & 1.45$\times$ \\
\bottomrule
\end{tabular}%
}
}
\end{table}

\begin{table}[!htbp]
\centering
\caption{Complete nine-benchmark results for \textbf{LaViDa 8B} under aggressive ($90\%$, $r=0.10$) nominal compression (\textbf{InfoVQA}: InfographicVQA; \textbf{RWQA}: RealWorldQA). \textbf{Eff.\ Comp.} reports effective visual token compression across forwards and layers relative to Dense ($T=16$), \textbf{Avg.\ Acc} reports unweighted nine-benchmark mean accuracy ($0$--$100$), \textbf{Lat} reports end-to-end latency in seconds, and \textbf{Spd.} reports speedup over Dense. Shading marks ReVC, and \textbf{bold}/\underline{underline} mark best/second-best compressed accuracy per column.}
\label{tab:app_q1_lavida_p90}
\vspace{2pt}
{
\setlength{\tabcolsep}{3.0pt}
\resizebox{\textwidth}{!}{%
\begin{tabular}{l|c ccccccccc|ccc}
\toprule
\textbf{Method} & \textbf{Eff.\ Comp.} & \textbf{DocVQA} & \textbf{InfoVQA} & \textbf{ChartQA} & \textbf{TextVQA} & \textbf{AI2D} & \textbf{RWQA} & \textbf{MMStar} & \textbf{MathVista} & \textbf{MMMU} & \textbf{Avg.\ Acc} & \textbf{Lat (s)} & \textbf{Spd.} \\
\midrule
Dense & 0.0\% & 62.28 & 35.87 & 65.96 & 55.18 & 69.40 & 53.33 & 46.12 & 44.90 & 44.00 & 53.00 & 1.72 & 1.00$\times$ \\
\midrule
\multicolumn{14}{l}{\textit{AR \& Input Methods}} \\
FastV & 84.4\% & 8.78 & 19.62 & 12.96 & 10.81 & 64.31 & 39.61 & 30.13 & 37.10 & 41.56 & 29.43 & 0.95 & 1.81$\times$ \\
TRIM-Input & 90.0\% & 13.45 & 21.65 & 19.40 & 17.40 & 65.35 & 42.61 & 34.75 & 37.00 & 42.33 & 32.66 & 0.93 & 1.85$\times$ \\
DivPrune & 90.0\% & 13.06 & 20.98 & 17.76 & 15.09 & 65.38 & 42.48 & 34.21 & 35.40 & 41.56 & 31.77 & 0.89 & 1.93$\times$ \\
SparseVLM & 71.8\% & 13.66 & 22.55 & 14.76 & 19.05 & 65.35 & 43.01 & 37.90 & 37.10 & 42.11 & 32.83 & 1.13 & 1.53$\times$ \\
ToMe-Input & 90.0\% & 21.65 & \underline{24.77} & 24.76 & 30.13 & \underline{66.39} & 45.23 & 39.62 & 38.80 & 41.56 & 36.99 & 0.88 & 1.96$\times$ \\
\midrule
\multicolumn{14}{l}{\textit{Vision-Encoder Hybrids}} \\
VisionZip & 90.0\% & 27.08 & 24.43 & 38.08 & 34.99 & 65.90 & 47.84 & 40.66 & 37.50 & \underline{43.44} & 39.99 & 0.89 & 1.95$\times$ \\
PruMerge & 90.0\% & \underline{28.46} & 24.09 & \underline{40.04} & \underline{36.77} & 66.26 & \underline{47.97} & \underline{41.08} & \underline{39.20} & 42.11 & \underline{40.66} & 0.89 & 1.94$\times$ \\
\midrule
\multicolumn{14}{l}{\textit{dVLM Methods}} \\
D\textsuperscript{3}ToM & 73.9\% & 15.35 & 23.16 & 18.52 & 21.62 & 65.64 & 42.09 & 38.77 & 38.30 & 42.56 & 34.00 & 1.01 & 1.71$\times$ \\
SVTP & 90.0\% & 14.21 & 21.24 & 21.92 & 19.03 & 64.73 & 44.05 & 31.64 & 37.10 & 42.33 & 32.92 & 0.88 & 1.95$\times$ \\
LLaDA-FastV & 87.4\% & 14.78 & 21.52 & 18.60 & 21.08 & 65.51 & 44.58 & 38.92 & 37.20 & 41.44 & 33.74 & 0.91 & 1.90$\times$ \\
RedVTP & 84.4\% & 18.49 & 22.31 & 19.32 & 16.94 & 65.03 & 40.78 & 35.34 & 38.20 & 42.33 & 33.19 & 0.97 & 1.78$\times$ \\
\midrule
\rowcolor{oursblue} \textbf{ReVC (Ours)} & 83.8\% & \textbf{56.08} & \textbf{35.08} & \textbf{61.68} & \textbf{49.29} & \textbf{69.53} & \textbf{53.59} & \textbf{45.16} & \textbf{43.50} & \textbf{43.89} & \textbf{50.87} & 1.01 & 1.71$\times$ \\
\bottomrule
\end{tabular}%
}
}
\end{table}

\FloatBarrier

\noindent\textbf{Dream-VL 7B~\citep{dreamvl} (\cref{tab:app_q1_dream_vl_p50,tab:app_q1_dream_vl_p75,tab:app_q1_dream_vl_p90}).}
Dream-VL processes native variable-resolution grids ($1{,}283$ tokens on average) and attains the highest Dense nine-benchmark score ($72.65$, including $93.88$ on DocVQA and $86.68$ on ChartQA).
Across $50\%$, $75\%$, and $90\%$ nominal compression, ReVC remains within $0.03$, $0.48$, and $0.85$ points of Dense ($72.62 \to 72.17 \to 71.80$) while accelerating inference by $1.37\times$, $1.88\times$, and $2.44\times$ ($2.23 \to 0.91$\,s).
At $90\%$ nominal compression (\cref{tab:app_q1_dream_vl_p90}), ReVC retains $93.41$ on DocVQA ($-0.47$), $78.27$ on InfographicVQA ($-0.67$), $84.68$ on ChartQA ($-2.00$), and $79.21$ on AI2D ($-0.68$), outperforming RedVTP ($63.18$) by $+8.62$ points and SparseVLM ($61.08$, $1.19$\,s) by $+10.72$ points while ranking first among compressed methods across all nine benchmarks.

\begin{table}[!htbp]
\centering
\caption{Complete nine-benchmark results for \textbf{Dream-VL 7B} under mild ($50\%$, $r=0.50$) nominal compression (\textbf{InfoVQA}: InfographicVQA; \textbf{RWQA}: RealWorldQA). \textbf{Eff.\ Comp.} reports effective visual token compression across forwards and layers relative to Dense ($T=16$), \textbf{Avg.\ Acc} reports unweighted nine-benchmark mean accuracy ($0$--$100$), \textbf{Lat} reports end-to-end latency in seconds, and \textbf{Spd.} reports speedup over Dense. Shading marks ReVC, and \textbf{bold}/\underline{underline} mark best/second-best compressed accuracy per column.}
\label{tab:app_q1_dream_vl_p50}
\vspace{2pt}
{
\setlength{\tabcolsep}{3.0pt}
\resizebox{\textwidth}{!}{%
\begin{tabular}{l|c ccccccccc|ccc}
\toprule
\textbf{Method} & \textbf{Eff.\ Comp.} & \textbf{DocVQA} & \textbf{InfoVQA} & \textbf{ChartQA} & \textbf{TextVQA} & \textbf{AI2D} & \textbf{RWQA} & \textbf{MMStar} & \textbf{MathVista} & \textbf{MMMU} & \textbf{Avg.\ Acc} & \textbf{Lat (s)} & \textbf{Spd.} \\
\midrule
Dense & 0.0\% & 93.88 & 78.94 & 86.68 & 77.91 & 79.89 & 67.58 & 58.08 & 58.30 & 52.56 & 72.65 & 2.23 & 1.00$\times$ \\
\midrule
\multicolumn{14}{l}{\textit{AR \& Input Methods}} \\
FastV & 46.4\% & 87.51 & 63.41 & 67.40 & 72.58 & 77.46 & 62.75 & 53.90 & 50.80 & 51.22 & 65.23 & 1.47 & 1.52$\times$ \\
TRIM-Input & 50.0\% & 73.76 & 62.67 & 71.32 & 64.01 & 75.62 & 64.31 & 53.07 & 49.80 & \textbf{52.00} & 62.95 & 1.44 & 1.55$\times$ \\
DivPrune & 50.0\% & 92.27 & 68.00 & 79.08 & 75.66 & 77.69 & 65.36 & 52.67 & 52.60 & \underline{51.78} & 68.34 & 1.47 & 1.52$\times$ \\
SparseVLM & 38.5\% & 93.10 & 74.93 & 81.64 & 76.56 & 77.98 & 66.67 & 55.64 & 55.20 & 51.56 & 70.36 & 1.68 & 1.32$\times$ \\
ToMe-Input & 50.0\% & 91.41 & 67.24 & 78.52 & 73.20 & 78.27 & 65.49 & 53.95 & 55.90 & 51.11 & 68.34 & 1.40 & 1.59$\times$ \\
\midrule
\multicolumn{14}{l}{\textit{Vision-Encoder Hybrids}} \\
VisionZip & 50.0\% & 93.17 & 74.44 & 82.28 & 75.45 & 78.63 & 66.41 & 55.22 & 57.00 & 51.11 & 70.41 & 1.46 & 1.53$\times$ \\
PruMerge & 50.0\% & 93.33 & 74.94 & 83.24 & 75.41 & \underline{78.89} & \textbf{67.19} & \underline{56.09} & \underline{58.30} & \underline{51.78} & \underline{71.02} & 1.46 & 1.52$\times$ \\
\midrule
\multicolumn{14}{l}{\textit{dVLM Methods}} \\
D\textsuperscript{3}ToM & 40.2\% & 90.70 & 66.58 & 74.56 & 75.59 & 75.29 & 63.40 & 50.48 & 51.20 & 49.78 & 66.40 & 1.56 & 1.43$\times$ \\
SVTP & 52.4\% & 67.94 & 50.72 & 60.24 & 65.32 & 73.28 & 62.48 & 49.87 & 49.50 & 49.22 & 58.73 & 1.38 & 1.61$\times$ \\
LLaDA-FastV & 48.3\% & 93.34 & 76.25 & 80.28 & \underline{77.68} & 76.52 & 66.41 & 52.97 & 53.40 & 49.89 & 69.64 & 1.44 & 1.55$\times$ \\
RedVTP & 46.9\% & \underline{93.80} & \underline{78.33} & \underline{83.40} & \textbf{77.76} & 77.20 & \underline{66.93} & 54.96 & 54.50 & 51.11 & 70.89 & 1.48 & 1.51$\times$ \\
\midrule
\rowcolor{oursblue} \textbf{ReVC (Ours)} & 43.8\% & \textbf{93.85} & \textbf{79.11} & \textbf{86.64} & 77.63 & \textbf{79.66} & \textbf{67.19} & \textbf{58.18} & \textbf{59.90} & 51.44 & \textbf{72.62} & 1.62 & 1.37$\times$ \\
\bottomrule
\end{tabular}%
}
}
\end{table}

\begin{table}[!htbp]
\centering
\caption{Complete nine-benchmark results for \textbf{Dream-VL 7B} under moderate ($75\%$, $r=0.25$) nominal compression (\textbf{InfoVQA}: InfographicVQA; \textbf{RWQA}: RealWorldQA). \textbf{Eff.\ Comp.} reports effective visual token compression across forwards and layers relative to Dense ($T=16$), \textbf{Avg.\ Acc} reports unweighted nine-benchmark mean accuracy ($0$--$100$), \textbf{Lat} reports end-to-end latency in seconds, and \textbf{Spd.} reports speedup over Dense. Shading marks ReVC, and \textbf{bold}/\underline{underline} mark best/second-best compressed accuracy per column.}
\label{tab:app_q1_dream_vl_p75}
\vspace{2pt}
{
\setlength{\tabcolsep}{3.0pt}
\resizebox{\textwidth}{!}{%
\begin{tabular}{l|c ccccccccc|ccc}
\toprule
\textbf{Method} & \textbf{Eff.\ Comp.} & \textbf{DocVQA} & \textbf{InfoVQA} & \textbf{ChartQA} & \textbf{TextVQA} & \textbf{AI2D} & \textbf{RWQA} & \textbf{MMStar} & \textbf{MathVista} & \textbf{MMMU} & \textbf{Avg.\ Acc} & \textbf{Lat (s)} & \textbf{Spd.} \\
\midrule
Dense & 0.0\% & 93.88 & 78.94 & 86.68 & 77.91 & 79.89 & 67.58 & 58.08 & 58.30 & 52.56 & 72.65 & 2.23 & 1.00$\times$ \\
\midrule
\multicolumn{14}{l}{\textit{AR \& Input Methods}} \\
FastV & 69.6\% & 66.00 & 44.71 & 40.00 & 61.24 & 72.18 & 59.35 & 46.97 & 42.80 & 48.78 & 53.56 & 1.08 & 2.06$\times$ \\
TRIM-Input & 75.0\% & 51.47 & 44.86 & 49.32 & 49.25 & 70.66 & 62.35 & 48.51 & 45.20 & 49.89 & 52.39 & 1.02 & 2.18$\times$ \\
DivPrune & 75.0\% & 85.47 & 53.26 & 62.40 & 69.96 & 72.54 & 59.48 & 46.25 & 45.60 & 50.11 & 60.56 & 1.01 & 2.20$\times$ \\
SparseVLM & 57.7\% & 90.81 & 68.44 & 70.96 & 75.75 & 75.91 & 64.44 & \underline{51.07} & 47.70 & 49.89 & 66.11 & 1.38 & 1.61$\times$ \\
ToMe-Input & 75.0\% & 74.32 & 46.12 & 57.16 & 60.61 & 73.45 & 61.18 & 47.28 & 49.80 & \textbf{51.33} & 57.92 & 0.98 & 2.28$\times$ \\
\midrule
\multicolumn{14}{l}{\textit{Vision-Encoder Hybrids}} \\
VisionZip & 75.0\% & 89.89 & 63.06 & 75.92 & 71.31 & 76.10 & \underline{66.54} & 49.02 & 54.20 & 50.11 & 66.24 & 1.03 & 2.17$\times$ \\
PruMerge & 75.0\% & 90.65 & 64.90 & 77.16 & 71.95 & \underline{76.20} & 66.27 & 49.10 & \underline{55.00} & 50.44 & 66.85 & 1.04 & 2.15$\times$ \\
\midrule
\multicolumn{14}{l}{\textit{dVLM Methods}} \\
D\textsuperscript{3}ToM & 60.3\% & 77.73 & 46.66 & 48.48 & 66.16 & 70.40 & 57.12 & 44.98 & 45.20 & 47.89 & 56.07 & 1.22 & 1.83$\times$ \\
SVTP & 76.7\% & 49.31 & 37.34 & 41.44 & 48.18 & 69.01 & 59.35 & 45.07 & 44.20 & 47.56 & 49.05 & 0.98 & 2.28$\times$ \\
LLaDA-FastV & 72.5\% & 89.66 & 67.06 & 65.64 & 73.93 & 71.28 & 66.14 & 45.02 & 46.20 & 50.00 & 63.88 & 1.03 & 2.17$\times$ \\
RedVTP & 70.3\% & \underline{93.30} & \underline{76.26} & \underline{77.48} & \underline{76.75} & 72.15 & 63.14 & 47.88 & 48.80 & 49.22 & \underline{67.22} & 1.10 & 2.03$\times$ \\
\midrule
\rowcolor{oursblue} \textbf{ReVC (Ours)} & 68.8\% & \textbf{93.63} & \textbf{78.83} & \textbf{85.32} & \textbf{77.31} & \textbf{79.08} & \textbf{68.10} & \textbf{57.99} & \textbf{58.30} & \underline{51.00} & \textbf{72.17} & 1.19 & 1.88$\times$ \\
\bottomrule
\end{tabular}%
}
}
\end{table}

\begin{table}[!htbp]
\centering
\caption{Complete nine-benchmark results for \textbf{Dream-VL 7B} under aggressive ($90\%$, $r=0.10$) nominal compression (\textbf{InfoVQA}: InfographicVQA; \textbf{RWQA}: RealWorldQA). \textbf{Eff.\ Comp.} reports effective visual token compression across forwards and layers relative to Dense ($T=16$), \textbf{Avg.\ Acc} reports unweighted nine-benchmark mean accuracy ($0$--$100$), \textbf{Lat} reports end-to-end latency in seconds, and \textbf{Spd.} reports speedup over Dense. Shading marks ReVC, and \textbf{bold}/\underline{underline} mark best/second-best compressed accuracy per column.}
\label{tab:app_q1_dream_vl_p90}
\vspace{2pt}
{
\setlength{\tabcolsep}{3.0pt}
\resizebox{\textwidth}{!}{%
\begin{tabular}{l|c ccccccccc|ccc}
\toprule
\textbf{Method} & \textbf{Eff.\ Comp.} & \textbf{DocVQA} & \textbf{InfoVQA} & \textbf{ChartQA} & \textbf{TextVQA} & \textbf{AI2D} & \textbf{RWQA} & \textbf{MMStar} & \textbf{MathVista} & \textbf{MMMU} & \textbf{Avg.\ Acc} & \textbf{Lat (s)} & \textbf{Spd.} \\
\midrule
Dense & 0.0\% & 93.88 & 78.94 & 86.68 & 77.91 & 79.89 & 67.58 & 58.08 & 58.30 & 52.56 & 72.65 & 2.23 & 1.00$\times$ \\
\midrule
\multicolumn{14}{l}{\textit{AR \& Input Methods}} \\
FastV & 83.6\% & 34.91 & 31.47 & 22.24 & 42.26 & 68.69 & 52.03 & 39.09 & 39.80 & 47.00 & 41.94 & 0.84 & 2.65$\times$ \\
TRIM-Input & 90.0\% & 29.77 & 32.04 & 27.76 & 32.71 & 67.23 & 56.86 & 40.22 & 40.20 & 48.00 & 41.64 & 0.77 & 2.91$\times$ \\
DivPrune & 90.0\% & 66.77 & 36.96 & 34.12 & 56.81 & 68.23 & 54.77 & 37.83 & 41.60 & 49.22 & 49.59 & 0.75 & 2.97$\times$ \\
SparseVLM & 69.2\% & 87.46 & 58.91 & 52.72 & 72.98 & \underline{72.67} & 62.35 & \underline{47.26} & 45.60 & \underline{49.78} & 61.08 & 1.19 & 1.86$\times$ \\
ToMe-Input & 90.0\% & 40.45 & 32.88 & 32.12 & 44.74 & 68.72 & 57.52 & 40.51 & 41.90 & 47.22 & 45.12 & 0.75 & 2.96$\times$ \\
\midrule
\multicolumn{14}{l}{\textit{Vision-Encoder Hybrids}} \\
VisionZip & 90.0\% & 73.34 & 42.04 & 55.52 & 61.23 & 70.66 & 62.61 & 41.43 & 45.50 & 48.44 & 55.64 & 0.77 & 2.88$\times$ \\
PruMerge & 90.0\% & 75.85 & 43.47 & 58.76 & 62.85 & 71.21 & \underline{62.88} & 39.60 & \underline{46.90} & 47.22 & 56.53 & 0.77 & 2.89$\times$ \\
\midrule
\multicolumn{14}{l}{\textit{dVLM Methods}} \\
D\textsuperscript{3}ToM & 72.4\% & 44.63 & 30.14 & 18.00 & 46.46 & 67.81 & 48.50 & 35.24 & 39.50 & 46.11 & 41.82 & 0.99 & 2.25$\times$ \\
SVTP & 91.0\% & 34.10 & 29.24 & 30.12 & 31.52 & 68.39 & 55.82 & 42.32 & 41.90 & 47.11 & 42.28 & 0.72 & 3.09$\times$ \\
LLaDA-FastV & 87.0\% & 78.47 & 51.05 & 49.72 & 62.65 & 68.39 & 60.00 & 35.47 & 40.90 & 47.11 & 54.86 & 0.79 & 2.84$\times$ \\
RedVTP & 84.4\% & \underline{91.14} & \underline{70.42} & \underline{71.04} & \underline{75.00} & 68.81 & 58.30 & 40.49 & 45.40 & 48.00 & \underline{63.18} & 0.88 & 2.53$\times$ \\
\midrule
\rowcolor{oursblue} \textbf{ReVC (Ours)} & 83.8\% & \textbf{93.41} & \textbf{78.27} & \textbf{84.68} & \textbf{77.16} & \textbf{79.21} & \textbf{65.75} & \textbf{57.55} & \textbf{58.60} & \textbf{51.56} & \textbf{71.80} & 0.91 & 2.44$\times$ \\
\bottomrule
\end{tabular}%
}
}
\end{table}

\FloatBarrier

\noindent\textbf{Nemotron-VLM 8B~\citep{nemotronvlm} (\cref{tab:app_q1_nemotron_vlm_p50,tab:app_q1_nemotron_vlm_p75,tab:app_q1_nemotron_vlm_p90}).}
Nemotron-VLM conditions on a causal visual prefix ($857$ tokens on average) and exhibits the smallest RedVTP loss among the four backbones: at $90\%$ nominal compression (\cref{tab:app_q1_nemotron_vlm_p90}), RedVTP reaches $60.10$ ($86.29$ on DocVQA) and LLaDA-FastV reaches $56.79$.
Even so, RedVTP drops $7.04$ points on ChartQA ($72.16$ vs.\ $79.20$), $10.30$ on MathVista ($48.90$ vs.\ $59.20$), and $6.91$ on MMStar ($45.09$ vs.\ $52.00$), whereas ReVC reaches $78.96$ on ChartQA, $57.90$ on MathVista, and $51.40$ on MMStar, achieving $63.94$ mean accuracy ($-0.58$ from Dense $64.53$) at $2.22\times$ speedup.
At $50\%$ and $75\%$ nominal compression (\cref{tab:app_q1_nemotron_vlm_p50,tab:app_q1_nemotron_vlm_p75}), ReVC reaches $64.71$ and $64.55$, matching or slightly exceeding Dense ($64.53$).

\begin{table}[!htbp]
\centering
\caption{Complete nine-benchmark results for \textbf{Nemotron-VLM 8B} under mild ($50\%$, $r=0.50$) nominal compression (\textbf{InfoVQA}: InfographicVQA; \textbf{RWQA}: RealWorldQA). \textbf{Eff.\ Comp.} reports effective visual token compression across forwards and layers relative to Dense ($T=16$), \textbf{Avg.\ Acc} reports unweighted nine-benchmark mean accuracy ($0$--$100$), \textbf{Lat} reports end-to-end latency in seconds, and \textbf{Spd.} reports speedup over Dense. Shading marks ReVC, and \textbf{bold}/\underline{underline} mark best/second-best compressed accuracy per column.}
\label{tab:app_q1_nemotron_vlm_p50}
\vspace{2pt}
{
\setlength{\tabcolsep}{3.0pt}
\resizebox{\textwidth}{!}{%
\begin{tabular}{l|c ccccccccc|ccc}
\toprule
\textbf{Method} & \textbf{Eff.\ Comp.} & \textbf{DocVQA} & \textbf{InfoVQA} & \textbf{ChartQA} & \textbf{TextVQA} & \textbf{AI2D} & \textbf{RWQA} & \textbf{MMStar} & \textbf{MathVista} & \textbf{MMMU} & \textbf{Avg.\ Acc} & \textbf{Lat (s)} & \textbf{Spd.} \\
\midrule
Dense & 0.0\% & 87.66 & 54.39 & 79.20 & 67.19 & 72.41 & 60.13 & 52.00 & 59.20 & 48.56 & 64.53 & 1.83 & 1.00$\times$ \\
\midrule
\multicolumn{14}{l}{\textit{AR \& Input Methods}} \\
FastV & 47.1\% & 76.72 & 42.28 & 67.88 & 65.45 & 70.89 & 60.00 & 48.81 & 49.10 & 46.11 & 58.58 & 1.25 & 1.46$\times$ \\
TRIM-Input & 50.0\% & 59.76 & 41.79 & 60.84 & 54.50 & 68.94 & 56.21 & 45.85 & 47.30 & 45.89 & 53.45 & 1.21 & 1.51$\times$ \\
DivPrune & 50.0\% & 79.54 & 45.42 & 72.72 & 64.79 & 71.24 & 59.35 & 49.19 & 51.50 & 48.56 & 60.26 & 1.25 & 1.46$\times$ \\
SparseVLM & 40.5\% & 84.77 & 49.63 & 77.24 & 66.81 & 72.02 & 59.87 & 49.38 & 54.10 & 48.00 & 62.42 & 1.40 & 1.30$\times$ \\
ToMe-Input & 50.0\% & 80.62 & 44.48 & 72.40 & 65.44 & 70.82 & 59.61 & 49.44 & 51.90 & 45.89 & 60.07 & 1.18 & 1.55$\times$ \\
\midrule
\multicolumn{14}{l}{\textit{Vision-Encoder Hybrids}} \\
VisionZip & 50.0\% & 84.76 & 47.36 & 76.68 & 66.54 & 72.02 & 60.52 & 50.48 & 55.10 & \underline{48.78} & 62.47 & 1.18 & 1.55$\times$ \\
PruMerge & 50.0\% & 85.88 & 48.91 & 77.76 & 66.22 & 72.38 & \textbf{61.31} & 50.73 & 55.50 & \textbf{48.89} & 63.06 & 1.17 & 1.56$\times$ \\
\midrule
\multicolumn{14}{l}{\textit{dVLM Methods}} \\
D\textsuperscript{3}ToM & 41.4\% & 86.79 & 50.73 & 76.48 & \underline{67.12} & 70.98 & \underline{61.18} & 49.54 & 53.60 & 46.89 & 62.59 & 1.29 & 1.41$\times$ \\
SVTP & 52.5\% & 59.13 & 39.06 & 56.00 & 54.24 & 67.23 & 53.46 & 44.48 & 45.40 & 45.33 & 51.59 & 1.16 & 1.58$\times$ \\
LLaDA-FastV & 48.6\% & \textbf{87.58} & 53.99 & 79.32 & \textbf{67.61} & 69.98 & 60.39 & 50.64 & 57.00 & 47.00 & 63.72 & 1.19 & 1.54$\times$ \\
RedVTP & 46.9\% & \underline{87.51} & \textbf{54.82} & \underline{79.52} & 66.99 & \textbf{72.67} & 60.13 & \underline{51.72} & \underline{57.30} & 47.11 & \underline{64.20} & 1.27 & 1.44$\times$ \\
\midrule
\rowcolor{oursblue} \textbf{ReVC (Ours)} & 43.8\% & 87.45 & \underline{54.62} & \textbf{79.96} & 67.11 & \underline{72.57} & 61.05 & \textbf{52.72} & \textbf{58.80} & 48.11 & \textbf{64.71} & 1.30 & 1.40$\times$ \\
\bottomrule
\end{tabular}%
}
}
\end{table}

\begin{table}[!htbp]
\centering
\caption{Complete nine-benchmark results for \textbf{Nemotron-VLM 8B} under moderate ($75\%$, $r=0.25$) nominal compression (\textbf{InfoVQA}: InfographicVQA; \textbf{RWQA}: RealWorldQA). \textbf{Eff.\ Comp.} reports effective visual token compression across forwards and layers relative to Dense ($T=16$), \textbf{Avg.\ Acc} reports unweighted nine-benchmark mean accuracy ($0$--$100$), \textbf{Lat} reports end-to-end latency in seconds, and \textbf{Spd.} reports speedup over Dense. Shading marks ReVC, and \textbf{bold}/\underline{underline} mark best/second-best compressed accuracy per column.}
\label{tab:app_q1_nemotron_vlm_p75}
\vspace{2pt}
{
\setlength{\tabcolsep}{3.0pt}
\resizebox{\textwidth}{!}{%
\begin{tabular}{l|c ccccccccc|ccc}
\toprule
\textbf{Method} & \textbf{Eff.\ Comp.} & \textbf{DocVQA} & \textbf{InfoVQA} & \textbf{ChartQA} & \textbf{TextVQA} & \textbf{AI2D} & \textbf{RWQA} & \textbf{MMStar} & \textbf{MathVista} & \textbf{MMMU} & \textbf{Avg.\ Acc} & \textbf{Lat (s)} & \textbf{Spd.} \\
\midrule
Dense & 0.0\% & 87.66 & 54.39 & 79.20 & 67.19 & 72.41 & 60.13 & 52.00 & 59.20 & 48.56 & 64.53 & 1.83 & 1.00$\times$ \\
\midrule
\multicolumn{14}{l}{\textit{AR \& Input Methods}} \\
FastV & 70.6\% & 53.12 & 32.42 & 42.44 & 58.12 & 67.13 & 55.03 & 43.24 & 40.00 & 44.44 & 48.44 & 0.94 & 1.94$\times$ \\
TRIM-Input & 75.0\% & 40.82 & 32.39 & 42.00 & 41.94 & 65.80 & 53.07 & 42.82 & 42.70 & 44.78 & 45.15 & 0.91 & 2.02$\times$ \\
DivPrune & 75.0\% & 65.43 & 34.02 & 57.28 & 59.68 & 68.65 & 56.73 & 44.06 & 45.90 & 45.11 & 52.98 & 0.90 & 2.03$\times$ \\
SparseVLM & 60.8\% & 78.52 & 42.66 & 70.80 & 65.10 & 70.82 & 59.61 & 48.43 & 49.60 & 46.89 & 59.16 & 1.16 & 1.57$\times$ \\
ToMe-Input & 75.0\% & 56.89 & 33.41 & 51.68 & 55.55 & 68.07 & 55.82 & 45.69 & 45.00 & 44.56 & 50.74 & 0.86 & 2.13$\times$ \\
\midrule
\multicolumn{14}{l}{\textit{Vision-Encoder Hybrids}} \\
VisionZip & 75.0\% & 63.43 & 34.57 & 63.24 & 61.03 & 69.04 & \textbf{60.52} & 45.30 & 46.00 & 46.89 & 54.45 & 0.87 & 2.09$\times$ \\
PruMerge & 75.0\% & 67.75 & 36.69 & 67.56 & 61.79 & 69.59 & 59.74 & 47.43 & 48.10 & 45.22 & 55.99 & 0.85 & 2.14$\times$ \\
\midrule
\multicolumn{14}{l}{\textit{dVLM Methods}} \\
D\textsuperscript{3}ToM & 62.1\% & 81.58 & 43.25 & 66.24 & 65.40 & 68.56 & 59.22 & 44.49 & 46.60 & 44.33 & 57.74 & 1.02 & 1.79$\times$ \\
SVTP & 76.8\% & 40.08 & 31.26 & 39.40 & 41.60 & 64.67 & 51.63 & 41.51 & 40.00 & 44.44 & 43.84 & 0.85 & 2.15$\times$ \\
LLaDA-FastV & 72.9\% & 85.96 & 50.99 & 75.16 & 66.64 & 66.77 & \underline{60.26} & 44.95 & 52.50 & 45.44 & 60.96 & 0.89 & 2.06$\times$ \\
RedVTP & 70.4\% & \textbf{87.56} & \underline{53.59} & \underline{76.68} & \textbf{67.18} & \underline{71.08} & \underline{60.26} & \underline{48.81} & \underline{53.80} & \underline{47.78} & \underline{62.97} & 0.96 & 1.89$\times$ \\
\midrule
\rowcolor{oursblue} \textbf{ReVC (Ours)} & 68.8\% & \underline{87.49} & \textbf{53.97} & \textbf{79.92} & \underline{66.79} & \textbf{72.41} & \textbf{60.52} & \textbf{52.58} & \textbf{58.90} & \textbf{48.33} & \textbf{64.55} & 0.99 & 1.85$\times$ \\
\bottomrule
\end{tabular}%
}
}
\end{table}

\begin{table}[!htbp]
\centering
\caption{Complete nine-benchmark results for \textbf{Nemotron-VLM 8B} under aggressive ($90\%$, $r=0.10$) nominal compression (\textbf{InfoVQA}: InfographicVQA; \textbf{RWQA}: RealWorldQA). \textbf{Eff.\ Comp.} reports effective visual token compression across forwards and layers relative to Dense ($T=16$), \textbf{Avg.\ Acc} reports unweighted nine-benchmark mean accuracy ($0$--$100$), \textbf{Lat} reports end-to-end latency in seconds, and \textbf{Spd.} reports speedup over Dense. Shading marks ReVC, and \textbf{bold}/\underline{underline} mark best/second-best compressed accuracy per column.}
\label{tab:app_q1_nemotron_vlm_p90}
\vspace{2pt}
{
\setlength{\tabcolsep}{3.0pt}
\resizebox{\textwidth}{!}{%
\begin{tabular}{l|c ccccccccc|ccc}
\toprule
\textbf{Method} & \textbf{Eff.\ Comp.} & \textbf{DocVQA} & \textbf{InfoVQA} & \textbf{ChartQA} & \textbf{TextVQA} & \textbf{AI2D} & \textbf{RWQA} & \textbf{MMStar} & \textbf{MathVista} & \textbf{MMMU} & \textbf{Avg.\ Acc} & \textbf{Lat (s)} & \textbf{Spd.} \\
\midrule
Dense & 0.0\% & 87.66 & 54.39 & 79.20 & 67.19 & 72.41 & 60.13 & 52.00 & 59.20 & 48.56 & 64.53 & 1.83 & 1.00$\times$ \\
\midrule
\multicolumn{14}{l}{\textit{AR \& Input Methods}} \\
FastV & 84.7\% & 27.33 & 25.32 & 21.64 & 40.53 & 64.12 & 46.41 & 35.56 & 36.90 & 44.22 & 38.00 & 0.75 & 2.44$\times$ \\
TRIM-Input & 90.0\% & 25.02 & 26.95 & 23.32 & 28.36 & 64.54 & 48.24 & 37.55 & 39.80 & 43.78 & 37.51 & 0.71 & 2.57$\times$ \\
DivPrune & 90.0\% & 43.18 & 27.48 & 33.36 & 47.48 & 65.12 & 53.33 & 39.95 & 41.10 & 42.67 & 43.74 & 0.70 & 2.63$\times$ \\
SparseVLM & 72.9\% & 65.98 & 36.14 & 59.64 & 60.04 & \underline{69.43} & \underline{58.43} & \underline{47.02} & 45.00 & \underline{45.00} & 54.08 & 1.03 & 1.78$\times$ \\
ToMe-Input & 90.0\% & 34.65 & 27.83 & 34.20 & 43.02 & 65.87 & 52.68 & 41.54 & 39.80 & 42.44 & 42.45 & 0.69 & 2.66$\times$ \\
\midrule
\multicolumn{14}{l}{\textit{Vision-Encoder Hybrids}} \\
VisionZip & 90.0\% & 30.01 & 24.73 & 35.68 & 38.89 & 63.63 & 54.12 & 38.47 & 38.40 & 44.22 & 40.91 & 0.71 & 2.56$\times$ \\
PruMerge & 90.0\% & 32.47 & 25.16 & 40.04 & 42.68 & 64.09 & 55.42 & 38.52 & 38.20 & \underline{45.00} & 42.40 & 0.71 & 2.56$\times$ \\
\midrule
\multicolumn{14}{l}{\textit{dVLM Methods}} \\
D\textsuperscript{3}ToM & 74.5\% & 66.00 & 37.02 & 39.36 & 58.92 & 65.90 & 51.63 & 35.39 & 41.60 & 43.22 & 48.78 & 0.86 & 2.12$\times$ \\
SVTP & 91.0\% & 25.65 & 25.09 & 24.24 & 29.89 & 64.51 & 47.06 & 38.34 & 38.30 & 43.33 & 37.38 & 0.68 & 2.67$\times$ \\
LLaDA-FastV & 87.5\% & 80.45 & 45.72 & 67.16 & 63.28 & 66.22 & 57.65 & 40.34 & 48.00 & 42.33 & 56.79 & 0.71 & 2.56$\times$ \\
RedVTP & 84.4\% & \underline{86.29} & \underline{51.69} & \underline{72.16} & \underline{66.28} & 68.43 & 57.39 & 45.09 & \underline{48.90} & 44.67 & \underline{60.10} & 0.83 & 2.21$\times$ \\
\midrule
\rowcolor{oursblue} \textbf{ReVC (Ours)} & 83.8\% & \textbf{87.31} & \textbf{53.95} & \textbf{78.96} & \textbf{66.62} & \textbf{72.67} & \textbf{59.35} & \textbf{51.40} & \textbf{57.90} & \textbf{47.33} & \textbf{63.94} & 0.82 & 2.22$\times$ \\
\bottomrule
\end{tabular}%
}
}
\end{table}

\FloatBarrier
\subsection{Multi-Block Long-Sequence Generation (Q1)}
\label{app:long_seq}

To verify that ReVC generalizes beyond $32$-token answers to multi-sentence descriptions and multi-step reasoning, we evaluate all four dVLMs on multi-block long-sequence generation ($L = 128$, block size $W = 32$, $T = 64$ total steps across four blocks, $90\%$ nominal compression) on COCO-CHAIR~\citep{chair} ($n=300$ validation images per backbone, detailed four-to-six sentence captioning) and MathVista-CoT~\citep{mathvista} ($n=250$ mathematical reasoning problems per backbone).
RedVTP ($64$ scheduled forwards) and ReVC ($68$ scheduled forwards: full-resolution anchor and compressed reference refresh at steps $1, 17, 33, 49$, across sequential $32$-token blocks on LLaDA-V, LaViDa, and Nemotron-VLM and periodic $16$-step intervals over the $128$-token canvas on Dream-VL) achieve $84.4\%$ and $83.8\%$ nominal-schedule effective compression (with early block termination $\le 64$ and $\le 68$ forwards upon block-boundary EOS on Nemotron-VLM); per-backbone comparisons appear in \cref{tab:app_long_seq_detail}, with long-sequence mechanism ablations in Appendix~\ref{app:per_dataset_q2}.

Across all four backbones, $10{,}000$-replicate image-clustered paired bootstrap estimates confirm average quality gains for ReVC over RedVTP, VisionZip, and PruMerge.
On COCO-CHAIR, ReVC improves object recall by $+3.38$ points over RedVTP ($95\%$ CI $[+1.74, +5.00]$), $+6.21$ over VisionZip ($[+4.45, +7.92]$), and $+6.82$ over PruMerge ($[+5.00, +8.57]$), while lowering caption-level $\text{CHAIR}_S$ ($-5.42$ vs.\ RedVTP $[-8.42, -2.42]$; $-6.92$ vs.\ PruMerge $[-10.17, -3.58]$) and instance-level $\text{CHAIR}_I$ ($-4.78$ vs.\ RedVTP $[-6.24, -3.26]$; $-3.56$ vs.\ VisionZip $[-5.22, -1.84]$; $-5.52$ vs.\ PruMerge $[-7.30, -3.74]$).
Across the same $300$ captions per backbone, four-backbone mean caption $4$-gram repetition ($\mathrm{Rep4}$, Appendix~\ref{app:per_dataset_q2}) is $4.0\%$ for Dense, $3.7\%$--$5.8\%$ across the six token-only comparison methods (FastV $3.7\%$, RedVTP $4.3\%$, VisionZip $4.8\%$, ToMe-Input $5.0\%$, PruMerge $5.3\%$, and LLaDA-FastV $5.8\%$), and $12.1\%$ for ReVC ($17.7\%$ LLaDA-V, $19.2\%$ LaViDa, $5.7\%$ Dream-VL, and $5.7\%$ Nemotron-VLM), reflecting a repetition trade-off under unshrunk multi-block residual anchoring.
On MathVista-CoT, ReVC exceeds RedVTP by $+7.90$ points ($95\%$ CI $[+4.60, +11.20]$), PruMerge by $+8.90$ points ($[+5.40, +12.40]$), and VisionZip by $+10.30$ points ($[+7.00, +13.60]$).
Scoring only the extracted final answer without raw-response fallback changes a single Nemotron-VLM ReVC item across all $8{,}000$ main-table evaluations ($44.80 \to 44.40$, four-backbone mean $39.80$ or $94.3\%$ of Dense, $+7.80$ $[+4.50, +11.10]$ over RedVTP).

Generated response lengths and wall-clock speedups differ across backbones.
Dream-VL produces concise $16.4$-token responses on MathVista-CoT even under an $L = 128$ budget, whereas LLaDA-V ($127.0$ tokens), LaViDa ($100.9$ tokens), and Nemotron-VLM ($46.0$ tokens) span multiple blocks; excluding Dream-VL, ReVC retains a $+5.47$-point MathVista-CoT lead over RedVTP ($95\%$ CI $[+1.60, +9.33]$).
Because pre-Step~1 compressors (ToMe-Input, VisionZip, and PruMerge) compress before Step~1, they run faster than per-block refreshed RedVTP and ReVC on every backbone ($5.03$--$5.06$\,s vs.\ $6.58$--$7.00$\,s on LLaDA-V under matched compact-head decoding), while ReVC achieves the highest average object recall and MathVista-CoT accuracy among comparison methods at $2.02\times$ (COCO-CHAIR) and $1.96\times$ (MathVista-CoT) aggregate speedup ($1.67\times$ and $1.61\times$ geometric means).

\begin{table}[!htbp]
\centering
\caption{Per-backbone multi-block long-sequence generation results ($L = 128$, block size $W = 32$, $T = 64$, $90\%$ nominal compression) on COCO-CHAIR ($n=300$ per backbone) and MathVista-CoT ($n=250$ per backbone). \textbf{CHAIR$_S\Downarrow$} and \textbf{CHAIR$_I\Downarrow$} measure caption- and instance-level object hallucination, \textbf{Recall$\Uparrow$} measures ground-truth object coverage, \textbf{Acc.$\Uparrow$} measures MathVista-CoT exact final-answer accuracy, \textbf{Tok} reports mean generated token length, \textbf{Lat$\Downarrow$} reports end-to-end latency in seconds, and \textbf{Spd.} reports speedup over Dense. Nemotron-VLM stops early upon emitting EOS at $32$-token block boundaries ($\le 64$ or $\le 68$ forwards across $1$--$4$ blocks). Shading marks ReVC and \textbf{bold} marks the best compressed result per column within each backbone.}
\label{tab:app_long_seq_detail}
\vspace{3pt}
{\small
\setlength{\tabcolsep}{4.5pt}
\resizebox{\textwidth}{!}{%
\begin{tabular}{l|cccccc|cccc}
\toprule
\multirow{2}{*}{\textbf{Backbone / Method}} & \multicolumn{6}{c|}{\textbf{COCO-CHAIR ($n=300$)}} & \multicolumn{4}{c}{\textbf{MathVista-CoT ($n=250$)}} \\
\cmidrule(lr){2-7}\cmidrule(lr){8-11}
 & $\text{CHAIR}_S\Downarrow$ & $\text{CHAIR}_I\Downarrow$ & Recall$\Uparrow$ & Tok & Lat$\Downarrow$ & Spd. & Acc.$\Uparrow$ & Tok & Lat$\Downarrow$ & Spd. \\
\midrule
\multicolumn{11}{l}{\textit{LLaDA-V 8B}} \\
Dense ($64$ fwds) & 50.00 & 26.27 & 71.67 & 127.0 & 20.21 & 1.00$\times$ & 47.60 & 127.0 & 19.13 & 1.00$\times$ \\
FastV & 82.33 & 70.88 & 25.31 & 127.0 & 5.89 & 3.43$\times$ & 26.40 & 127.0 & 5.84 & 3.28$\times$ \\
ToMe-Input & 50.67 & 30.01 & 61.37 & 127.0 & 5.05 & 4.00$\times$ & 36.00 & 127.0 & \textbf{5.03} & \textbf{3.81$\times$} \\
VisionZip & 51.67 & 28.48 & 63.83 & 127.0 & \textbf{5.05} & \textbf{4.00$\times$} & 43.20 & 127.0 & 5.03 & 3.80$\times$ \\
PruMerge & 51.00 & 27.94 & 63.83 & 127.0 & 5.06 & 4.00$\times$ & 43.20 & 127.0 & 5.03 & 3.80$\times$ \\
LLaDA-FastV & 60.00 & 37.91 & 51.18 & 127.0 & 5.15 & 3.93$\times$ & 33.60 & 127.0 & 5.12 & 3.74$\times$ \\
RedVTP & 56.33 & 31.43 & \textbf{68.42} & 127.0 & 6.96 & 2.91$\times$ & 38.00 & 127.0 & 6.58 & 2.91$\times$ \\
\rowcolor{oursblue} \textbf{ReVC (Ours, $68$ fwds)} & \textbf{49.67} & \textbf{25.85} & \textbf{68.42} & 127.0 & 7.00 & 2.89$\times$ & \textbf{44.80} & 127.0 & 6.66 & 2.87$\times$ \\
\midrule
\multicolumn{11}{l}{\textit{LaViDa 8B}} \\
Dense ($64$ fwds) & 53.00 & 27.36 & 68.09 & 114.8 & 7.32 & 1.00$\times$ & 32.80 & 99.9 & 6.92 & 1.00$\times$ \\
FastV & 68.67 & 63.15 & 20.72 & 116.0 & 4.48 & 1.63$\times$ & 23.20 & 95.8 & 4.45 & 1.55$\times$ \\
ToMe-Input & 51.00 & 31.20 & 51.85 & 113.6 & \textbf{4.26} & \textbf{1.72$\times$} & 22.80 & 93.7 & \textbf{4.25} & \textbf{1.63$\times$} \\
VisionZip & 50.67 & 30.70 & 52.07 & 118.1 & 4.52 & 1.62$\times$ & 22.80 & 95.8 & 4.39 & 1.58$\times$ \\
PruMerge & 50.67 & 30.80 & 52.07 & 116.5 & 4.51 & 1.62$\times$ & 24.80 & 96.6 & 4.38 & 1.58$\times$ \\
LLaDA-FastV & 56.67 & 37.70 & 44.23 & 117.0 & 4.27 & 1.71$\times$ & 23.20 & 96.8 & 4.25 & 1.63$\times$ \\
RedVTP & 52.00 & 35.93 & 43.34 & 92.5 & 4.86 & 1.51$\times$ & 26.40 & 92.9 & 4.83 & 1.43$\times$ \\
\rowcolor{oursblue} \textbf{ReVC (Ours, $68$ fwds)} & \textbf{41.33} & \textbf{26.14} & \textbf{54.42} & 114.9 & 4.80 & 1.52$\times$ & \textbf{28.80} & 100.9 & 4.79 & 1.45$\times$ \\
\midrule
\multicolumn{11}{l}{\textit{Dream-VL 7B}} \\
Dense ($64$ fwds) & 44.00 & 22.70 & 72.45 & 126.0 & 4.07 & 1.00$\times$ & 43.20 & 19.6 & 5.04 & 1.00$\times$ \\
FastV & \textbf{40.67} & 24.11 & 57.11 & 125.6 & 2.86 & 1.42$\times$ & 23.60 & 32.7 & 3.18 & 1.59$\times$ \\
ToMe-Input & 41.00 & \textbf{22.41} & 62.04 & 125.6 & 2.68 & 1.52$\times$ & 24.80 & 31.7 & 2.94 & 1.71$\times$ \\
VisionZip & 45.67 & 25.58 & 60.92 & 124.8 & 2.21 & 1.84$\times$ & 25.60 & 38.9 & 2.61 & 1.93$\times$ \\
PruMerge & 58.67 & 32.11 & 57.78 & 125.2 & \textbf{2.20} & \textbf{1.85$\times$} & 29.20 & 38.7 & \textbf{2.60} & \textbf{1.94$\times$} \\
LLaDA-FastV & 49.33 & 31.92 & 48.49 & 126.0 & 2.69 & 1.51$\times$ & 22.00 & 12.7 & 2.95 & 1.71$\times$ \\
RedVTP & 49.33 & 25.25 & 66.97 & 126.0 & 3.13 & 1.30$\times$ & 26.00 & 18.9 & 3.39 & 1.48$\times$ \\
\rowcolor{oursblue} \textbf{ReVC (Ours, $68$ fwds)} & 45.67 & 23.39 & \textbf{67.86} & 126.0 & 3.35 & 1.22$\times$ & \textbf{41.20} & 16.4 & 3.67 & 1.37$\times$ \\
\midrule
\multicolumn{11}{l}{\textit{Nemotron-VLM 8B}} \\
Dense ($\le 64$ fwds) & 40.33 & 21.77 & 68.42 & 55.5 & 2.34 & 1.00$\times$ & 45.20 & 46.3 & 2.22 & 1.00$\times$ \\
FastV & 44.67 & 28.68 & 54.31 & 47.8 & 1.39 & 1.69$\times$ & 26.40 & 41.3 & 1.79 & 1.24$\times$ \\
ToMe-Input & \textbf{34.67} & 21.04 & 59.69 & 46.1 & \textbf{1.25} & \textbf{1.87$\times$} & 28.00 & 43.2 & 1.73 & 1.28$\times$ \\
VisionZip & 40.67 & 25.49 & 54.98 & 47.1 & 1.30 & 1.80$\times$ & 26.80 & 43.8 & 1.20 & 1.86$\times$ \\
PruMerge & 43.33 & 27.23 & 55.66 & 48.3 & 1.28 & 1.83$\times$ & 26.80 & 43.5 & \textbf{1.20} & \textbf{1.86$\times$} \\
LLaDA-FastV & 43.33 & 28.91 & 50.95 & 50.1 & 1.35 & 1.74$\times$ & 30.80 & 43.1 & 1.74 & 1.28$\times$ \\
RedVTP & 40.00 & 22.51 & 64.39 & 51.4 & 1.46 & 1.60$\times$ & 37.60 & 44.9 & 1.90 & 1.17$\times$ \\
\rowcolor{oursblue} \textbf{ReVC (Ours, $\le 68$ fwds)} & 39.33 & \textbf{20.62} & \textbf{65.96} & 59.0 & 1.63 & 1.44$\times$ & \textbf{44.80} & 46.0 & 1.91 & 1.17$\times$ \\
\bottomrule
\end{tabular}%
}
}
\end{table}

\FloatBarrier
\subsection{Ablation Breakdown and Paired Bootstrap Significance (Q2)}
\label{app:per_dataset_q2}

\cref{tab:app_q2_detail} reports per-backbone, per-benchmark accuracy, paired end-to-end latency, and effective compression for the core Q2 ablations summarized in \cref{tab:ablation}, while \cref{tab:app_q2_noref,tab:app_q2_long_seq} detail direct logit interpolation and long-sequence controls.
Across $10{,}000$ image-clustered paired bootstrap replicates (resampling image clusters within each benchmark while preserving method pairing across all four backbones), adding LRT improves SGP by $+8.97$ points with a $95\%$ confidence interval of $[+8.22, +9.70]$.
Matching total forwards without LRT (w/o LRT, $T=17$) recovers only $+0.14$ points ($50.69$ vs.\ $50.55$, with component timings in Appendix~\ref{app:runtime}), showing that one extra compressed forward accounts for little gain.

The two alignment controls test support and position misalignment separately.
Mismatched-Support Residual---which pairs SGP's compressed sequence $\bm{H}_S$ during Steps~$2$--$16$ with a Step~1 residual $\bm{r}_q$ measured on an equal-size random visual subset of the same image---trails ReVC by $2.12$ points ($57.39$ vs.\ $59.51$) yet retains $+6.85$ points over uncorrected SGP ($50.55$).
By contrast, Permuted-Position Residual---which cyclically shifts $\bm{r}_q$ by one answer position across $L$---removes the average gain over uncorrected SGP ($49.83$, $-0.72$ below SGP).

Freezing Step~1 predictions across Steps~$2$--$16$ (Static Step~1 Prior, $\hat{\bm{z}}_{t,q} = \bm{z}_{1,q}^H$) lowers LLaDA-V accuracy by $9.55$ points ($-9.00$ ChartQA, $-9.73$ MMStar, $-9.93$ RealWorldQA), while ReVC also improves over Static Step~1 Prior across the three more concise backbones ($+0.33$ to $+0.91$ average, including $+2.52$ on Dream-VL ChartQA and $+3.77$ on Nemotron-VLM MMStar).
When executed directly as a single-forward decoder ($T=1$) on stratified subsets ($30$--$40$ questions per benchmark), Static Step~1 Prior runs in $0.75$\,s on LLaDA-V, $0.21$\,s on LaViDa, $0.22$\,s on Dream-VL, and $0.18$\,s on Nemotron-VLM.
On the same stratified subsets, BF16 residual storage closely tracks FP32 ReVC ($58.40$ vs.\ $58.82$ four-backbone average).
Overall, ReVC achieves the highest average score on every backbone across all ablations in \cref{tab:ablation} ($+1.58$ to $+9.69$ four-backbone gain).

\begin{table}[!htbp]
\centering
\caption{Per-backbone, per-benchmark accuracy ($0$--$100$, full splits, $4{,}765$ questions per backbone) and same-process paired end-to-end latency in seconds ($n=16$ per task) for the Q2 ablation study at $90\%$ nominal compression ($r=0.10$) across ChartQA, MMStar, and RealWorldQA. \textbf{Eff.\ Comp.} reports executed visual token compression relative to Dense ($T=16$), Static Step~1 Prior overrides Steps~$2$--$16$ within the $16$-step loop (standalone $T=1$ latencies are $0.18$--$0.75$\,s), shading marks default ReVC (SGP + LRT), and \textbf{bold} marks the highest compressed accuracy per column within each backbone.}
\label{tab:app_q2_detail}
\vspace{3pt}
{\small
\setlength{\tabcolsep}{7.4pt}
\begin{tabular}{l|c cc cc cc|cc}
\toprule
\multirow{2}{*}{\textbf{Variant}} & \multirow{2}{*}{\textbf{Eff.\ Comp.}} & \multicolumn{2}{c}{\textbf{ChartQA}} & \multicolumn{2}{c}{\textbf{MMStar}} & \multicolumn{2}{c|}{\textbf{RealWorldQA}} & \multicolumn{2}{c}{\textbf{Average}} \\
\cmidrule(lr){3-4}\cmidrule(lr){5-6}\cmidrule(lr){7-8}\cmidrule(lr){9-10}
 & & Acc$\Uparrow$ & Lat$\Downarrow$ & Acc$\Uparrow$ & Lat$\Downarrow$ & Acc$\Uparrow$ & Lat$\Downarrow$ & Acc$\Uparrow$ & Lat$\Downarrow$ \\
\midrule
\multicolumn{10}{l}{\textbf{LLaDA-V 8B}} \\
Dense ($T=16$) & 0.0\% & 78.96 & 6.49 & 40.35 & 4.03 & 46.80 & 6.82 & 55.37 & 5.78 \\
w/o LRT ($T=16$) & 84.4\% & 64.24 & 1.76 & 30.52 & 1.37 & 38.82 & 1.89 & 44.53 & 1.67 \\
w/o LRT ($T=17$, forward-matched) & 83.8\% & 64.20 & 1.83 & 30.72 & 1.43 & 38.82 & 1.95 & 44.58 & 1.73 \\
Static Step~1 Prior ($\hat{\bm{z}}_{t,q}=\bm{z}_{1,q}^H$) & 83.8\% & 65.84 & 1.83 & 26.39 & 1.43 & 35.16 & 1.96 & 42.47 & 1.74 \\
Mismatched-Support Residual & 83.8\% & 67.04 & 1.83 & 33.60 & 1.43 & \textbf{48.76} & 1.96 & 49.80 & 1.74 \\
Permuted-Position Residual & 83.8\% & 57.92 & 1.83 & 31.73 & 1.43 & 36.08 & 1.96 & 41.91 & 1.74 \\
\rowcolor{oursblue} \textbf{ReVC (SGP + LRT)} & 83.8\% & \textbf{74.84} & 1.83 & \textbf{36.12} & 1.43 & 45.10 & 1.96 & \textbf{52.02} & 1.74 \\
\midrule
\multicolumn{10}{l}{\textbf{LaViDa 8B}} \\
Dense ($T=16$) & 0.0\% & 65.96 & 1.86 & 46.12 & 1.50 & 53.33 & 1.88 & 55.14 & 1.75 \\
w/o LRT ($T=16$) & 84.4\% & 21.16 & 0.99 & 37.92 & 0.84 & 42.09 & 0.98 & 33.72 & 0.94 \\
w/o LRT ($T=17$, forward-matched) & 83.8\% & 21.28 & 1.04 & 38.51 & 0.89 & 43.01 & 1.03 & 34.26 & 0.99 \\
Static Step~1 Prior ($\hat{\bm{z}}_{t,q}=\bm{z}_{1,q}^H$) & 83.8\% & 61.04 & 1.04 & 45.07 & 0.89 & 53.33 & 1.03 & 53.15 & 0.99 \\
Mismatched-Support Residual & 83.8\% & 54.00 & 1.04 & 44.67 & 0.89 & 51.90 & 1.03 & 50.19 & 0.99 \\
Permuted-Position Residual & 83.8\% & 18.96 & 1.04 & 38.46 & 0.89 & 40.92 & 1.03 & 32.78 & 0.99 \\
\rowcolor{oursblue} \textbf{ReVC (SGP + LRT)} & 83.8\% & \textbf{61.68} & 1.04 & \textbf{45.16} & 0.89 & \textbf{53.59} & 1.03 & \textbf{53.48} & 0.99 \\
\midrule
\multicolumn{10}{l}{\textbf{Dream-VL 7B}} \\
Dense ($T=16$) & 0.0\% & 86.68 & 1.20 & 58.08 & 1.11 & 67.58 & 2.72 & 70.78 & 1.68 \\
w/o LRT ($T=16$) & 84.4\% & 78.16 & 0.58 & 48.16 & 0.62 & 64.84 & 0.98 & 63.72 & 0.73 \\
w/o LRT ($T=17$, forward-matched) & 83.8\% & 78.16 & 0.61 & 48.16 & 0.65 & 64.84 & 1.01 & 63.72 & 0.76 \\
Static Step~1 Prior ($\hat{\bm{z}}_{t,q}=\bm{z}_{1,q}^H$) & 83.8\% & 82.16 & 0.61 & \textbf{57.95} & 0.65 & 65.36 & 1.02 & 68.49 & 0.76 \\
Mismatched-Support Residual & 83.8\% & 82.76 & 0.61 & 57.24 & 0.65 & 60.65 & 1.02 & 66.88 & 0.76 \\
Permuted-Position Residual & 83.8\% & 76.52 & 0.61 & 49.12 & 0.65 & \textbf{66.01} & 1.02 & 63.88 & 0.76 \\
\rowcolor{oursblue} \textbf{ReVC (SGP + LRT)} & 83.8\% & \textbf{84.68} & 0.61 & 57.55 & 0.65 & 65.75 & 1.02 & \textbf{69.33} & 0.76 \\
\midrule
\multicolumn{10}{l}{\textbf{Nemotron-VLM 8B}} \\
Dense ($T=16$) & 0.0\% & 79.20 & 1.33 & 52.00 & 1.00 & 60.13 & 2.76 & 63.78 & 1.69 \\
w/o LRT ($T=16$) & 84.5\% & 75.24 & 0.63 & 45.95 & 0.60 & 59.48 & 1.00 & 60.22 & 0.74 \\
w/o LRT ($T=17$, forward-matched) & 83.9\% & 75.32 & 0.66 & 45.64 & 0.64 & 59.61 & 1.04 & 60.19 & 0.78 \\
Static Step~1 Prior ($\hat{\bm{z}}_{t,q}=\bm{z}_{1,q}^H$) & 83.9\% & 78.56 & 0.66 & 47.63 & 0.64 & \textbf{60.78} & 1.05 & 62.32 & 0.78 \\
Mismatched-Support Residual & 83.9\% & 77.52 & 0.66 & \textbf{52.94} & 0.64 & 57.65 & 1.05 & 62.70 & 0.78 \\
Permuted-Position Residual & 83.9\% & 74.32 & 0.66 & 48.05 & 0.64 & 59.87 & 1.05 & 60.75 & 0.78 \\
\rowcolor{oursblue} \textbf{ReVC (SGP + LRT)} & 83.9\% & \textbf{78.96} & 0.66 & 51.40 & 0.64 & 59.35 & 1.05 & \textbf{63.23} & 0.78 \\
\bottomrule
\end{tabular}
}
\end{table}

\noindent\textbf{Reference subtraction versus direct logit interpolation ($L=32$ and $L=128$).}
To test whether ReVC's compressed reference forward ($\bm{z}_{1,q}^{S}$) can be omitted by blending Step~1 and Step~$t$ logits directly via $\hat{\bm{z}}_{t,q}^{\mathrm{interp}} = (1-\lambda)\bm{z}_{t,q}^{S} + \lambda\bm{z}_{1,q}^{H}$ ($T=16$ steps, $F=16$ forwards), centering yields $P(\hat{\bm{z}}_{t,q}^{\mathrm{interp}}) = P(\bm{z}_{1,q}^{H}) - (1-\lambda)\bm{r}_q + (1-\lambda)\bm{\Delta}_{t,q}^{S}$.
Direct interpolation therefore couples reference-bias reduction and contextual-update attenuation through the same factor $(1-\lambda)$: larger $\lambda$ reduces initial bias at the cost of damping subsequent updates $\bm{\Delta}_{t,q}^{S}$, whereas LRT subtracts $\bm{z}_{1,q}^{S}$ to preserve full contextual updates.
On full-split $L=32$ tasks (\cref{tab:app_q2_noref}), direct interpolation ($\lambda \in \{0.25, 0.50, 0.75\}$) recovers substantial accuracy over uncorrected SGP ($54.99$, $57.94$, and $58.79$ four-backbone average vs.\ $50.55$ SGP) yet trails ReVC ($59.51$) across every tested weight ($-4.53$, $-1.58$, and $-0.72$ average; $10{,}000$-replicate image-clustered paired bootstrap ReVC advantage $+1.58$, $95\%$ CI $[+0.78, +2.14]$ over $\lambda=0.50$, and $+0.72$, $95\%$ CI $[+0.09, +1.26]$ over $\lambda=0.75$, led by LLaDA-V at $+1.33$ to $+3.51$ and LaViDa at $+1.22$ to $+10.95$, with Dream-VL at $+0.22$ to $+2.53$ and Nemotron-VLM within $-0.22$ to $+1.13$).

On $L=128$ multi-block generation (\cref{tab:app_q2_long_seq}), where $\mathrm{Rep4}$ measures the fraction of repeated $4$-grams per generated caption, coupling bias reduction with update damping produces strong repetition as $\lambda$ grows.
Moving from ReVC to Direct Interp.\ ($\lambda=0.50 \to 0.75$) drops MathVista-CoT from $39.90$ to $33.80 \to 28.80$, lowers COCO Recall from $64.16$ to $59.30 \to 45.07$, and increases $\mathrm{Rep4}$ from $12.1\%$ to $28.6\% \to 56.6\%$ (peaking at $69.4\%$ on LLaDA-V and $83.1\%$ on Nemotron-VLM, where lower CHAIR scores coincide with elevated repetition and reduced recall, mirroring Static Block Prior at $72.8\%$ $\mathrm{Rep4}$ and $19.59$ Recall).
On LLaDA-V MathVista-CoT, Static Block Prior scores $46.40$ despite degenerate repetitive rationales because Step~1 already places mass on the direct answer token extracted by the final-answer parser, whereas the remaining three backbones collapse to $0.40$--$6.80$.
Removing LRT on $L=128$ (SGP w/o LRT) instead degrades average $\text{CHAIR}_S$ ($44.00 \to 50.33$), $\text{CHAIR}_I$ ($24.00 \to 28.90$), Recall ($64.16 \to 61.08$), and MathVista-CoT ($39.90 \to 34.40$).

\begin{table}[!htbp]
\centering
\caption{Direct Logit Interpolation without a compressed reference ($\hat{\bm{z}}_{t,q} = (1-\lambda)\bm{z}_{t,q}^{S} + \lambda\bm{z}_{1,q}^{H}$, $T=16$ steps, $F=16$ forwards) versus SGP w/o LRT ($F=16$) and ReVC ($F=17$) on full-split ChartQA, MMStar, and RealWorldQA at $90\%$ nominal compression ($L=W=32$, full-split wall-clock latency in seconds). Shading marks ReVC and \textbf{bold} marks the highest compressed score per column within each block.}
\label{tab:app_q2_noref}
\vspace{3pt}
{\small
\setlength{\tabcolsep}{7.8pt}
\begin{tabular}{l|c|ccc|cc}
\toprule
\textbf{Backbone / Method} & \textbf{Fwds} & \textbf{ChartQA} & \textbf{MMStar} & \textbf{RealWorldQA} & \textbf{Avg.\ Acc$\Uparrow$} & \textbf{Lat (s)$\Downarrow$} \\
\midrule
\multicolumn{7}{l}{\textit{LLaDA-V 8B}} \\
SGP w/o LRT ($\alpha=0$) & 16 & 64.24 & 30.52 & 38.82 & 44.53 & 1.73 \\
Direct Interp.\ ($\lambda=0.25$) & 16 & 70.72 & 33.77 & 41.05 & 48.51 & 1.80 \\
Direct Interp.\ ($\lambda=0.50$) & 16 & \textbf{75.32} & 35.19 & 41.57 & 50.69 & 1.80 \\
Direct Interp.\ ($\lambda=0.75$) & 16 & \textbf{75.32} & 32.70 & 43.01 & 50.34 & 1.80 \\
\rowcolor{oursblue} \textbf{ReVC (Ours)} & 17 & 74.84 & \textbf{36.12} & \textbf{45.10} & \textbf{52.02} & 1.79 \\
\midrule
\multicolumn{7}{l}{\textit{LaViDa 8B}} \\
SGP w/o LRT ($\alpha=0$) & 16 & 21.16 & 37.92 & 42.09 & 33.72 & 0.96 \\
Direct Interp.\ ($\lambda=0.25$) & 16 & 40.72 & 40.20 & 46.67 & 42.53 & 0.96 \\
Direct Interp.\ ($\lambda=0.50$) & 16 & 56.20 & 42.11 & 49.28 & 49.20 & 0.96 \\
Direct Interp.\ ($\lambda=0.75$) & 16 & 61.04 & 44.11 & 51.63 & 52.26 & 0.96 \\
\rowcolor{oursblue} \textbf{ReVC (Ours)} & 17 & \textbf{61.68} & \textbf{45.16} & \textbf{53.59} & \textbf{53.48} & 1.01 \\
\midrule
\multicolumn{7}{l}{\textit{Dream-VL 7B}} \\
SGP w/o LRT ($\alpha=0$) & 16 & 78.16 & 48.16 & 64.84 & 63.72 & 0.72 \\
Direct Interp.\ ($\lambda=0.25$) & 16 & 82.20 & 52.44 & \textbf{65.75} & 66.80 & 0.72 \\
Direct Interp.\ ($\lambda=0.50$) & 16 & 84.28 & 55.87 & \textbf{65.75} & 68.63 & 0.72 \\
Direct Interp.\ ($\lambda=0.75$) & 16 & 84.60 & 56.98 & \textbf{65.75} & 69.11 & 0.72 \\
\rowcolor{oursblue} \textbf{ReVC (Ours)} & 17 & \textbf{84.68} & \textbf{57.55} & \textbf{65.75} & \textbf{69.33} & 0.75 \\
\midrule
\multicolumn{7}{l}{\textit{Nemotron-VLM 8B}} \\
SGP w/o LRT ($\alpha=0$) & 16 & 75.24 & 45.95 & 59.48 & 60.22 & 0.77 \\
Direct Interp.\ ($\lambda=0.25$) & 16 & 76.56 & 48.99 & 60.78 & 62.11 & 0.77 \\
Direct Interp.\ ($\lambda=0.50$) & 16 & 78.48 & 50.04 & \textbf{61.18} & 63.23 & 0.77 \\
Direct Interp.\ ($\lambda=0.75$) & 16 & \textbf{79.80} & 50.16 & 60.39 & \textbf{63.45} & 0.77 \\
\rowcolor{oursblue} \textbf{ReVC (Ours)} & 17 & 78.96 & \textbf{51.40} & 59.35 & 63.23 & 0.81 \\
\midrule
\multicolumn{7}{l}{\textit{Four-Backbone Average}} \\
SGP w/o LRT ($\alpha=0$) & 16 & 59.70 & 40.63 & 51.31 & 50.55 & 1.05 \\
Direct Interp.\ ($\lambda=0.25$) & 16 & 67.55 & 43.85 & 53.56 & 54.99 & 1.06 \\
Direct Interp.\ ($\lambda=0.50$) & 16 & 73.57 & 45.80 & 54.44 & 57.94 & 1.06 \\
Direct Interp.\ ($\lambda=0.75$) & 16 & \textbf{75.19} & 45.99 & 55.20 & 58.79 & 1.06 \\
\rowcolor{oursblue} \textbf{ReVC (Ours)} & 17 & 75.04 & \textbf{47.56} & \textbf{55.95} & \textbf{59.51} & 1.09 \\
\bottomrule
\end{tabular}
}
\end{table}

\begin{table}[!htbp]
\centering
\caption{Long-sequence mechanism ablations ($L=128$, $W=32$, $T=64$, $90\%$ nominal compression) on COCO-CHAIR ($n=300$/backbone) and MathVista-CoT ($n=250$/backbone). \textbf{Rep4$\Downarrow$} reports mean caption $4$-gram repetition rate (\%). Shading marks ReVC; \textbf{bold} marks the highest compressed Recall and MathVista-CoT accuracy per block.}
\label{tab:app_q2_long_seq}
\vspace{3pt}
{\small
\setlength{\tabcolsep}{5.8pt}
\begin{tabular}{l|c|ccccc|cc}
\toprule
\multirow{2}{*}{\textbf{Backbone / Mechanism}} & \multirow{2}{*}{\textbf{Fwds}} & \multicolumn{5}{c|}{\textbf{COCO-CHAIR ($n=300$)}} & \multicolumn{2}{c}{\textbf{MathVista-CoT ($n=250$)}} \\
\cmidrule(lr){3-7}\cmidrule(lr){8-9}
 & & $\text{CHAIR}_S\Downarrow$ & $\text{CHAIR}_I\Downarrow$ & Recall$\Uparrow$ & Rep4$\Downarrow$ & Lat$\Downarrow$ & Acc.$\Uparrow$ & Lat$\Downarrow$ \\
\midrule
\multicolumn{9}{l}{\textit{LLaDA-V 8B}} \\
Dense & 64 & 50.00 & 26.27 & 71.67 & 9.8\% & 20.21 & 47.60 & 19.13 \\
SGP w/o LRT & 64 & 56.33 & 29.36 & \textbf{70.32} & 12.7\% & 6.58 & 40.00 & 5.98 \\
Direct Interp.\ ($\lambda=0.50$) & 64 & 31.33 & 18.68 & 60.92 & 45.6\% & 6.15 & 42.40 & 5.90 \\
Direct Interp.\ ($\lambda=0.75$) & 64 & 16.67 & 12.56 & 42.89 & 69.4\% & 6.15 & 46.00 & 5.90 \\
Static Block Prior & 4 & 5.67 & 9.71 & 17.69 & 82.7\% & 1.72 & \textbf{46.40} & 1.50 \\
\rowcolor{oursblue} \textbf{ReVC (Ours)} & 68 & 49.67 & 25.85 & 68.42 & 17.7\% & 7.00 & 44.80 & 6.66 \\
\midrule
\multicolumn{9}{l}{\textit{LaViDa 8B}} \\
Dense & 64 & 53.00 & 27.36 & 68.09 & 2.1\% & 7.32 & 32.80 & 6.92 \\
SGP w/o LRT & 64 & 52.00 & 35.84 & 45.91 & 4.2\% & 4.48 & 24.40 & 4.40 \\
Direct Interp.\ ($\lambda=0.50$) & 64 & 30.33 & 19.50 & 50.84 & 20.1\% & 4.47 & 15.20 & 4.35 \\
Direct Interp.\ ($\lambda=0.75$) & 64 & 16.00 & 12.95 & 37.63 & 54.1\% & 4.46 & 10.80 & 4.35 \\
Static Block Prior & 4 & 4.33 & 8.67 & 15.34 & 64.8\% & 0.57 & 0.40 & 0.53 \\
\rowcolor{oursblue} \textbf{ReVC (Ours)} & 68 & 41.33 & 26.14 & \textbf{54.42} & 19.2\% & 4.80 & \textbf{28.80} & 4.79 \\
\midrule
\multicolumn{9}{l}{\textit{Dream-VL 7B}} \\
Dense & 64 & 44.00 & 22.70 & 72.45 & 1.3\% & 4.07 & 43.20 & 5.04 \\
SGP w/o LRT & 64 & 50.67 & 26.41 & 64.28 & 1.4\% & 3.09 & 33.60 & 2.94 \\
Direct Interp.\ ($\lambda=0.50$) & 64 & 42.00 & 21.84 & \textbf{68.53} & 5.2\% & 2.59 & 39.60 & 2.99 \\
Direct Interp.\ ($\lambda=0.75$) & 64 & 33.33 & 19.42 & 61.81 & 19.8\% & 2.58 & 30.80 & 2.99 \\
Static Block Prior & 4 & 10.00 & 11.65 & 30.57 & 53.9\% & 0.33 & 6.80 & 0.39 \\
\rowcolor{oursblue} \textbf{ReVC (Ours)} & 68 & 45.67 & 23.39 & 67.86 & 5.7\% & 3.35 & \textbf{41.20} & 3.67 \\
\midrule
\multicolumn{9}{l}{\textit{Nemotron-VLM 8B}} \\
Dense & $\le 64$ & 40.33 & 21.77 & 68.42 & 2.8\% & 2.34 & 45.20 & 2.22 \\
SGP w/o LRT & $\le 64$ & 42.33 & 24.00 & 63.83 & 2.4\% & 1.22 & 39.60 & 1.22 \\
Direct Interp.\ ($\lambda=0.50$) & $\le 64$ & 28.67 & 16.86 & 56.89 & 43.3\% & 1.96 & 38.00 & 1.29 \\
Direct Interp.\ ($\lambda=0.75$) & $\le 64$ & 12.00 & 9.84 & 37.96 & 83.1\% & 2.51 & 27.60 & 1.63 \\
Static Block Prior & $\le 4$ & 4.67 & 9.59 & 14.78 & 89.9\% & 0.39 & 4.40 & 0.39 \\
\rowcolor{oursblue} \textbf{ReVC (Ours)} & $\le 68$ & 39.33 & 20.62 & \textbf{65.96} & 5.7\% & 1.63 & \textbf{44.80} & 1.91 \\
\midrule
\multicolumn{9}{l}{\textit{Four-Backbone Mean}} \\
Dense & $\le 64$ & 46.83 & 24.52 & 70.16 & 4.0\% & 8.49 & 42.20 & 8.33 \\
SGP w/o LRT & $\le 64$ & 50.33 & 28.90 & 61.08 & 5.2\% & 3.84 & 34.40 & 3.64 \\
Direct Interp.\ ($\lambda=0.50$) & $\le 64$ & 33.08 & 19.22 & 59.30 & 28.6\% & 3.79 & 33.80 & 3.63 \\
Direct Interp.\ ($\lambda=0.75$) & $\le 64$ & 19.50 & 13.69 & 45.07 & 56.6\% & 3.92 & 28.80 & 3.72 \\
Static Block Prior & $\le 4$ & 6.17 & 9.91 & 19.59 & 72.8\% & 0.75 & 14.50 & 0.70 \\
\rowcolor{oursblue} \textbf{ReVC (Ours)} & $\le 68$ & 44.00 & 24.00 & \textbf{64.16} & 12.1\% & 4.20 & \textbf{39.90} & 4.26 \\
\bottomrule
\end{tabular}
}
\end{table}

\FloatBarrier
\subsection{Visual Compressor Breakdown (Q3)}
\label{app:per_dataset_q3}

\cref{tab:app_q3_detail_1,tab:app_q3_detail_2} report per-backbone, per-benchmark accuracy, paired latency, and effective compression across five fixed post-Step~1 compressors without (\xmark) and with (\cmark) LRT at $90\%$ nominal compression (\cref{tab:plugins}).
Query-Weighted SGP extends \cref{eq:revc_salience} by weighting each query $u \in \mathcal{Q}$ by its layer-wise visual mass $m_{\ell,u} = \sum_{j=1}^{N} \bar{A}_{\ell}(u, j)$, giving $s_i^{\mathrm{QW}} = \sum_{\ell \in \mathcal{L}_{\mathrm{upper}}} \sum_{u \in \mathcal{Q}} m_{\ell,u}\,\bar{A}_{\ell}(u, i)$.
Without LRT, compressor choice creates wide ChartQA gaps: on LLaDA-V, ToMe and Random score $30.64$ and $32.61$ ($33.60$ and $31.63$ points below SGP's $64.24$); on LaViDa, SGP and RedVTP drop to $21.16$ and $19.32$; on Dream-VL, ToMe falls to $32.92$ ($45.24$ below SGP).

Adding LRT equalizes quality across all five visual compressors, improving $57$ of $60$ compressor--backbone--benchmark cells (the three exceptions occur on RealWorldQA within $0.13$--$0.26$ points), all $20$ compressor--backbone averages, and all $15$ compressor--benchmark averages.
In particular, LRT lifts LaViDa ChartQA by $+36.76$ to $+42.32$ points across every compressor ($21.16 \to 61.68$ SGP, $19.32 \to 61.64$ RedVTP, $24.76 \to 62.32$ ToMe, and $25.76 \to 62.52$ Random) and boosts LLaDA-V ChartQA for ToMe and Random by $+40.08$ and $+37.00$ points, respectively.
Moreover, while upper-half SGP outperforms RedVTP by $+3.83$ points without LRT ($50.55$ vs.\ $46.72$), adding LRT lifts RedVTP by $+12.92$ points to $59.63$ (comparable to SGP + LRT at $59.51$), confirming that ReVC's lead over RedVTP stems primarily from logit-space residual recovery rather than token-space salience-scorer tuning.

With LRT enabled, two secondary patterns distinguish token-space scaffolds.
First, salience-guided pruners (SGP, Query-Weighted SGP, and RedVTP) outperform ToMe and Random on ChartQA across LLaDA-V ($73.80$--$74.84$ vs.\ $69.61$--$70.72$), Dream-VL ($84.44$--$84.76$ vs.\ $81.52$--$82.36$), and Nemotron-VLM ($78.96$--$79.36$ vs.\ $75.84$--$77.16$), whereas on pooled-grid LaViDa all five compressors cluster tightly ($61.64$--$62.52$ on ChartQA; $53.27$--$54.09$ three-task mean).
Second, under same-process paired isolated-GPU timing ($n=16$ per task, $48$ per backbone), LRT adds $46$--$48$\,ms four-backbone average overhead across every compressor ($1.02 \to 1.07$\,s for SGP, Query-Weighted SGP, and Random; $1.03 \to 1.08$\,s for RedVTP; and $1.00 \to 1.05$\,s for ToMe).
Minimal SGP therefore matches Random in end-to-end latency while remaining within $0.28$ points of Query-Weighted SGP without extra query-weighting heuristics or token-merging operations.

\begin{table}[!htbp]
\centering
\caption{Per-benchmark accuracy ($0$--$100$, full splits, $4{,}765$ questions per backbone) and same-process paired end-to-end latency in seconds ($n=16$ per task) across five fixed post-Step~1 visual compressors on \textbf{LLaDA-V 8B and LaViDa 8B} at $90\%$ nominal compression ($r=0.10$) without LRT (\xmark) and with LRT (\cmark). Random averages three seeds (mean $\pm$ s.d.\ reported in \cref{tab:plugins}), shading marks default ReVC (SGP + LRT), and \textbf{bold} marks the highest compressed accuracy per column within each backbone.}
\label{tab:app_q3_detail_1}
\vspace{3pt}
{\small
\setlength{\tabcolsep}{6.8pt}
\begin{tabular}{l|cc cc cc cc|cc}
\toprule
\multirow{2}{*}{\textbf{Visual Compressor}} & \multirow{2}{*}{\textbf{LRT}} & \multirow{2}{*}{\textbf{Eff.\ Comp.}} & \multicolumn{2}{c}{\textbf{ChartQA}} & \multicolumn{2}{c}{\textbf{MMStar}} & \multicolumn{2}{c|}{\textbf{RealWorldQA}} & \multicolumn{2}{c}{\textbf{Average}} \\
\cmidrule(lr){4-5}\cmidrule(lr){6-7}\cmidrule(lr){8-9}\cmidrule(lr){10-11}
 & & & Acc$\Uparrow$ & Lat$\Downarrow$ & Acc$\Uparrow$ & Lat$\Downarrow$ & Acc$\Uparrow$ & Lat$\Downarrow$ & Acc$\Uparrow$ & Lat$\Downarrow$ \\
\midrule
\multicolumn{11}{l}{\textbf{LLaDA-V 8B}} \\
Dense ($T=16$) & --- & 0.0\% & 78.96 & 6.49 & 40.35 & 4.03 & 46.80 & 6.82 & 55.37 & 5.78 \\
SGP (Default) & \xmark & 84.4\% & 64.24 & 1.76 & 30.52 & 1.37 & 38.82 & 1.89 & 44.53 & 1.67 \\
Query-Weighted SGP & \xmark & 84.4\% & 63.80 & 1.76 & 32.48 & 1.37 & 40.78 & 1.88 & 45.69 & 1.67 \\
RedVTP & \xmark & 84.4\% & 58.64 & 1.76 & 27.81 & 1.38 & 34.25 & 1.88 & 40.23 & 1.67 \\
ToMe & \xmark & 84.4\% & 30.64 & 1.76 & 28.92 & 1.36 & 29.80 & 1.87 & 29.79 & 1.66 \\
Random (3 seeds) & \xmark & 84.4\% & 32.61 & 1.76 & 28.91 & 1.37 & 30.50 & 1.88 & 30.67 & 1.67 \\
\midrule
\rowcolor{oursblue} \textbf{SGP (Default)} & \cmark & 83.8\% & \textbf{74.84} & 1.83 & 36.12 & 1.43 & 45.10 & 1.96 & 52.02 & 1.74 \\
Query-Weighted SGP & \cmark & 83.8\% & 74.24 & 1.83 & \textbf{36.34} & 1.43 & 46.27 & 1.95 & \textbf{52.28} & 1.74 \\
RedVTP & \cmark & 83.8\% & 73.80 & 1.84 & 34.91 & 1.44 & \textbf{47.97} & 1.96 & 52.23 & 1.74 \\
ToMe & \cmark & 83.8\% & 70.72 & 1.83 & 35.06 & 1.42 & 45.36 & 1.94 & 50.38 & 1.73 \\
Random (3 seeds) & \cmark & 83.8\% & 69.61 & 1.83 & 35.94 & 1.43 & 45.14 & 1.95 & 50.23 & 1.74 \\
\midrule
\multicolumn{11}{l}{\textbf{LaViDa 8B}} \\
Dense ($T=16$) & --- & 0.0\% & 65.96 & 1.86 & 46.12 & 1.50 & 53.33 & 1.88 & 55.14 & 1.75 \\
SGP (Default) & \xmark & 84.4\% & 21.16 & 0.99 & 37.92 & 0.84 & 42.09 & 0.98 & 33.72 & 0.94 \\
Query-Weighted SGP & \xmark & 84.4\% & 21.60 & 0.99 & 38.68 & 0.84 & 42.35 & 1.00 & 34.21 & 0.94 \\
RedVTP & \xmark & 84.4\% & 19.32 & 1.01 & 35.34 & 0.86 & 40.78 & 1.00 & 31.82 & 0.96 \\
ToMe & \xmark & 84.4\% & 24.76 & 0.99 & 39.50 & 0.84 & 45.23 & 0.97 & 36.50 & 0.93 \\
Random (3 seeds) & \xmark & 84.4\% & 25.76 & 0.99 & 39.63 & 0.84 & 43.83 & 0.98 & 36.41 & 0.94 \\
\midrule
\rowcolor{oursblue} \textbf{SGP (Default)} & \cmark & 83.8\% & 61.68 & 1.04 & 45.16 & 0.89 & 53.59 & 1.03 & 53.48 & 0.99 \\
Query-Weighted SGP & \cmark & 83.8\% & 62.00 & 1.04 & \textbf{46.55} & 0.89 & 53.73 & 1.03 & \textbf{54.09} & 0.99 \\
RedVTP & \cmark & 83.8\% & 61.64 & 1.06 & 44.98 & 0.91 & 53.20 & 1.05 & 53.27 & 1.01 \\
ToMe & \cmark & 83.8\% & 62.32 & 1.04 & 45.52 & 0.89 & \textbf{54.12} & 1.02 & 53.99 & 0.98 \\
Random (3 seeds) & \cmark & 83.8\% & \textbf{62.52} & 1.04 & 45.93 & 0.89 & 53.59 & 1.03 & 54.02 & 0.99 \\
\bottomrule
\end{tabular}
}
\end{table}

\begin{table}[!htbp]
\centering
\caption{Per-benchmark accuracy ($0$--$100$, full splits, $4{,}765$ questions per backbone) and same-process paired end-to-end latency in seconds ($n=16$ per task) across five fixed post-Step~1 visual compressors on \textbf{Dream-VL 7B and Nemotron-VLM 8B} at $90\%$ nominal compression ($r=0.10$) without LRT (\xmark) and with LRT (\cmark). Random averages three seeds (mean $\pm$ s.d.\ reported in \cref{tab:plugins}), shading marks default ReVC (SGP + LRT), and \textbf{bold} marks the highest compressed accuracy per column within each backbone.}
\label{tab:app_q3_detail_2}
\vspace{3pt}
{\small
\setlength{\tabcolsep}{6.8pt}
\begin{tabular}{l|cc cc cc cc|cc}
\toprule
\multirow{2}{*}{\textbf{Visual Compressor}} & \multirow{2}{*}{\textbf{LRT}} & \multirow{2}{*}{\textbf{Eff.\ Comp.}} & \multicolumn{2}{c}{\textbf{ChartQA}} & \multicolumn{2}{c}{\textbf{MMStar}} & \multicolumn{2}{c|}{\textbf{RealWorldQA}} & \multicolumn{2}{c}{\textbf{Average}} \\
\cmidrule(lr){4-5}\cmidrule(lr){6-7}\cmidrule(lr){8-9}\cmidrule(lr){10-11}
 & & & Acc$\Uparrow$ & Lat$\Downarrow$ & Acc$\Uparrow$ & Lat$\Downarrow$ & Acc$\Uparrow$ & Lat$\Downarrow$ & Acc$\Uparrow$ & Lat$\Downarrow$ \\
\midrule
\multicolumn{11}{l}{\textbf{Dream-VL 7B}} \\
Dense ($T=16$) & --- & 0.0\% & 86.68 & 1.20 & 58.08 & 1.11 & 67.58 & 2.72 & 70.78 & 1.68 \\
SGP (Default) & \xmark & 84.4\% & 78.16 & 0.58 & 48.16 & 0.62 & 64.84 & 0.98 & 63.72 & 0.73 \\
Query-Weighted SGP & \xmark & 84.4\% & 79.48 & 0.58 & 50.79 & 0.63 & 66.01 & 0.98 & 65.43 & 0.73 \\
RedVTP & \xmark & 84.4\% & 71.04 & 0.58 & 40.49 & 0.61 & 58.30 & 0.96 & 56.61 & 0.72 \\
ToMe & \xmark & 84.4\% & 32.92 & 0.55 & 40.49 & 0.57 & 57.65 & 0.94 & 43.68 & 0.69 \\
Random (3 seeds) & \xmark & 84.4\% & 34.40 & 0.58 & 42.24 & 0.62 & 57.47 & 0.98 & 44.70 & 0.73 \\
\midrule
\rowcolor{oursblue} \textbf{SGP (Default)} & \cmark & 83.8\% & 84.68 & 0.61 & 57.55 & 0.65 & 65.75 & 1.02 & 69.33 & 0.76 \\
Query-Weighted SGP & \cmark & 83.8\% & \textbf{84.76} & 0.61 & \textbf{57.84} & 0.66 & 65.88 & 1.02 & 69.49 & 0.76 \\
RedVTP & \cmark & 83.8\% & 84.44 & 0.61 & 57.27 & 0.64 & \textbf{66.80} & 1.00 & \textbf{69.50} & 0.75 \\
ToMe & \cmark & 83.8\% & 82.36 & 0.57 & 56.00 & 0.60 & 65.88 & 0.98 & 68.08 & 0.72 \\
Random (3 seeds) & \cmark & 83.8\% & 81.52 & 0.61 & 57.50 & 0.65 & 62.61 & 1.01 & 67.21 & 0.76 \\
\midrule
\multicolumn{11}{l}{\textbf{Nemotron-VLM 8B}} \\
Dense ($T=16$) & --- & 0.0\% & 79.20 & 1.33 & 52.00 & 1.00 & 60.13 & 2.76 & 63.78 & 1.69 \\
SGP (Default) & \xmark & 84.5\% & 75.24 & 0.63 & 45.95 & 0.60 & 59.48 & 1.00 & 60.22 & 0.74 \\
Query-Weighted SGP & \xmark & 84.5\% & 75.52 & 0.63 & 45.53 & 0.60 & 58.95 & 1.00 & 60.00 & 0.74 \\
RedVTP & \xmark & 84.5\% & 72.16 & 0.67 & 45.09 & 0.65 & 57.39 & 1.02 & 58.21 & 0.78 \\
ToMe & \xmark & 84.5\% & 46.48 & 0.62 & 39.67 & 0.59 & 53.46 & 0.99 & 46.54 & 0.73 \\
Random (3 seeds) & \xmark & 84.5\% & 40.32 & 0.63 & 37.26 & 0.60 & 51.20 & 1.00 & 42.93 & 0.74 \\
\midrule
\rowcolor{oursblue} \textbf{SGP (Default)} & \cmark & 83.9\% & 78.96 & 0.66 & 51.40 & 0.64 & 59.35 & 1.05 & 63.23 & 0.78 \\
Query-Weighted SGP & \cmark & 83.9\% & 79.24 & 0.66 & 51.97 & 0.64 & 58.69 & 1.05 & 63.30 & 0.78 \\
RedVTP & \cmark & 83.9\% & \textbf{79.36} & 0.70 & 51.76 & 0.68 & 59.48 & 1.07 & \textbf{63.53} & 0.82 \\
ToMe & \cmark & 83.9\% & 77.16 & 0.65 & 52.48 & 0.62 & \textbf{60.39} & 1.04 & 63.34 & 0.77 \\
Random (3 seeds) & \cmark & 83.9\% & 75.84 & 0.66 & \textbf{52.49} & 0.64 & 59.56 & 1.05 & 62.63 & 0.78 \\
\bottomrule
\end{tabular}
}
\end{table}

\FloatBarrier
\subsection{Adaptation to Accelerated Decoding and Caching (Q4)}
\label{app:per_dataset_q4}

\cref{tab:app_q4_detail,tab:app_q4_batched,tab:app_q4_controls_sparse} report complete per-backbone, per-benchmark measurements for the Q4 adaptation study summarized in \cref{tab:composability}.

\noindent\textbf{Accelerated decoding adaptation.}
Eight-step decoding (ReVC, $T=8$) and confidence-threshold parallel decoding (ReVC + Conf., $\tau=0.9$) follow each backbone's native unmasking dynamics (\cref{tab:app_q4_detail}).
Under ReVC + Conf., the mean numbers of executed denoising steps are $15.8$, $2.4$, $2.8$, and $15.2$ on LLaDA-V, LaViDa, Dream-VL, and Nemotron-VLM, respectively.
On short-answer LaViDa and Dream-VL, ReVC + Conf.\ lowers benchmark latencies to $0.40/0.24/0.33$\,s and $0.28/0.20/0.53$\,s ($5.33\times$ and $4.69\times$ mean speedup over Dense) while improving accuracy over $T=16$ ($+1.08$ on LaViDa ChartQA and $+1.03$ on LaViDa MMStar).
On multi-step LLaDA-V and Nemotron-VLM, where confidence decoding executes nearly all $16$ steps ($1.92/1.58/1.99$\,s and $0.65/0.65/1.06$\,s), static ReVC ($T=8$) achieves lower latency ($1.38/1.12/1.45$\,s and $0.41/0.39/0.71$\,s) while improving all three LLaDA-V tasks ($+0.36$ to $+0.58$).

Comparing directly against full-split accelerated Dense controls ($4{,}765$ questions per backbone), Dense ($T=8$) averages $1.48$\,s ($1.97\times$ over Dense $T=16$ at $2.92$\,s, $60.74$ vs.\ $61.27$ accuracy), so ReVC ($T=8$) ($0.73$\,s, $3.98\times$) yields an aggregate $2.02\times$ speedup over Dense ($T=8$) ($3.18 \to 1.32$\,s on LLaDA-V, $0.92 \to 0.62$\,s on LaViDa, $0.91 \to 0.50$\,s on Dream-VL, and $0.92 \to 0.50$\,s on Nemotron-VLM).
Full-split Dense + Conf.\ ($\tau=0.9$) averages $2.09$\,s ($1.40\times$, $61.79$ accuracy): on short-answer LaViDa ($0.34$\,s) and Dream-VL ($0.40$\,s), early-exit Dense already finishes in $2$--$3$ steps near latency parity with ReVC + Conf.\ ($0.33$\,s), whereas on multi-step LLaDA-V ($5.94$\,s) and Nemotron-VLM ($1.69$\,s), ReVC + Conf.\ ($1.83$\,s and $0.79$\,s) delivers an orthogonal $2.1\times$--$3.2\times$ additional speedup gain.

\begin{table}[!htbp]
\centering
\caption{Per-backbone, per-benchmark accuracy ($0$--$100$, top panel) and mean latency in seconds (bottom panel) for Q4(a) accelerated decoding adaptation ($T=8$ and confidence decoding $\tau=0.9$, \textbf{Conf.}) at $90\%$ nominal compression ($r=0.10$, $L = W = 32$, full splits, $4{,}765$ questions per backbone) on ChartQA (\textbf{CQA}), MMStar (\textbf{MMS}), and RealWorldQA (\textbf{RW}). Shading highlights the top ReVC schedules, and \textbf{bold} marks the highest compressed accuracy and lowest compressed latency per column.}
\label{tab:app_q4_detail}
\vspace{3pt}
{\small
\setlength{\tabcolsep}{4.0pt}
\begin{tabular}{l|ccc ccc ccc ccc|c}
\toprule
\multirow{2}{*}{\textbf{Configuration}} & \multicolumn{3}{c}{\textbf{LLaDA-V}} & \multicolumn{3}{c}{\textbf{LaViDa}} & \multicolumn{3}{c}{\textbf{Dream-VL}} & \multicolumn{3}{c|}{\textbf{Nemotron-VLM}} & \multirow{2}{*}{\textbf{Average}} \\
\cmidrule(lr){2-4}\cmidrule(lr){5-7}\cmidrule(lr){8-10}\cmidrule(lr){11-13}
 & CQA & MMS & RW & CQA & MMS & RW & CQA & MMS & RW & CQA & MMS & RW & \\
\midrule
\multicolumn{14}{l}{\textit{Accuracy ($0$--$100$)}} \\
Dense ($T=16$) & 78.96 & 40.35 & 46.80 & 65.96 & 46.12 & 53.33 & 86.68 & 58.08 & 67.58 & 79.20 & 52.00 & 60.13 & 61.27 \\
Dense ($T=8$) & 77.92 & 39.14 & 46.14 & 64.20 & 46.08 & 53.59 & 85.36 & 58.69 & 67.19 & 79.56 & 51.34 & 59.61 & 60.74 \\
Dense + Conf. & 79.64 & 40.52 & 49.15 & 67.40 & 46.09 & 53.99 & 87.24 & 57.84 & 68.37 & 79.04 & 52.59 & 59.61 & 61.79 \\
\cmidrule(lr){1-14}
ReVC ($T=16$) & 74.84 & 36.12 & 45.10 & 61.68 & 45.16 & 53.59 & 84.68 & 57.55 & 65.75 & 78.96 & 51.40 & 59.35 & 59.51 \\
ReVC ($T=8$) & \textbf{75.20} & 36.70 & 45.49 & 61.36 & 45.60 & 53.99 & 84.56 & \textbf{58.22} & \textbf{66.54} & \textbf{79.64} & 50.97 & \textbf{59.48} & 59.81 \\
\rowcolor{oursblue} \textbf{ReVC + Conf.} & 75.12 & \textbf{38.19} & \textbf{46.80} & \textbf{62.76} & \textbf{46.19} & \textbf{54.25} & \textbf{85.00} & 57.59 & 66.41 & 78.00 & \textbf{53.55} & 57.25 & \textbf{60.09} \\
\midrule
\multicolumn{14}{l}{\textit{Average End-to-End Latency (s)}} \\
Dense ($T=16$) & 7.26 & 4.75 & 7.84 & 1.79 & 1.58 & 1.83 & 1.13 & 0.84 & 2.73 & 1.37 & 0.95 & 2.99 & 2.92 \\
Dense ($T=8$) & 3.48 & 2.34 & 3.74 & 0.96 & 0.80 & 0.99 & 0.65 & 0.46 & 1.61 & 0.69 & 0.49 & 1.57 & 1.48 \\
Dense + Conf. & 6.53 & 4.32 & 6.98 & 0.47 & 0.23 & 0.33 & 0.33 & 0.15 & 0.73 & 1.24 & 0.93 & 2.89 & 2.09 \\
\cmidrule(lr){1-14}
ReVC ($T=16$) & 1.89 & 1.52 & 1.97 & 1.05 & 0.94 & 1.04 & 0.60 & 0.61 & 1.04 & 0.67 & 0.66 & 1.10 & 1.09 \\
\rowcolor{oursblue} \textbf{ReVC ($T=8$)} & \textbf{1.38} & \textbf{1.12} & \textbf{1.45} & 0.64 & 0.56 & 0.65 & 0.40 & 0.37 & 0.73 & \textbf{0.41} & \textbf{0.39} & \textbf{0.71} & \textbf{0.73} \\
ReVC + Conf. & 1.92 & 1.58 & 1.99 & \textbf{0.40} & \textbf{0.24} & \textbf{0.33} & \textbf{0.28} & \textbf{0.20} & \textbf{0.53} & 0.65 & 0.65 & 1.06 & 0.82 \\
\bottomrule
\end{tabular}
}
\end{table}

\noindent\textbf{High-resolution batched prefix-KV caching adaptation.}
\cref{tab:app_q4_batched} reports the per-dataset measurements summarized in \cref{tab:composability}(b) across DocVQA, InfographicVQA, and RealWorldQA under synchronized single-block $L = W = 64$, $T = 64$ decoding ($1$ token per step, $B \in \{1, 8, 16, 32, 64, 128, 256, 512\}$ on an RTX PRO 5000 48\,GB GPU, spanning multi-head attention [MHA] on LLaDA-V and LaViDa and grouped-query attention [GQA] on Dream-VL and Nemotron-VLM, where pruned visual KV entries are evicted permanently after Step~1 without multi-block full-resolution refresh).
For throughput and memory profiling, each workload selects the median image-area sample among the first $30$ benchmark items and times prefill and cached decoding from pre-computed input embeddings (excluding vision-encoder forward, token sampling, and answer-state updates): it executes micro-batched Step~1 full-resolution prefill into contiguous KV buffers (using the largest non-OOM micro-batch size $b_{\mathrm{pre}} \le 8$ on LLaDA-V and $b_{\mathrm{pre}} \le 16$ on LaViDa, Dream-VL, and Nemotron-VLM, with BF16 SGP scoring---using visual key-vector norm indexing on LaViDa in this batched timing loop---and in-place BF16 reference residual computation for Cache + ReVC) followed by all $63$ synchronized cached decode forwards, reporting throughput as $\text{TPS} = 64 \times \text{requests/s}$.
For matched accuracy at $L = W = 64$ and $T = 64$, we evaluate $n = 256$ uniform-stride paired questions per benchmark ($768$ per backbone, $3{,}072$ total, using full SGP across all four backbones).

Across all $12$ backbone--benchmark pairs, Cache + ReVC matches Cache + Dense average accuracy ($-0.05$ on LaViDa and $+0.19$ to $+0.47$ on the remaining three backbones, $64.94$ vs.\ $64.72$ overall), cuts prefix-KV cache footprints by $77.1\%$--$88.9\%$ ($19.19 \to 3.01$\,GiB average), expands tested $B_{\max}$ by $2.0\times$--$8.0\times$ ($64.7 \to 176.0$ average), and improves both decode TPS ($1.06\times$--$1.74\times$) and prefill+decode (\textbf{P+D}) TPS ($1.03\times$--$1.59\times$).
On LLaDA-V DocVQA, prefill scoring buffers raise transient peak memory at $B_{\max}^{\text{Dense}}=8$ from $35.15$ to $37.17$\,GiB, yet the $85.9\%$ smaller KV cache still expands $B_{\max}$ by $8.0\times$ ($8 \to 64$) while lowering peak memory by $9.02$\,GiB on average across all $12$ workloads ($40.62 \to 31.60$\,GiB).
Full-vocabulary BF16 residuals occupy $15.4$--$18.6$\,MiB per request ($3.86$--$4.64$\,GiB at a reference batch size of $B=256$, average $4.09$\,GiB), with measured Cache + ReVC peak memory at $B_{\max}^{\text{ReVC}}$ ranging from $34.16$ to $44.99$\,GiB.

\begin{table}[!htbp]
\centering
\caption{Per-dataset high-resolution batched prefix-KV caching adaptation comparing \textbf{Cache + Dense} (\textbf{Den.}) and \textbf{Cache + ReVC} (\textbf{ReVC}) at $90\%$ nominal compression ($L = W = 64$, $T = 64$, BF16 residuals, tested batch sizes $B \le 512$ on an RTX PRO 5000 48\,GB GPU; \textbf{InfoVQA}: InfographicVQA). \textbf{$N \to K$} reports uncompressed-to-retained visual tokens, \textbf{Acc} reports paired accuracy ($n = 256$ per dataset), $B_{\max}$ is the largest tested non-OOM batch size, \textbf{KV} and \textbf{Peak} report prefix-KV cache and peak GPU memory (GiB) measured at $B_{\max}^{\text{Dense}}$, and \textbf{Dec.\ TPS} and \textbf{P+D TPS} report peak decode and prefill+decode throughput (tokens/s); shading marks the average and \textbf{bold} marks each pair's winner.}
\label{tab:app_q4_batched}
\vspace{3pt}
{\footnotesize
\setlength{\tabcolsep}{3.0pt}
\resizebox{\textwidth}{!}{%
\begin{tabular}{ll|c|cc|cc|cc|cc|cc|cc}
\toprule
\multirow{2}{*}{\textbf{Backbone}} & \multirow{2}{*}{\textbf{Dataset}} & \multirow{2}{*}{$N \to K$} & \multicolumn{2}{c|}{\textbf{Acc ($n = 256$)$\Uparrow$}} & \multicolumn{2}{c|}{$B_{\max}\Uparrow$} & \multicolumn{2}{c|}{\textbf{KV (GiB)$\Downarrow$}} & \multicolumn{2}{c|}{\textbf{Peak (GiB)$\Downarrow$}} & \multicolumn{2}{c|}{\textbf{Dec.\ TPS$\Uparrow$}} & \multicolumn{2}{c}{\textbf{P+D TPS$\Uparrow$}} \\
\cmidrule(lr){4-5}\cmidrule(lr){6-7}\cmidrule(lr){8-9}\cmidrule(lr){10-11}\cmidrule(lr){12-13}\cmidrule(lr){14-15}
 & & & Den. & ReVC & Den. & ReVC & Den. & ReVC & Den. & ReVC & Den. & ReVC & Den. & ReVC \\
\midrule
\multirow{3}{*}{LLaDA-V} & DocVQA & 3609$\to$360 & \textbf{86.33} & 85.80 & 8 & \textbf{64} & 14.77 & \textbf{2.08} & \textbf{35.15} & 37.17 & 114.2 & \textbf{159.9} & 68.7 & \textbf{79.7} \\
 & InfoVQA & 3564$\to$356 & \textbf{68.81} & 67.73 & 16 & \textbf{64} & 29.23 & \textbf{4.16} & 46.42 & \textbf{39.40} & 119.4 & \textbf{159.9} & 70.5 & \textbf{80.3} \\
 & RealWorldQA & 3610$\to$361 & 30.08 & \textbf{32.42} & 16 & \textbf{64} & 29.14 & \textbf{3.76} & 46.31 & \textbf{38.95} & 119.8 & \textbf{160.7} & 70.7 & \textbf{80.6} \\
\midrule
\multirow{3}{*}{LaViDa} & DocVQA & 756$\to$75 & 57.30 & \textbf{57.44} & 32 & \textbf{128} & 13.62 & \textbf{2.98} & 39.83 & \textbf{29.69} & 74.4 & \textbf{129.3} & 66.4 & \textbf{105.5} \\
 & InfoVQA & 644$\to$64 & \textbf{34.83} & 34.55 & 64 & \textbf{128} & 23.50 & \textbf{5.38} & 44.46 & \textbf{31.10} & 79.7 & \textbf{132.2} & 71.7 & \textbf{109.8} \\
 & RealWorldQA & 700$\to$70 & \textbf{54.30} & \textbf{54.30} & 64 & \textbf{128} & 24.72 & \textbf{5.03} & 45.91 & \textbf{31.24} & 77.8 & \textbf{133.4} & 70.0 & \textbf{109.7} \\
\midrule
\multirow{3}{*}{Dream-VL} & DocVQA & 4028$\to$402 & 93.97 & \textbf{94.33} & 64 & \textbf{256} & 13.94 & \textbf{1.55} & 39.67 & \textbf{31.79} & 148.9 & \textbf{178.2} & 80.4 & \textbf{87.0} \\
 & InfoVQA & 2765$\to$276 & \textbf{81.67} & 81.09 & 128 & \textbf{256} & 19.17 & \textbf{2.15} & 42.00 & \textbf{29.70} & 158.6 & \textbf{179.5} & 98.4 & \textbf{104.5} \\
 & RealWorldQA & 1768$\to$176 & 67.58 & \textbf{68.36} & 128 & \textbf{256} & 12.33 & \textbf{1.45} & 33.42 & \textbf{25.74} & 168.2 & \textbf{180.6} & 119.2 & \textbf{123.4} \\
\midrule
\multirow{3}{*}{Nemotron-VLM} & DocVQA & 1800$\to$180 & \textbf{90.50} & 90.38 & 64 & \textbf{256} & 15.78 & \textbf{2.33} & 37.13 & \textbf{28.68} & 142.7 & \textbf{155.9} & 100.2 & \textbf{104.6} \\
 & InfoVQA & 1100$\to$110 & 55.83 & \textbf{56.19} & 128 & \textbf{256} & 19.76 & \textbf{3.32} & 41.94 & \textbf{28.19} & 148.3 & \textbf{157.0} & 115.8 & \textbf{119.2} \\
 & RealWorldQA & 1650$\to$165 & 55.47 & \textbf{56.64} & 64 & \textbf{256} & 14.27 & \textbf{1.94} & 35.20 & \textbf{27.52} & 144.0 & \textbf{157.0} & 103.5 & \textbf{108.5} \\
\midrule
\rowcolor{oursblue} \multicolumn{2}{l|}{\textbf{4-Model Mean}} & 2166$\to$216 & 64.72 & \textbf{64.94} & 64.7 & \textbf{176.0} & 19.19 & \textbf{3.01} & 40.62 & \textbf{31.60} & 124.7 & \textbf{157.0} & 86.3 & \textbf{101.1} \\
\bottomrule
\end{tabular}%
}
}
\end{table}

\cref{tab:app_q4_controls_sparse} evaluates three paired Q4(b) accuracy controls on the same $n=256$ questions per benchmark: pre-Step~1 compressed prefix caching (Cache + VisionZip and Cache + PruMerge), post-Step~1 full-resolution prefill caching without LRT (Cache + SGP), and sparse active-support residual storage (\cref{cor:sparse_transport}, retaining the union of Top-$(k/2)$ entries from $\bm{z}_{1,q}^{H}$ and $\bm{z}_{1,q}^{S}$ as $\text{int32}$ index plus BF16 value at $6$\,bytes/entry).
Pre-Step~1 compressors reduce prefill compute yet score $41.31$ (VisionZip) and $43.08$ (PruMerge) because prefill never observes dropped visual tokens.
On bidirectional LLaDA-V, LaViDa, and Dream-VL, post-Step~1 KV slicing (Cache + SGP) reuses the surviving prompt and top-$K$ visual KV states from full-resolution prefill ($61.03$, $49.17$, and $80.51$), whereas on causal-prefix Nemotron-VLM---where compact prefix KV is rebuilt from the pruned visual sequence---Cache + SGP drops to $65.57$ ($-1.70$ vs.\ Dense).
Adding LRT (one $64$-token cached answer reference forward executed against the same sliced or rebuilt compact prefix-KV cache reused across Steps~$2$--$64$) raises three backbone averages ($+2.17$ Nemotron-VLM, $+0.95$ LLaDA-V, $+0.75$ Dream-VL) and lowers LaViDa by $0.41$ points, lifting the four-backbone average from $64.07$ to $64.94$ (vs.\ $64.72$ Dense).

For sparse residual storage, Top-$256$ residuals shrink reference $B=256$ residual allocation by $164.5\times$--$198.0\times$ ($4.09$\,GiB average down to at most $24.0$\,MiB) while retaining $64.87$ four-backbone accuracy ($64.63$ at $6.0$\,MiB for Top-$64$; throughput profiling in \cref{tab:app_q4_batched} uses full BF16 residuals).
On LLaDA-V RealWorldQA under this cached $L = W = 64$, $T = 64$ protocol, both Cache + Dense ($30.08$) and Cache + ReVC ($32.42$) score lower than under the $L=32$ full-split setting ($46.80$ Dense, $45.10$ ReVC), reflecting longer rationale generations under the wider answer canvas.

\begin{table}[!htbp]
\centering
\caption{Per-dataset Q4(b) paired accuracy controls ($n=256$ per dataset, $L = W = 64$, $T = 64$, $90\%$ nominal compression), comparing \textbf{Cache + Dense}, pre-Step~1 compressed prefix caching (\textbf{VisionZip}, \textbf{PruMerge}), post-Step~1 \textbf{SGP} (w/o LRT), full-vocabulary BF16 \textbf{Cache + ReVC} (\textbf{Full BF16}), and sparse active-support residual transport (\textbf{Top-256}: $24.0$\,MiB at $B=256$; \textbf{Top-64}: $6.0$\,MiB at $B=256$; \cref{cor:sparse_transport}). \textbf{Res.\ Red.} reports residual-memory reduction at $B=256$ relative to full-vocabulary BF16 residuals ($3.86$--$4.64$\,GiB). Shading marks the four-backbone average, and \textbf{bold} marks the highest compressed accuracy per row.}
\label{tab:app_q4_controls_sparse}
\vspace{3pt}
{\small
\setlength{\tabcolsep}{4.6pt}
\begin{tabular}{ll|cccc|ccc|c}
\toprule
\multirow{2}{*}{\textbf{Backbone}} & \multirow{2}{*}{\textbf{Dataset}} & \multicolumn{4}{c|}{\textbf{Dense \& Controls (w/o LRT)}} & \multicolumn{3}{c|}{\textbf{Cache + ReVC (Ours)}} & \textbf{Res.\ Red.} \\
\cmidrule(lr){3-6}\cmidrule(lr){7-9}\cmidrule(lr){10-10}
 & & Dense & VisionZip & PruMerge & SGP & Full BF16 & Top-256 & Top-64 & Top-256 / Top-64 \\
\midrule
\multirow{4}{*}{LLaDA-V} & DocVQA & 86.33 & 44.51 & 52.23 & 84.90 & \textbf{85.80} & 85.72 & 84.94 & \multirow{4}{*}{$164.5\times$ / $658.1\times$} \\
 & InfoVQA & 68.81 & 34.17 & 34.20 & \textbf{68.88} & 67.73 & 67.36 & 67.36 & \\
 & RealWorldQA & 30.08 & 28.52 & 30.86 & 29.30 & \textbf{32.42} & 31.64 & 32.03 & \\
 & \textit{Mean} & 61.74 & 35.73 & 39.10 & 61.03 & \textbf{61.98} & 61.57 & 61.44 & \\
\midrule
\multirow{4}{*}{LaViDa} & DocVQA & 57.30 & 26.64 & 27.94 & \textbf{57.75} & 57.44 & 57.65 & 57.58 & \multirow{4}{*}{$164.5\times$ / $658.1\times$} \\
 & InfoVQA & 34.83 & 25.81 & 23.89 & \textbf{35.46} & 34.55 & 34.55 & 34.83 & \\
 & RealWorldQA & 54.30 & 48.83 & 50.00 & \textbf{54.30} & \textbf{54.30} & \textbf{54.30} & \textbf{54.30} & \\
 & \textit{Mean} & 48.81 & 33.76 & 33.94 & \textbf{49.17} & 48.76 & 48.83 & 48.90 & \\
\midrule
\multirow{4}{*}{Dream-VL} & DocVQA & 93.97 & 74.30 & 75.79 & 93.93 & \textbf{94.33} & \textbf{94.33} & \textbf{94.33} & \multirow{4}{*}{$198.0\times$ / $792.0\times$} \\
 & InfoVQA & 81.67 & 46.79 & 44.19 & \textbf{81.19} & 81.09 & 81.09 & 80.89 & \\
 & RealWorldQA & 67.58 & 60.16 & 61.72 & 66.41 & \textbf{68.36} & \textbf{68.36} & \textbf{68.36} & \\
 & \textit{Mean} & 81.07 & 60.42 & 60.57 & 80.51 & \textbf{81.26} & \textbf{81.26} & 81.19 & \\
\midrule
\multirow{4}{*}{Nemotron-VLM} & DocVQA & 90.50 & 33.00 & 36.33 & 88.20 & \textbf{90.38} & \textbf{90.38} & 89.95 & \multirow{4}{*}{$170.7\times$ / $682.7\times$} \\
 & InfoVQA & 55.83 & 23.04 & 25.86 & 54.22 & 56.19 & \textbf{56.42} & 56.32 & \\
 & RealWorldQA & 55.47 & 50.00 & 53.91 & 54.30 & \textbf{56.64} & \textbf{56.64} & 54.69 & \\
 & \textit{Mean} & 67.27 & 35.35 & 38.70 & 65.57 & 67.74 & \textbf{67.81} & 66.99 & \\
\midrule
\rowcolor{oursblue} \multicolumn{2}{l|}{\textbf{4-Model Mean}} & 64.72 & 41.31 & 43.08 & 64.07 & \textbf{64.94} & 64.87 & 64.63 & \textbf{$174.4\times$ / $697.7\times$} \\
\bottomrule
\end{tabular}
}
\end{table}

\FloatBarrier
\section{Step~1 Boundary Analysis and Hyperparameter Sensitivity}
\label{app:sensitivity}

\begin{figure}[!htbp]
  \centering
  \includegraphics[width=0.98\textwidth]{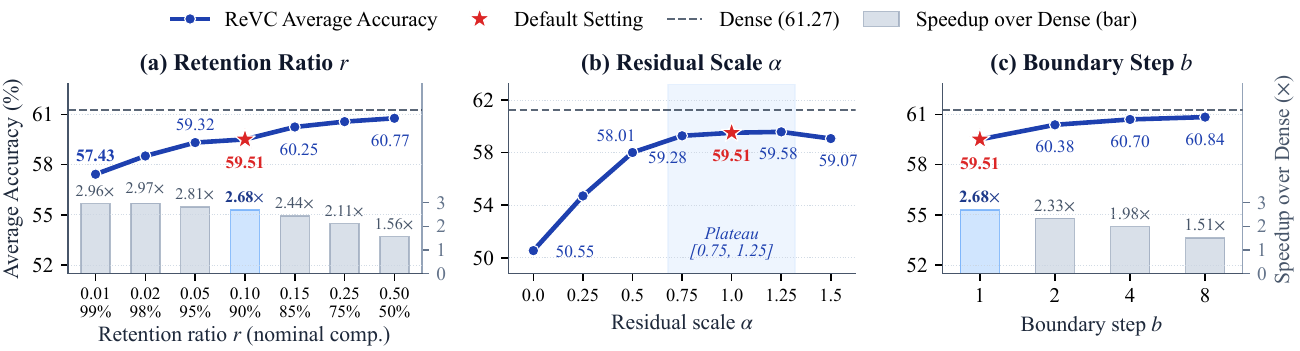}
  \caption{Hyperparameter sensitivity of ReVC averaged across four dVLMs on full-split ChartQA, MMStar, and RealWorldQA for \textbf{(a)} visual token retention ratio $r$ (with nominal compression $1-r$), \textbf{(b)} residual scale $\alpha$ at $90\%$ nominal compression ($b=1$), and \textbf{(c)} compression boundary step $b$ at $90\%$ nominal compression ($\alpha=1$). Blue curves report four-backbone mean accuracy (left axis), bars in (a,c) report aggregate end-to-end speedup over Dense (right axis), dashed lines mark full-resolution Dense accuracy ($61.27$), and red stars mark default ReVC hyperparameters ($r=0.10$, $\alpha=1.0$, and $b=1$).}
  \label{fig:hyperparams}
\end{figure}

Step~1 ($b=1$) is the earliest compression boundary step that produces full-resolution logits across all $L$ initially masked answer positions, yielding the largest wall-clock speedup among all tested boundaries.
Deferring compression to a later boundary step $b > 1$ executes Steps~$1,\dots,b$ at full resolution, applies SGP after Step~$b$, measures $\bm{r}_q = P(\bm{z}_{b,q}^H - \bm{z}_{b,q}^S)$ via one compressed reference forward on $\bm{y}^{(b-1)}$, and reuses $\bm{r}_q$ across Steps~$b+1,\dots,T$.
Doing so adds $(b-1)$ full-resolution forwards and lowers effective compression from $83.8\%$ ($b=1$) to $78.2\%$ ($b=2$), $66.9\%$ ($b=4$), and $44.4\%$ ($b=8$).
\cref{fig:hyperparams} and \cref{tab:app_hparam_r_1,tab:app_hparam_r_2,tab:app_hparam_alpha,tab:app_hparam_b} report complete per-backbone, per-benchmark sensitivity sweeps over retention ratio $r$, residual scale $\alpha$, and boundary step $b$ across ChartQA, MMStar, and RealWorldQA.

\noindent\textbf{Visual token retention ratio $r$ (\cref{tab:app_hparam_r_1,tab:app_hparam_r_2}).}
From $50\%$ to $95\%$ nominal compression ($r \in [0.05, 0.50]$, effective compression $43.8\%$--$88.8\%$), ReVC's four-backbone mean varies by only $1.45$ points ($60.77 \to 59.32$, retaining $99.2\%$--$96.8\%$ of Dense).
Even at $99\%$ nominal compression ($r=0.01$, effective compression $92.8\%$), ReVC retains $93.7\%$ of Dense overall ($57.43$) and $96.5\%$--$97.9\%$ across LaViDa, Dream-VL, and Nemotron-VLM.
On LaViDa, all three benchmarks remain nearly flat down to $1\%$ retention ($61.68 \to 61.84$ ChartQA, $45.16 \to 46.04$ MMStar, and $53.59 \to 54.12$ RealWorldQA), whereas on multi-tile LLaDA-V the decline below $r=0.05$ concentrates on fine-grained ChartQA ($74.84 \to 71.68 \to 66.76 \to 58.44$) while mean latency plateaus below $r=0.02$.

\noindent\textbf{Residual scale $\alpha$ (\cref{tab:app_hparam_alpha}).}
Increasing $\alpha$ from $0.00$ to $1.00$ lifts four-backbone mean accuracy monotonically by $+8.97$ points ($50.55 \to 59.51$).
Across $\alpha \in [0.75, 1.25]$, mean accuracy spans just $0.30$ points ($59.28$--$59.58$): Dream-VL and Nemotron-VLM peak at or slightly below unity ($\alpha=0.75$--$1.00$ on ChartQA), LaViDa improves slightly on ChartQA ($61.68 \to 62.28$) and RealWorldQA ($53.59 \to 54.90$) at $\alpha=1.25$, and LLaDA-V peaks at $\alpha=1.00$ ($74.84$ ChartQA) before declining at $\alpha=1.50$ ($71.04$).
Unit transport ($\alpha=1$) restores the exact initial full-resolution distribution (\cref{prop:error_decomp}) within $0.07$ points of the empirical four-backbone optimum without hyperparameter tuning.

\noindent\textbf{Compression boundary step $b$ (\cref{tab:app_hparam_b}).}
Deferring compression from $b=1$ to $b=2$ improves four-backbone mean accuracy by $+0.87$ points ($59.51 \to 60.38$, $97.1\% \to 98.6\%$ Dense retention), led by LLaDA-V ChartQA ($74.84 \to 77.36$) and Dream-VL RealWorldQA ($65.75 \to 69.02$).
Continuing to $b=4$ and $b=8$ yields diminishing accuracy gains ($60.70$ and $60.84$) while lowering effective compression from $83.8\%$ to $44.4\%$ and raising mean latency from $1.09$\,s ($2.68\times$ speedup) to $1.26$\,s ($2.33\times$), $1.48$\,s ($1.98\times$), and $1.94$\,s ($1.51\times$ speedup over Dense).

\begin{table}[!htbp]
\centering
\caption{Per-benchmark sensitivity of ReVC across visual token retention ratios $r \in [0.01, 0.50]$ ($50\%$--$99\%$ nominal compression, $b=1$, $\alpha=1$) on \textbf{LLaDA-V 8B and LaViDa 8B} over full-split ChartQA, MMStar, and RealWorldQA. \textbf{Eff.\ Comp.} reports effective compression relative to Dense ($T=16$), \textbf{Ret.} reports percentage accuracy retention relative to Dense, \textbf{Lat} is latency in seconds, \textbf{Spd.} is speedup over Dense, and shading marks default $90\%$ nominal compression ($r=0.10$).}
\label{tab:app_hparam_r_1}
\vspace{3pt}
{\small
\setlength{\tabcolsep}{4.6pt}
\begin{tabular}{l|c cc cc cc|cccc}
\toprule
\multirow{2}{*}{\textbf{Nominal ($r$)}} & \multirow{2}{*}{\textbf{Eff.\ Comp.}} & \multicolumn{2}{c}{\textbf{ChartQA}} & \multicolumn{2}{c}{\textbf{MMStar}} & \multicolumn{2}{c|}{\textbf{RealWorldQA}} & \multicolumn{4}{c}{\textbf{Average}} \\
\cmidrule(lr){3-4}\cmidrule(lr){5-6}\cmidrule(lr){7-8}\cmidrule(lr){9-12}
 & & Acc$\Uparrow$ & Lat$\Downarrow$ & Acc$\Uparrow$ & Lat$\Downarrow$ & Acc$\Uparrow$ & Lat$\Downarrow$ & Acc$\Uparrow$ & Ret.\ (\%) & Lat$\Downarrow$ & Spd. \\
\midrule
\multicolumn{12}{l}{\textbf{LLaDA-V 8B}} \\
Dense ($r=1.00$) & 0.0\% & 78.96 & 7.26 & 40.35 & 4.75 & 46.80 & 7.84 & 55.37 & 100.0 & 6.62 & 1.00$\times$ \\
$50\%$ ($r=0.50$) & 43.8\% & 77.12 & 4.01 & 40.10 & 2.82 & 43.79 & 4.20 & 53.67 & 96.9 & 3.68 & 1.80$\times$ \\
$75\%$ ($r=0.25$) & 68.8\% & 76.52 & 2.61 & 37.29 & 1.95 & 46.14 & 2.80 & 53.32 & 96.3 & 2.45 & 2.70$\times$ \\
$85\%$ ($r=0.15$) & 78.8\% & 74.80 & 2.10 & 38.31 & 1.70 & 48.24 & 2.33 & 53.78 & 97.1 & 2.04 & 3.24$\times$ \\
\rowcolor{oursblue} \textbf{$90\%$ ($r=0.10$, default)} & 83.8\% & 74.84 & 1.89 & 36.12 & 1.52 & 45.10 & 1.97 & 52.02 & 93.9 & 1.79 & 3.69$\times$ \\
$95\%$ ($r=0.05$) & 88.8\% & 71.68 & 1.71 & 35.49 & 1.44 & 46.41 & 1.90 & 51.19 & 92.5 & 1.68 & 3.94$\times$ \\
$98\%$ ($r=0.02$) & 91.8\% & 66.76 & 1.46 & 33.64 & 1.34 & 43.40 & 1.72 & 47.93 & 86.6 & 1.50 & 4.40$\times$ \\
$99\%$ ($r=0.01$) & 92.8\% & 58.44 & 1.53 & 35.21 & 1.30 & 41.18 & 1.67 & 44.94 & 81.2 & 1.50 & 4.41$\times$ \\
\midrule
\multicolumn{12}{l}{\textbf{LaViDa 8B}} \\
Dense ($r=1.00$) & 0.0\% & 65.96 & 1.79 & 46.12 & 1.58 & 53.33 & 1.83 & 55.14 & 100.0 & 1.73 & 1.00$\times$ \\
$50\%$ ($r=0.50$) & 43.9\% & 63.60 & 1.38 & 46.39 & 1.30 & 52.55 & 1.40 & 54.18 & 98.3 & 1.36 & 1.27$\times$ \\
$75\%$ ($r=0.25$) & 68.8\% & 63.44 & 1.23 & 45.80 & 1.13 & 53.20 & 1.26 & 54.15 & 98.2 & 1.20 & 1.44$\times$ \\
$85\%$ ($r=0.15$) & 78.8\% & 62.44 & 0.99 & 45.98 & 1.06 & 53.07 & 1.11 & 53.83 & 97.6 & 1.05 & 1.65$\times$ \\
\rowcolor{oursblue} \textbf{$90\%$ ($r=0.10$, default)} & 83.8\% & 61.68 & 1.05 & 45.16 & 0.94 & 53.59 & 1.04 & 53.48 & 97.0 & 1.01 & 1.71$\times$ \\
$95\%$ ($r=0.05$) & 88.8\% & 61.88 & 0.93 & 45.67 & 0.93 & 53.59 & 1.03 & 53.71 & 97.4 & 0.96 & 1.80$\times$ \\
$98\%$ ($r=0.02$) & 91.8\% & 62.08 & 0.93 & 46.81 & 0.91 & 53.33 & 1.00 & 54.07 & 98.1 & 0.95 & 1.83$\times$ \\
$99\%$ ($r=0.01$) & 92.8\% & 61.84 & 0.93 & 46.04 & 0.91 & 54.12 & 1.00 & 54.00 & 97.9 & 0.95 & 1.83$\times$ \\
\bottomrule
\end{tabular}
}
\end{table}

\begin{table}[!htbp]
\centering
\caption{Per-benchmark sensitivity of ReVC across visual token retention ratios $r \in [0.01, 0.50]$ ($50\%$--$99\%$ nominal compression, $b=1$, $\alpha=1$) on \textbf{Dream-VL 7B and Nemotron-VLM 8B} over full-split ChartQA, MMStar, and RealWorldQA. \textbf{Eff.\ Comp.} reports effective compression relative to Dense ($T=16$), \textbf{Ret.} reports percentage accuracy retention relative to Dense, \textbf{Lat} is latency in seconds, \textbf{Spd.} is speedup over Dense, and shading marks default $90\%$ nominal compression ($r=0.10$).}
\label{tab:app_hparam_r_2}
\vspace{3pt}
{\small
\setlength{\tabcolsep}{4.6pt}
\begin{tabular}{l|c cc cc cc|cccc}
\toprule
\multirow{2}{*}{\textbf{Nominal ($r$)}} & \multirow{2}{*}{\textbf{Eff.\ Comp.}} & \multicolumn{2}{c}{\textbf{ChartQA}} & \multicolumn{2}{c}{\textbf{MMStar}} & \multicolumn{2}{c|}{\textbf{RealWorldQA}} & \multicolumn{4}{c}{\textbf{Average}} \\
\cmidrule(lr){3-4}\cmidrule(lr){5-6}\cmidrule(lr){7-8}\cmidrule(lr){9-12}
 & & Acc$\Uparrow$ & Lat$\Downarrow$ & Acc$\Uparrow$ & Lat$\Downarrow$ & Acc$\Uparrow$ & Lat$\Downarrow$ & Acc$\Uparrow$ & Ret.\ (\%) & Lat$\Downarrow$ & Spd. \\
\midrule
\multicolumn{12}{l}{\textbf{Dream-VL 7B}} \\
Dense ($r=1.00$) & 0.0\% & 86.68 & 1.13 & 58.08 & 0.84 & 67.58 & 2.73 & 70.78 & 100.0 & 1.57 & 1.00$\times$ \\
$50\%$ ($r=0.50$) & 43.8\% & 86.64 & 0.90 & 58.18 & 0.73 & 67.19 & 1.93 & 70.67 & 99.8 & 1.19 & 1.32$\times$ \\
$75\%$ ($r=0.25$) & 68.8\% & 85.32 & 0.69 & 57.99 & 0.66 & 68.10 & 1.40 & 70.47 & 99.6 & 0.92 & 1.71$\times$ \\
$85\%$ ($r=0.15$) & 78.8\% & 85.08 & 0.69 & 57.48 & 0.68 & 65.62 & 1.17 & 69.40 & 98.0 & 0.85 & 1.85$\times$ \\
\rowcolor{oursblue} \textbf{$90\%$ ($r=0.10$, default)} & 83.8\% & 84.68 & 0.60 & 57.55 & 0.61 & 65.75 & 1.04 & 69.33 & 97.9 & 0.75 & 2.09$\times$ \\
$95\%$ ($r=0.05$) & 88.8\% & 84.36 & 0.68 & 57.68 & 0.67 & 66.14 & 0.93 & 69.39 & 98.0 & 0.76 & 2.07$\times$ \\
$98\%$ ($r=0.02$) & 91.8\% & 82.92 & 0.68 & 57.27 & 0.67 & 66.01 & 0.92 & 68.74 & 97.1 & 0.75 & 2.08$\times$ \\
$99\%$ ($r=0.01$) & 92.8\% & 82.60 & 0.69 & 56.71 & 0.68 & 65.62 & 0.92 & 68.31 & 96.5 & 0.76 & 2.06$\times$ \\
\midrule
\multicolumn{12}{l}{\textbf{Nemotron-VLM 8B}} \\
Dense ($r=1.00$) & 0.0\% & 79.20 & 1.37 & 52.00 & 0.95 & 60.13 & 2.99 & 63.78 & 100.0 & 1.77 & 1.00$\times$ \\
$50\%$ ($r=0.50$) & 43.8\% & 79.96 & 1.03 & 52.72 & 0.79 & 61.05 & 2.02 & 64.57 & 101.3 & 1.28 & 1.38$\times$ \\
$75\%$ ($r=0.25$) & 68.8\% & 79.92 & 0.76 & 52.58 & 0.71 & 60.52 & 1.41 & 64.34 & 100.9 & 0.96 & 1.84$\times$ \\
$85\%$ ($r=0.15$) & 78.8\% & 79.16 & 0.75 & 52.16 & 0.67 & 60.65 & 1.15 & 63.99 & 100.3 & 0.86 & 2.07$\times$ \\
\rowcolor{oursblue} \textbf{$90\%$ ($r=0.10$, default)} & 83.9\% & 78.96 & 0.67 & 51.40 & 0.66 & 59.35 & 1.10 & 63.23 & 99.2 & 0.81 & 2.18$\times$ \\
$95\%$ ($r=0.05$) & 88.9\% & 79.08 & 0.69 & 52.35 & 0.64 & 57.52 & 0.93 & 62.98 & 98.8 & 0.75 & 2.35$\times$ \\
$98\%$ ($r=0.02$) & 91.9\% & 77.16 & 0.68 & 52.30 & 0.63 & 60.52 & 0.89 & 63.33 & 99.3 & 0.73 & 2.41$\times$ \\
$99\%$ ($r=0.01$) & 92.9\% & 76.12 & 0.69 & 52.04 & 0.63 & 59.22 & 0.88 & 62.46 & 97.9 & 0.73 & 2.41$\times$ \\
\bottomrule
\end{tabular}
}
\end{table}

\begin{table}[!htbp]
\centering
\caption{Per-backbone, per-benchmark accuracy ($0$--$100$) across residual scales $\alpha \in [0.00, 1.50]$ at $90\%$ nominal compression ($r=0.10$, $b=1$, $83.8\%$ effective compression) on full-split ChartQA (\textbf{CQA}), MMStar (\textbf{MMS}), and RealWorldQA (\textbf{RW}). Shading marks default unit transport ($\alpha=1.00$), and \textbf{bold} marks the highest accuracy per column.}
\label{tab:app_hparam_alpha}
\vspace{3pt}
{\small
\setlength{\tabcolsep}{4.8pt}
\begin{tabular}{l|ccc ccc ccc ccc|c}
\toprule
\multirow{2}{*}{\textbf{Residual Scale ($\alpha$)}} & \multicolumn{3}{c}{\textbf{LLaDA-V}} & \multicolumn{3}{c}{\textbf{LaViDa}} & \multicolumn{3}{c}{\textbf{Dream-VL}} & \multicolumn{3}{c|}{\textbf{Nemotron-VLM}} & \multirow{2}{*}{\textbf{Average}} \\
\cmidrule(lr){2-4}\cmidrule(lr){5-7}\cmidrule(lr){8-10}\cmidrule(lr){11-13}
 & CQA & MMS & RW & CQA & MMS & RW & CQA & MMS & RW & CQA & MMS & RW & \\
\midrule
$\alpha=0.00$ & 64.24 & 30.52 & 38.82 & 21.16 & 37.92 & 42.09 & 78.16 & 48.16 & 64.84 & 75.24 & 45.95 & 59.48 & 50.55 \\
$\alpha=0.25$ & 69.60 & 31.68 & 41.31 & 40.24 & 40.37 & 47.19 & 81.64 & 52.79 & 66.27 & 76.72 & 48.82 & 59.87 & 54.71 \\
$\alpha=0.50$ & 73.08 & 34.47 & 45.62 & 53.80 & 42.43 & 50.85 & 84.12 & 55.69 & \textbf{66.80} & 78.40 & 51.21 & 59.61 & 58.01 \\
$\alpha=0.75$ & 74.24 & 35.57 & 45.75 & 59.64 & 44.99 & 52.16 & 84.64 & 57.35 & 66.54 & \textbf{79.04} & 51.29 & \textbf{60.13} & 59.28 \\
\rowcolor{oursblue} \textbf{$\alpha=1.00$ (default)} & \textbf{74.84} & \textbf{36.12} & 45.10 & 61.68 & 45.16 & 53.59 & \textbf{84.68} & 57.55 & 65.75 & 78.96 & 51.40 & 59.35 & 59.51 \\
$\alpha=1.25$ & 73.84 & 35.95 & \textbf{45.88} & \textbf{62.28} & 45.67 & \textbf{54.90} & 84.20 & 57.78 & 65.10 & 78.52 & 52.37 & 58.43 & \textbf{59.58} \\
$\alpha=1.50$ & 71.04 & 35.05 & 44.71 & 61.52 & \textbf{46.31} & 54.77 & 83.16 & \textbf{57.95} & 64.84 & 78.24 & \textbf{53.14} & 58.17 & 59.07 \\
\bottomrule
\end{tabular}
}
\end{table}

\begin{table}[!htbp]
\centering
\caption{Per-backbone, per-benchmark accuracy ($0$--$100$, top panel) and mean end-to-end latency in seconds (bottom panel) across compression boundary steps $b \in \{1, 2, 4, 8\}$ at $90\%$ nominal compression ($r=0.10$, $\alpha=1$) on full-split ChartQA (\textbf{CQA}), MMStar (\textbf{MMS}), and RealWorldQA (\textbf{RW}). \textbf{Eff.\ Comp.} reports effective compression relative to Dense ($T=16$), shading marks default $b=1$, and \textbf{bold} marks the highest compressed accuracy and lowest compressed latency per column.}
\label{tab:app_hparam_b}
\vspace{3pt}
{\small
\setlength{\tabcolsep}{4.0pt}
\resizebox{\textwidth}{!}{%
\begin{tabular}{l|c ccc ccc ccc ccc|c}
\toprule
\multirow{2}{*}{\textbf{Boundary ($b$)}} & \multirow{2}{*}{\textbf{Eff.\ Comp.}} & \multicolumn{3}{c}{\textbf{LLaDA-V}} & \multicolumn{3}{c}{\textbf{LaViDa}} & \multicolumn{3}{c}{\textbf{Dream-VL}} & \multicolumn{3}{c|}{\textbf{Nemotron-VLM}} & \multirow{2}{*}{\textbf{Average}} \\
\cmidrule(lr){3-5}\cmidrule(lr){6-8}\cmidrule(lr){9-11}\cmidrule(lr){12-14}
 & & CQA & MMS & RW & CQA & MMS & RW & CQA & MMS & RW & CQA & MMS & RW & \\
\midrule
\multicolumn{15}{l}{\textit{Accuracy ($0$--$100$)}} \\
\rowcolor{oursblue} \textbf{$b=1$ (default)} & 83.8\% & 74.84 & 36.12 & 45.10 & 61.68 & 45.16 & 53.59 & 84.68 & 57.55 & 65.75 & 78.96 & 51.40 & 59.35 & 59.51 \\
$b=2$ & 78.2\% & 77.36 & 37.15 & 46.27 & 61.92 & 45.52 & 53.07 & 85.32 & 58.18 & \textbf{69.02} & 79.40 & 51.99 & 59.35 & 60.38 \\
$b=4$ & 66.9\% & 78.76 & 39.16 & 45.88 & 62.04 & 45.85 & 53.20 & \textbf{85.68} & 58.38 & 66.67 & 79.32 & \textbf{52.78} & \textbf{60.65} & 60.70 \\
$b=8$ & 44.4\% & \textbf{79.04} & \textbf{39.95} & \textbf{46.41} & \textbf{62.80} & \textbf{45.97} & \textbf{53.73} & 85.20 & \textbf{58.56} & 66.54 & \textbf{79.56} & 51.97 & 60.39 & \textbf{60.84} \\
Dense (no compression) & 0.0\% & 78.96 & 40.35 & 46.80 & 65.96 & 46.12 & 53.33 & 86.68 & 58.08 & 67.58 & 79.20 & 52.00 & 60.13 & 61.27 \\
\midrule
\multicolumn{15}{l}{\textit{Average End-to-End Latency (s)}} \\
\rowcolor{oursblue} \textbf{$b=1$ (default)} & 83.8\% & \textbf{1.89} & \textbf{1.52} & \textbf{1.97} & \textbf{1.05} & \textbf{0.94} & \textbf{1.04} & \textbf{0.60} & \textbf{0.61} & \textbf{1.04} & \textbf{0.67} & \textbf{0.66} & \textbf{1.10} & \textbf{1.09} \\
$b=2$ & 78.2\% & 2.35 & 1.82 & 2.37 & 1.12 & 1.02 & 1.17 & 0.69 & 0.66 & 1.18 & 0.84 & 0.67 & 1.20 & 1.26 \\
$b=4$ & 66.9\% & 2.97 & 2.20 & 3.01 & 1.22 & 1.09 & 1.28 & 0.77 & 0.69 & 1.42 & 0.92 & 0.72 & 1.44 & 1.48 \\
$b=8$ & 44.4\% & 4.23 & 2.99 & 4.32 & 1.44 & 1.26 & 1.52 & 0.95 & 0.77 & 1.93 & 1.10 & 0.81 & 1.94 & 1.94 \\
Dense (no compression) & 0.0\% & 7.26 & 4.75 & 7.84 & 1.79 & 1.58 & 1.83 & 1.13 & 0.84 & 2.73 & 1.37 & 0.95 & 2.99 & 2.92 \\
\bottomrule
\end{tabular}%
}
}
\end{table}

\FloatBarrier
\section{Runtime Breakdown by Algorithmic Component}
\label{app:runtime}

\cref{tab:app_runtime} decomposes default ReVC's wall-clock latency (SGP + LRT at $90\%$ nominal compression, $83.8\%$ effective compression) by algorithmic component across four dVLMs on ChartQA, MMStar, and RealWorldQA.
We record uncompressed-to-retained visual token counts ($N \to K$) and use CUDA events to time Step~1 upper-half attention salience aggregation ($\mathcal{L}_{\mathrm{upper}}$) and SGP Top-$K$ index selection across all $4{,}765$ questions per backbone; both operations execute inside Step~1 and are nested within \textbf{Vis + Step~1}.
The additive end-to-end breakdown (\textbf{Vis + Step~1}, \textbf{15$\times$ Comp.\ Steps}, \textbf{Ref.\ Fwd + LRT}, and \textbf{Total}) is measured via same-process paired isolated-GPU runs comparing SGP without LRT ($T=16, 17$) against ReVC ($T=16$) over $96$ stratified questions per backbone ($32$ per benchmark).

Across all four backbones, SGP Top-$K$ selection takes $0.25$--$0.29$\,ms, while Step~1 salience averages $16.83$\,ms ($6.75$--$12.03$\,ms via chunked SDPA interception on LLaDA-V, LaViDa, and Nemotron-VLM, and $38.97$\,ms via eager attention on variable-resolution Dream-VL).
The compressed reference forward, centering, and per-step LRT addition add $32.9$--$65.3$\,ms ($3.7\%$--$4.5\%$ of runtime), averaging $43.9$\,ms---on par with one compressed forward ($42.3$\,ms mean).

\begin{table}[!htbp]
\centering
\caption{Algorithmic runtime breakdown (in milliseconds) of default ReVC (SGP + LRT at $90\%$ nominal compression, $b=1$, $\alpha=1$) across four dVLMs on ChartQA, MMStar, and RealWorldQA. \textbf{Tokens ($N \to K$)} reports mean original-to-retained visual lengths; \textbf{Salience Obs.} and \textbf{Top-$K$ Select} (nested inside \textbf{Vis + Step~1}) average CUDA-event timings over all $4{,}765$ questions per backbone, whereas the additive end-to-end stages (\textbf{Vis + Step~1}, \textbf{15$\times$ Comp.\ Steps}, \textbf{Ref.\ Fwd + LRT}, \textbf{Total}) and \textbf{Ref.\ + LRT Share} average paired isolated-GPU runs over $96$ stratified questions per backbone. Shading marks the four-backbone average.}
\label{tab:app_runtime}
\vspace{3pt}
{\small
\setlength{\tabcolsep}{4.8pt}
\resizebox{\textwidth}{!}{%
\begin{tabular}{l|c cc cccc|c}
\toprule
\textbf{Backbone} & \textbf{Tokens ($N \to K$)} & \textbf{Salience Obs.} & \textbf{Top-$K$ Select} & \textbf{Vis + Step~1} & \textbf{15$\times$ Comp.\ Steps} & \textbf{Ref.\ Fwd + LRT} & \textbf{Total} & \textbf{Ref.\ + LRT Share} \\
\midrule
LLaDA-V 8B & $3079 \to 307$ & 9.58 & 0.28 & 812.8 & 909.5 & 65.3 & 1787.6 & 3.7\% \\
LaViDa 8B & $680 \to 68$ & 6.75 & 0.25 & 390.3 & 602.9 & 42.3 & 1035.5 & 4.1\% \\
Dream-VL 7B & $875 \to 87$ & 38.97 & 0.26 & 357.1 & 499.9 & 32.9 & 889.9 & 3.7\% \\
Nemotron-VLM 8B & $826 \to 82$ & 12.03 & 0.29 & 213.3 & 526.4 & 35.2 & 774.9 & 4.5\% \\
\midrule
\rowcolor{oursblue} \textbf{Four-Backbone Average} & $1365 \to 136$ & 16.83 & 0.27 & 443.4 & 634.7 & 43.9 & 1122.0 & 3.9\% \\
\bottomrule
\end{tabular}%
}
}
\end{table}

\end{document}